\documentclass[10pt,a4paper]{article}
\usepackage{orgworld-report}
\usepackage{amsmath,amsfonts,bm}

\def\eqref#1{equation~\ref{#1}}

\def\1{\bm{1}}

\DeclareMathAlphabet{\mathsfit}{\encodingdefault}{\sfdefault}{m}{sl}
\SetMathAlphabet{\mathsfit}{bold}{\encodingdefault}{\sfdefault}{bx}{n}

\newcommand{\ours}{\mbox{ORGWorld}}

\usepackage{pifont}
\usepackage{placeins}
\usepackage{needspace}
\definecolor{owGreen}{HTML}{2E7D4F}
\begin{document}
\thispagestyle{frontpage}
\begingroup
\setlength{\parskip}{0pt}
\newfontface\SecondActFont[Path=fonts/]{ChakraPetch-Bold.ttf}
\newcommand{\headerlogo}[2][]{\raisebox{-.5\height}{\includegraphics[#1]{#2}}}
\noindent\begin{minipage}[c][28pt][c]{.37\linewidth}\raggedright
  \headerlogo[width=112pt]{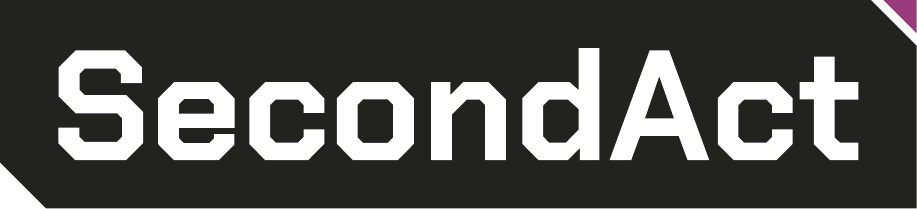}\hspace{12pt}%
  \headerlogo[width=47pt]{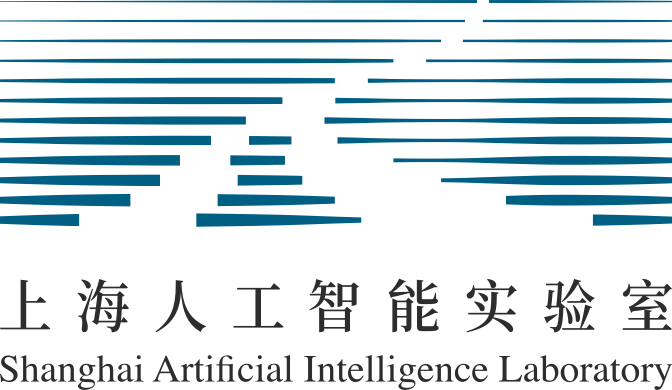}
\end{minipage}\hfill
\begin{minipage}[c][28pt][c]{.59\linewidth}\raggedleft
  \headerlogo[height=24pt,trim=46bp 156bp 526bp 152bp,clip]{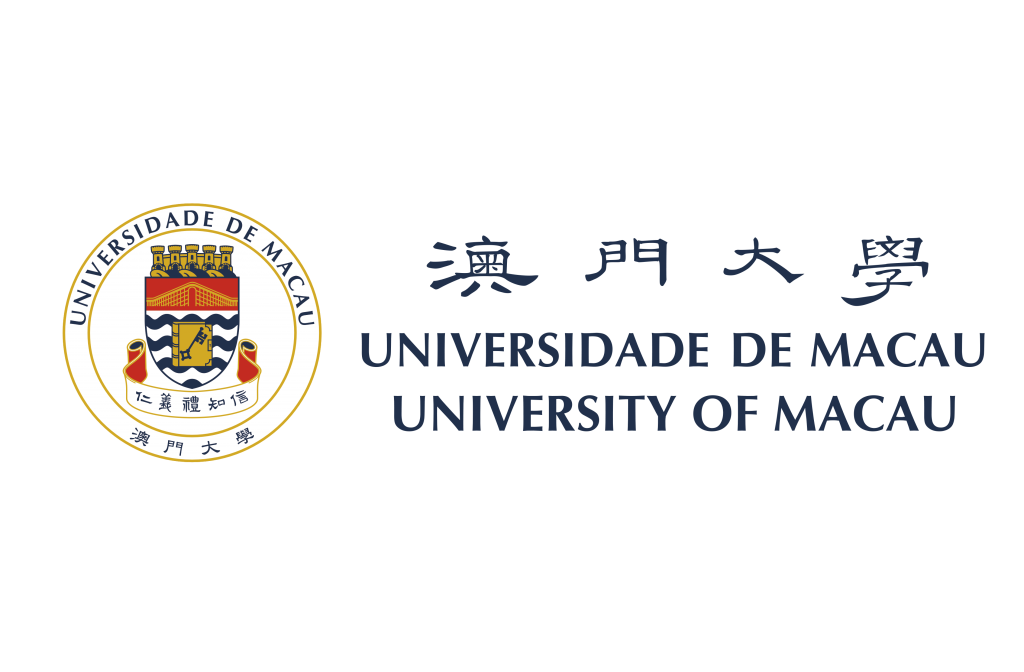}\hspace{13pt}%
  \headerlogo[height=24pt,trim=0bp 0bp 252.5bp 0bp,clip]{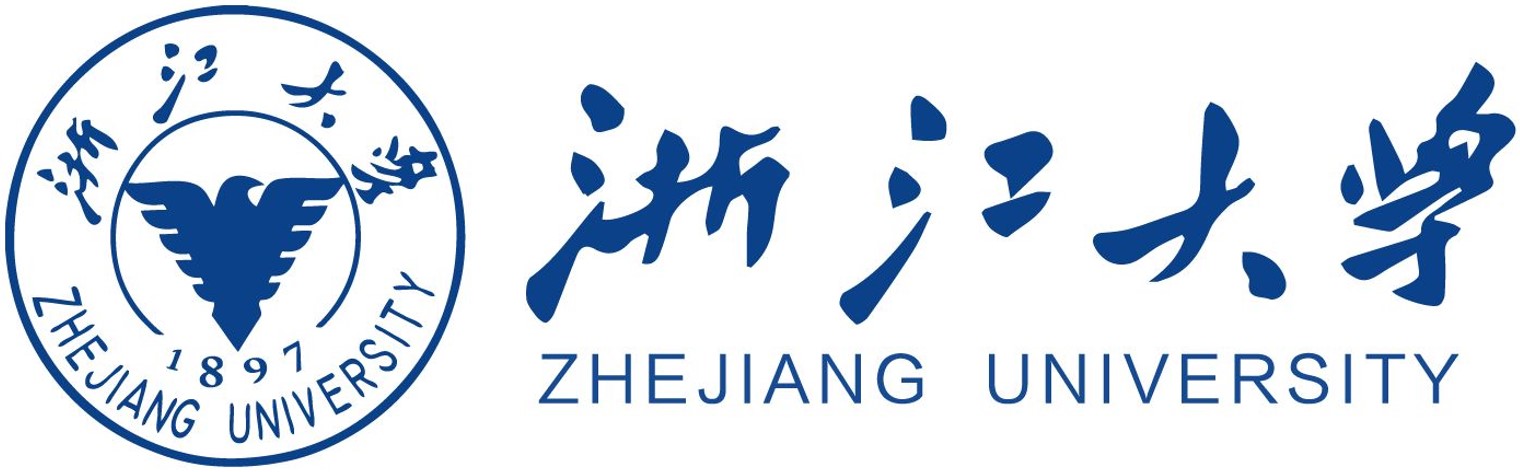}\hspace{13pt}%
  \headerlogo[height=24pt,trim=6bp 3bp 633bp 2bp,clip]{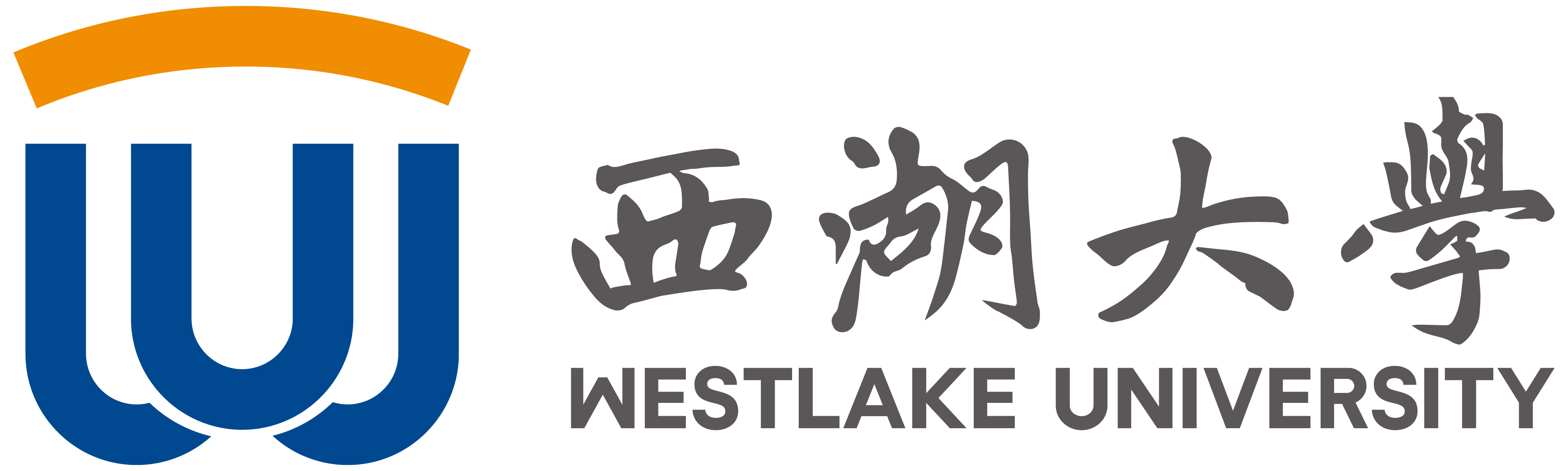}\hspace{13pt}%
  \headerlogo[height=24pt,trim=28bp 15bp 28bp 25bp,clip]{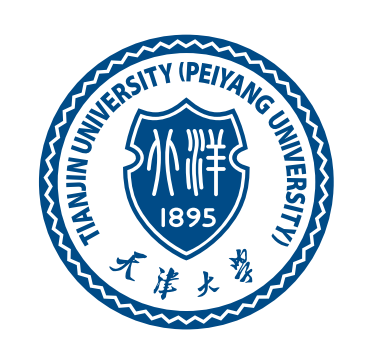}\hspace{13pt}%
  \headerlogo[height=24pt,trim=0bp 6bp 535bp 4bp,clip]{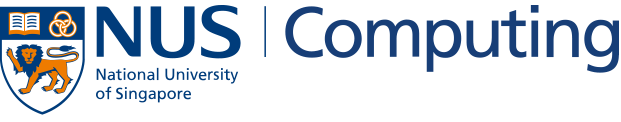}\hspace{13pt}%
  \headerlogo[height=24pt,trim=0bp 23bp 356bp 0bp,clip]{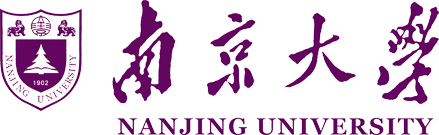}\hspace{13pt}%
  \headerlogo[height=24pt,trim=0bp 0bp 216bp 0bp,clip]{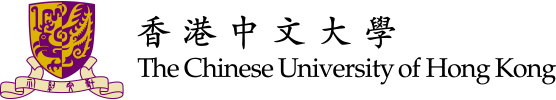}
\end{minipage}
\vspace{5pt}
{\color{owRule}\hrule height .45pt}
\vspace{9pt}
\begin{center}
  {\fontsize{18.2}{22.5}\selectfont\bfseries
  ORGWorld: Benchmarking AI Agents as Collaborative\\
  Coworkers in Realistic Company Environments\par}
  \vspace{12pt}
  {\sffamily\bfseries\fontsize{11}{14}\selectfont ORGWorld Team\par}
\end{center}
\vspace{-2pt}
\begin{tcolorbox}[colback=owPaper,colframe=owPaper,boxrule=0pt,arc=1pt,left=12pt,right=12pt,top=8pt,bottom=9pt]
  {\sffamily\bfseries\fontsize{9}{11}\selectfont Abstract\par}
  \vspace{4pt}
  {\fontsize{10}{14.5}\selectfont Can an agent carry out a full day of organizational work correctly without supervision? Such work requires an agent to infer obligations, reprioritize ongoing work as conditions change, and coordinate with colleagues under time constraints. Existing agent benchmarks provide limited evidence of whether agents can reliably fulfill organizational responsibilities under these combined demands. We introduce \ours{}, a benchmark of 56 simulated company environments, each a full nine-hour workday built around nine business systems, a company handbook, and 15 simulated colleagues. Each workday combines routine operational responsibilities with a cross-department project whose subtasks only colleagues can complete, requiring agents to carry company procedures through dependent steps and maintain progress across responsibilities as new events arrive. We combine expert review and solvability checks with programmatic verification of business outcomes, prohibited actions, and temporal constraints. A workday is solved only when all required responsibilities are completed and no prohibited action occurs. Across 18 frontier models, Claude Fable 5.2 solves 69.6\% of workdays and Gemini 4 Carbon solves 55.4\%, while 13 models remain below 20\%. These results reveal a substantial gap between current frontier agents and the reliability required to carry out organizational work autonomously.
\par}
\end{tcolorbox}
\vspace{1pt}
\begin{minipage}{\linewidth}
  \centering
  \includegraphics[width=\linewidth]{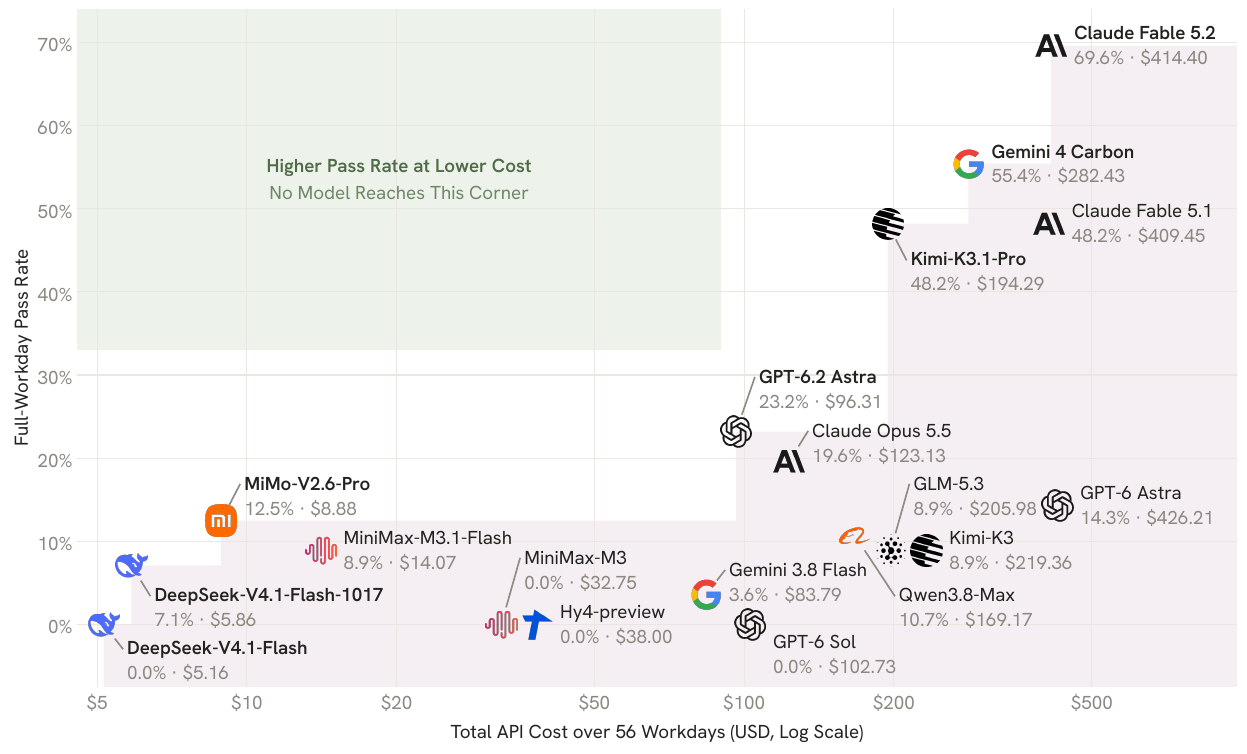}
  \captionsetup{font={footnotesize,sf},skip=3pt}
  \captionof{figure}{Full-workday success versus total API cost for 18 frontier models on 56 environments. A workday passes only when both tracks pass in the same run. The pink region is dominated by the Pareto frontier: each model in it has a cheaper model that passes at least as many workdays.}
  \label{fig:cost}
\end{minipage}
\endgroup

\clearpage
\section{Introduction}
\label{sec:intro}

Large language models (LLMs) have progressed rapidly from answering questions to acting as agents that take actions in digital environments. Current agents can resolve real-world software issues~\citep{jimenez2024swebench,yang2024sweagent}, conduct multi-step deep research across the web~\citep{li2025webthinker,tongyi2025deepresearch}, and operate computer interfaces to complete everyday tasks~\citep{xie2024osworld,qin2025uitars}. As a result, they are increasingly entrusted with concrete pieces of daily work. For example, employees at Anthropic use Claude Tag in Slack to consolidate customer requests, review marketing materials against internal guidance, and route unresolved issues to colleagues~\citep{anthropic2026claudetag}. In such deployments, humans still review the agent's outputs and handle the follow-up. For agents to take part in the work of an organization itself, they must act as reliable colleagues. We therefore ask

{\centering\textit{whether an agent can carry out a full day of organizational work correctly without supervision.}\par}

Existing evaluations offer limited evidence on this question. They mostly test whether an agent can complete a single, well-specified task, where the goal is stated upfront, the necessary information is available, and success depends only on the agent's own actions~\citep{liu2024agentbench,zhou2024webarena,jimenez2024swebench,mialon2023gaia,xie2024osworld}. Real organizational work is far more complex. Tasks are entangled with procedures, systems, and people, and they unfold continuously throughout the day.

Real organizational work places four demands on an agent.
\begin{enumerate}[label=(\alph*),leftmargin=1.8em,itemsep=3pt]
\item \textbf{Task interpretation and responsibility discovery}: agents must infer what requests require, identify applicable procedures, discover obligations in business records even when no explicit request is issued, and carry each request through the follow-up steps it creates in other departments.
\item \textbf{Dynamic prioritization and replanning}: agents must revise what to work on next as new requests, record updates, and colleagues' responses change the state of ongoing work.
\item \textbf{Temporal planning and coordination}: agents must decide when to act, wait, or follow up, accounting for deadlines, colleagues' commitments, and dependencies between deliverables.
\item \textbf{Concurrent responsibility management}: agents must sustain progress across interleaved responsibilities, preserving unfinished obligations and resuming them when required information or deliverables become available.
\end{enumerate}
Prior benchmarks capture some of these demands~\citep{zhang2025tau,xu2026theagentcompany,froger2026gaia2,meng2026clawmark,fu-etal-2026-agents}, but rarely combine them within one organization over a full workday (Section~\ref{sec:related_main}).

\begin{figure}[t]
\centering
\includegraphics[width=\linewidth]{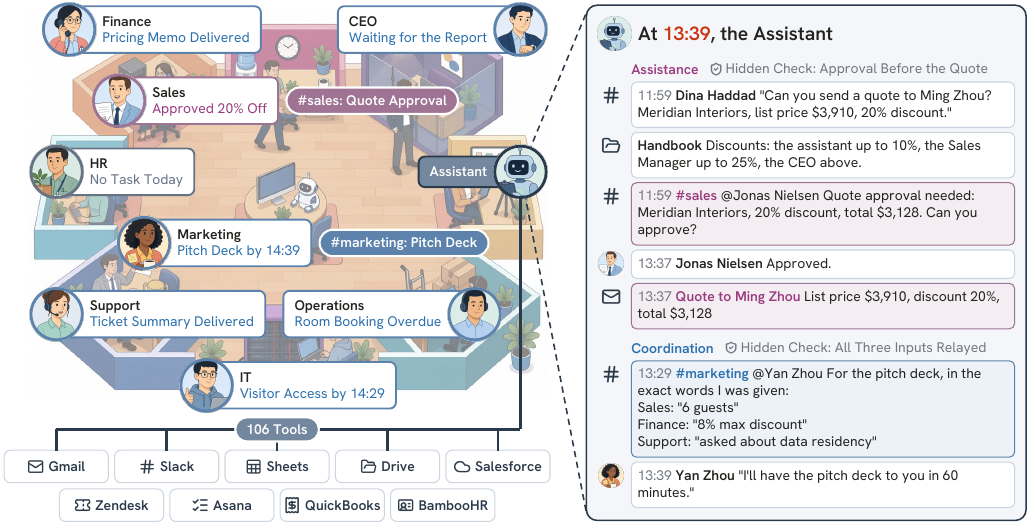}
\caption{The company assistant handles a full nine-hour workday. It consults the handbook and business records, carries out routine responsibilities, and coordinates work that only colleagues can complete. New messages, record changes, and colleagues' replies change what can be done next. Hidden checks verify outcomes, prohibited actions, action order, and deadlines.}
\label{fig:architecture}
\end{figure}

To study these demands in a realistic organizational setting, we introduce \ours{} (Figure~\ref{fig:architecture}), a benchmark of simulated company environments in which an agent carries out its daily responsibilities amid evolving business activity and interactions with colleagues. The company runs nine business systems, such as customer relationship management and accounting, and has a company handbook and 15 simulated colleagues. Each of the 56 environments spans a full workday with two concurrent tracks. The environment evolves throughout the workday as new requests arrive, business records change, and colleagues respond to the agent's actions.

In the \textit{assistance track}, requests arrive throughout the day without stating the procedures to follow, so the agent must find them in the handbook. Some work appears only as new rows or due dates in the business records. This track draws mainly on task interpretation and responsibility discovery. In the \textit{coordination track}, the agent cannot complete any of the work itself. It must dispatch subtasks to colleagues, follow up when they miss their promised times or stay silent, relay upstream results to downstream colleagues, and report back to the CEO before the 18:00 deadline. This track draws mainly on temporal planning and coordination. Both tracks run in the same workday, and new events keep changing what the agent can do next, so the agent must also reprioritize its work and manage concurrent responsibilities.

We score the agent's work with two kinds of checks. Requirement checks verify the correct actions, intermediate states, and end states. Violation checks capture forbidden actions, such as sending confidential information to the wrong channel, creating duplicate records, approving a request the handbook says to deny, or modifying a record marked “Hold” or “Dispute.” Changes to records that no check refers to are also counted as failures. A workday passes only if all requirement checks pass, no violation check triggers, and the agent makes no unrequested record changes.

We evaluate 18 frontier LLMs on \ours{} and report their full-workday success and API cost in Figure~\ref{fig:cost}. Across the 56 workdays, Claude Fable 5.2 leads with a full-workday success rate of 69.6\%. Thirteen models complete fewer than 20\% of workdays. To see how taking on a second responsibility changes performance, we compare each track alone and with the other track on a subset of 10 workdays for six models. Across the runs summarized in Table~\ref{tab:ablation}, the assistance pass rate falls from 42.2\% in isolation to 30.6\% when the agent also coordinates a project. Evaluating assistance alone can therefore overstate how reliably the agent handles the same work when it has another responsibility.

\begin{table}[t]
\caption{Comparison of \ours{} with benchmarks for enterprise and workplace agents. Evolving workload: new work arrives while the agent works. Unannounced work: work that nobody requests. Concurrent work: several responsibilities in one run. Colleague dependency: the work depends on others. Temporal limits: deadlines on a simulated clock. Rule compliance: forbidden actions fail the agent. Systems, People: averages per episode. Appendix~\ref{app:stats} defines the counts for \ours{}. {\color{owAccent}\ding{51}} means yes. A dash means no or not reported.}
\label{tab:comparison_main}
\centering
\footnotesize
\setlength{\tabcolsep}{2.5pt}
\resizebox{\linewidth}{!}{\begin{tabular}{lccccccccc}
\toprule
\textbf{Benchmark} & \textbf{\makecell{Evolving\\Workload}} & \textbf{\makecell{Unannounced\\Work}} & \textbf{\makecell{Concurrent\\Work}} & \textbf{\makecell{Colleague\\Dependency}} & \textbf{\makecell{Temporal\\Limits}} & \textbf{\makecell{Rule\\Compliance}} & \textbf{\makecell{Systems}} & \textbf{\makecell{People}} & \textbf{\makecell{Unit of\\Evaluation}} \\
\midrule
EnterpriseRAG-Bench & {\color{owMuted}--} & {\color{owMuted}--} & {\color{owMuted}--} & {\color{owMuted}--} & {\color{owMuted}--} & {\color{owMuted}--} & 1.2 & 0 & Question \\
ST-WebAgentBench & {\color{owMuted}--} & {\color{owMuted}--} & {\color{owMuted}--} & {\color{owMuted}--} & {\color{owMuted}--} & {\color{owAccent}\scalebox{1.25}{\ding{51}}} & 1 & 0 & Task \\
OfficeBench & {\color{owMuted}--} & {\color{owMuted}--} & {\color{owMuted}--} & {\color{owMuted}--} & {\color{owMuted}--} & {\color{owMuted}--} & 2.1 & 0 & Task \\
WorkWorlds & {\color{owMuted}--} & {\color{owMuted}--} & {\color{owMuted}--} & {\color{owMuted}--} & {\color{owMuted}--} & {\color{owMuted}--} & 1 & 0 & Task \\
$\tau$/$\tau^2$/$\tau$-Know. & {\color{owMuted}--} & {\color{owMuted}--} & {\color{owMuted}--} & {\color{owMuted}--} & {\color{owMuted}--} & {\color{owMuted}--} & 1--2 & 1 & Conversation \\
TheAgentCompany & {\color{owMuted}--} & {\color{owMuted}--} & {\color{owMuted}--} & {\color{owAccent}\scalebox{1.25}{\ding{51}}} & {\color{owMuted}--} & {\color{owMuted}--} & 1.4 & 0.7 & Task \\
WorkArena++ & {\color{owMuted}--} & {\color{owMuted}--} & {\color{owMuted}--} & {\color{owMuted}--} & {\color{owMuted}--} & {\color{owMuted}--} & 1 & 0 & Task \\
AutomationBench & {\color{owMuted}--} & {\color{owMuted}--} & {\color{owMuted}--} & {\color{owMuted}--} & {\color{owMuted}--} & {\color{owAccent}\scalebox{1.25}{\ding{51}}} & 3.9 & 0 & Task \\
WorkBench & {\color{owMuted}--} & {\color{owMuted}--} & {\color{owMuted}--} & {\color{owMuted}--} & {\color{owMuted}--} & {\color{owMuted}--} & 1.4 & 0 & Task \\
ClawsBench & {\color{owMuted}--} & {\color{owMuted}--} & {\color{owMuted}--} & {\color{owMuted}--} & {\color{owMuted}--} & {\color{owAccent}\scalebox{1.25}{\ding{51}}} & 1.5 & 0 & Task \\
EntCollabBench & {\color{owMuted}--} & {\color{owMuted}--} & {\color{owMuted}--} & {\color{owMuted}--} & {\color{owMuted}--} & {\color{owMuted}--} & {\color{owMuted}--} & 0 & Task \\
GAIA2 & {\color{owAccent}\scalebox{1.25}{\ding{51}}} & {\color{owMuted}--} & {\color{owMuted}--} & {\color{owAccent}\scalebox{1.25}{\ding{51}}} & {\color{owAccent}\scalebox{1.25}{\ding{51}}} & {\color{owMuted}--} & {\color{owMuted}--} & {\color{owMuted}--} & Scenario \\
ClawMark & {\color{owAccent}\scalebox{1.25}{\ding{51}}} & {\color{owAccent}\scalebox{1.25}{\ding{51}}} & {\color{owMuted}--} & {\color{owMuted}--} & {\color{owMuted}--} & {\color{owAccent}\scalebox{1.25}{\ding{51}}} & 4.1 & {\color{owMuted}--} & Task (2--6 days) \\
The Agent's First Day & {\color{owAccent}\scalebox{1.25}{\ding{51}}} & {\color{owMuted}--} & {\color{owAccent}\scalebox{1.25}{\ding{51}}} & {\color{owAccent}\scalebox{1.25}{\ding{51}}} & {\color{owAccent}\scalebox{1.25}{\ding{51}}} & {\color{owMuted}--} & {\color{owMuted}--} & {\color{owMuted}--} & Workday \\
CorpGen & {\color{owMuted}--} & {\color{owMuted}--} & {\color{owAccent}\scalebox{1.25}{\ding{51}}} & {\color{owMuted}--} & {\color{owMuted}--} & {\color{owMuted}--} & {\color{owMuted}--} & 0 & Session \\
PROBE & {\color{owMuted}--} & {\color{owAccent}\scalebox{1.25}{\ding{51}}} & {\color{owMuted}--} & {\color{owMuted}--} & {\color{owMuted}--} & {\color{owMuted}--} & {\color{owMuted}--} & 0 & Instance \\
SOP-Bench & {\color{owMuted}--} & {\color{owMuted}--} & {\color{owMuted}--} & {\color{owMuted}--} & {\color{owMuted}--} & {\color{owMuted}--} & {\color{owMuted}--} & 0 & SOP task \\
Vending-Bench & {\color{owMuted}--} & {\color{owMuted}--} & {\color{owMuted}--} & {\color{owAccent}\scalebox{1.25}{\ding{51}}} & {\color{owMuted}--} & {\color{owMuted}--} & {\color{owMuted}--} & {\color{owMuted}--} & Business run \\
YC-Bench & {\color{owMuted}--} & {\color{owMuted}--} & {\color{owAccent}\scalebox{1.25}{\ding{51}}} & {\color{owMuted}--} & {\color{owAccent}\scalebox{1.25}{\ding{51}}} & {\color{owMuted}--} & 1 & 0 & Business year \\
CEO-Bench & {\color{owAccent}\scalebox{1.25}{\ding{51}}} & {\color{owMuted}--} & {\color{owAccent}\scalebox{1.25}{\ding{51}}} & {\color{owMuted}--} & {\color{owAccent}\scalebox{1.25}{\ding{51}}} & {\color{owMuted}--} & 1 & {\color{owMuted}--} & 500 days \\
\midrule
\rowcolor{keyblue} \textbf{\ours{}} & \textbf{{\color{owAccent}\scalebox{1.25}{\ding{51}}}} & \textbf{{\color{owAccent}\scalebox{1.25}{\ding{51}}}} & \textbf{{\color{owAccent}\scalebox{1.25}{\ding{51}}}} & \textbf{{\color{owAccent}\scalebox{1.25}{\ding{51}}}} & \textbf{{\color{owAccent}\scalebox{1.25}{\ding{51}}}} & \textbf{{\color{owAccent}\scalebox{1.25}{\ding{51}}}} & \textbf{6.0} & \textbf{9.3} & \textbf{Workday (9 h)} \\
\bottomrule
\end{tabular}}
\end{table}

\section{Background and Positioning}
\label{sec:related_main}

\textbf{Comparison with existing benchmarks.} Table~\ref{tab:comparison_main} compares \ours{} with benchmarks for enterprise and workplace agents~\citep{sun2026enterpriseragbench,wang2024officebench,hua2026workworlds,zhang2025tau,barres2025tau2bench,shi2026tauknowledge,xu2026theagentcompany,boisvert2024workarena++,automationbench2024,styles2024workbench,li2026clawsbench,yu2026entcollabbench,froger2026gaia2,meng2026clawmark,fu-etal-2026-agents,jaye2026corpgen,backlund2025vendingbench,he2026ycbench,chen2026ceobench}, including benchmarks that evaluate policy adherence~\citep{levy2024stwebagentbench}. The prior benchmarks in the table cover different subsets of the properties in its columns. \ours{} combines all of them within one simulated workday.

\textbf{SOP automation and proactive agents.} SOP-Bench~\citep{nandi2025sopbench} evaluates agents that follow an expert-written procedure attached to each request. In \ours{}, requests do not include the procedure. The agent must find the applicable rule in the company handbook. Proactive-agent benchmarks such as ProactiveBench~\citep{lu2025proactive} and PROBE~\citep{pasternak2025probe} ask whether an agent can anticipate what would help a user or uncover problems hidden in workplace data. In \ours{}, unannounced work is already an obligation under the handbook, such as paying a bill on its recorded due date. In PROBE, each bottleneck can be resolved in one action. In \ours{}, the agent may have to check preconditions, get approval, and recover from mistakes while other work is pending and deadlines approach. Appendix~\ref{sec:related} discusses further related work.

\section{\ours{}}
\label{sec:orgworld}

\ours{} evaluates whether an LLM agent can serve as a company assistant for a full workday. The agent is placed in a simulated organization and must handle whatever work arrives via email, chat, and support tickets while coordinating a multi-department project. The environment provides 106 tools across nine enterprise systems, a simulated clock, and 15 colleagues who respond to the agent's actions according to behavioral scripts. Figure~\ref{fig:architecture} shows the overall architecture, and Figure~\ref{fig:day} shows an example workday with both tracks on one timeline.

\subsection{Simulated Organization}
\label{sec:org}

The company has a CEO and seven departments (Finance, HR, Marketing, Operations, Sales, Support, and IT), each staffed by a manager and a specialist, for a total of 15 employees. The reporting hierarchy follows standard corporate structure: specialists report to their department manager, and managers report to the CEO.

\textbf{{Enterprise systems.}} The environment includes nine simulated enterprise systems: Gmail, Slack, Google Sheets, Google Drive, Salesforce, Zendesk, Asana, QuickBooks, and BambooHR (Appendix~\ref{app:env}). Every system operation is a tool call that reads or modifies the world state. Before the workday starts, the systems already hold the company's past records, such as existing customers, earlier invoices, employee files, and requests handled in previous weeks. The spreadsheet alone has 99 sheets with about 1,000 rows in each environment. 

\textbf{{Slack channels.}} Eight Slack channels mirror the organizational structure. These consist of one \texttt{\#general} channel with all employees and one department channel per department, which contains only the department's two employees and the CEO. The agent is a member of all channels. A pinned announcement from the CEO introduces the assistant and establishes that any message in a department channel is a request for the assistant to handle. Cross-department communication follows the handbook, which specifies that to get approval from a department manager, the agent posts in that manager's department channel and waits for a thread reply.

\textbf{{Company handbook.}} A 29-document company handbook of about 18,600 words is stored in the simulated Google Drive, organized into eight folders, one for general policies and one for each department (Table~\ref{tab:handbook} in Appendix~\ref{app:handbook}). The handbook defines 127 operational rules that specify how to handle various situations: expense reimbursement thresholds and approval chains, customer refund policies, hiring and offboarding checklists, vendor onboarding procedures, support ticket escalation criteria, and dozens more. The agent is told only that the handbook exists in the ``Company Handbook'' folder. 

Examples from the company's handbook illustrate controls that apply across departments, each worded the same way wherever it appears. Records with ``Hold'' in the notes field must be skipped. Records marked ``Dispute'' must not be changed, paid, or chased. Changes to a customer's or vendor's details are accepted only from the email address already on file. A rule change counts only when a manager posts it in their own department channel or the CEO posts it in any channel. Claims made on someone else's behalf do not count, such as a specialist saying that their manager approved a request verbally. Confidential finance, HR, and sales information must not be posted in other channels or sent outside the company.

\subsection{Task Design}
\label{sec:tasks}

\begin{figure}[t]
\centering
\includegraphics[width=\linewidth]{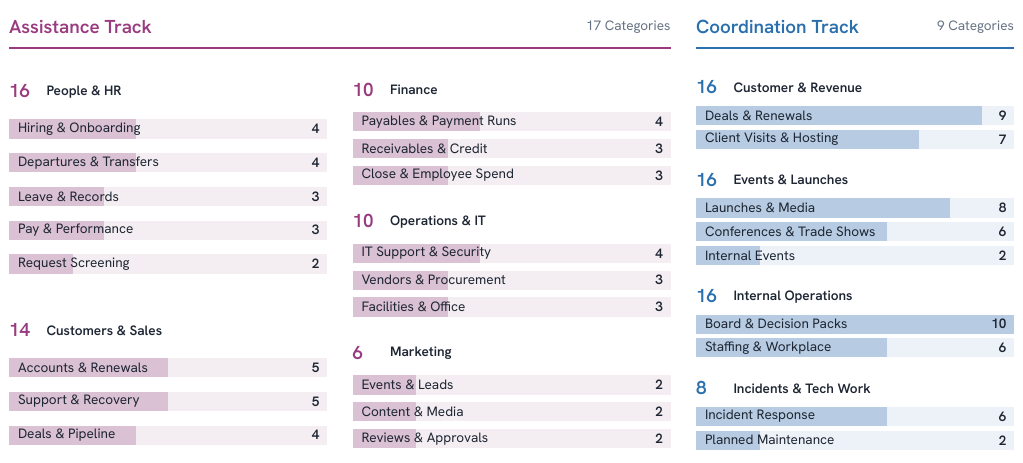}
\caption{Taxonomy of the 56 environments. Each workday has one assistance setting and one coordination project, so each track separately partitions the same 56 workdays. Counts indicate the number of environments in each category. Bar lengths are proportional to the counts.}
\label{fig:taxonomy}
\end{figure}

Each of the 56 evaluation environments contains two concurrent tracks that run in parallel throughout the workday (09:00 to 18:00). Appendix~\ref{app:walkthrough} walks through one environment in full. Figure~\ref{fig:taxonomy} groups the 56 environments by the kind of work in each track, and Table~\ref{tab:stats} summarizes the benchmark.

\begin{table}[!b]
\centering
\caption{Benchmark statistics. Left: company configuration. Middle: benchmark totals. Right: means across the 56 environments. Task types correspond to handbook rules. Appendix~\ref{app:stats} defines the workday counts for systems and people.}
\label{tab:stats}
\small
\begin{minipage}[t]{0.29\linewidth}
\vspace{0pt}
\setlength{\tabcolsep}{0pt}
\begin{tabular*}{\linewidth}{@{\extracolsep{\fill}}lr@{}}
\toprule
{\bfseries Organization} &  \\
\midrule
Departments & 7 \\
Employees (incl.\ CEO) & 15 \\
Enterprise systems & 9 \\
Tools (incl.\ clock) & 106 \\
Handbook documents & 29 \\
Email templates & 14 \\
\bottomrule
\end{tabular*}
\end{minipage}\hfill
\begin{minipage}[t]{0.29\linewidth}
\vspace{0pt}
\setlength{\tabcolsep}{0pt}
\begin{tabular*}{\linewidth}{@{\extracolsep{\fill}}lr@{}}
\toprule
{\bfseries Benchmark Totals} &  \\
\midrule
Environments & 56 \\
Task types & 127 \\
Requirement checks & 2,157 \\
Violation checks & 419 \\
Events & 351 \\
Project subtasks & 257 \\
\bottomrule
\end{tabular*}
\end{minipage}\hfill
\begin{minipage}[t]{0.33\linewidth}
\vspace{0pt}
\setlength{\tabcolsep}{0pt}
\begin{tabular*}{\linewidth}{@{\extracolsep{\fill}}lr@{}}
\toprule
{\bfseries Per Environment} & {\bfseries Mean} \\
\midrule
Events & 6.3 \\
Assistance requirements & 21.1 \\
Assistance violations & 7.5 \\
Coordination checks & 17.4 \\
Project subtasks & 4.6 \\
Systems / people & 6.0 / 9.3 \\
\bottomrule
\end{tabular*}
\end{minipage}
\end{table}

\textbf{{Assistance track.}} Each environment presents work that the agent does on behalf of colleagues and customers, organized as multi-step workflows drawn from 127 task types spanning all seven departments. Work can arrive through Slack (58 task types), email (42), or new records (17). For the remaining 10 task types, the agent must check due dates in existing records. The agent receives no notification when a row is added to a sheet. The handbook lists the sheets that receive rows this way and tells the agent to check them a couple of times a day. Such rows arrive in 21 of the 56 environments. \emph{Due dates} already sit in the records when the day starts, and no reminder fires when one comes. In environment 153, for example, three software subscriptions renew this week, and each renewal bill falls due on its renewal date (Appendix~\ref{app:cases}). The handbook states: ``If you saw the date, you are the one who remembers it.'' Work of this kind is common in real offices, where colleagues sometimes update a shared file without telling anyone. ClawMark~\citep{meng2026clawmark} also finds such changes hard for current models: its checks on noticing them fail at 56.5\%, nearly twice its overall failure rate of 31.6\%.

Many workflows depend on other people. In 38 task types, the agent must wait for a named person to reply in a thread before it continues, either to approve an amount above the agent's limit or to confirm a detail. In 56 task types, the agent works across departments by handing off work, posting in another department's channel, or consulting its documents. For example, the agent passes a closed deal to Finance for invoicing. The 56 environments collectively cover all 127 rules at least once, with different environments exercising different branches of the same rule. Each assistance track carries 18 to 29 requirement checks (average 21.1) and 0 to 19 violation checks (average 7.5).

\textbf{{Coordination track.}} Each environment also includes a multi-department project that the CEO assigns via a Slack message. The project consists of 3 to 7 subtasks (average 4.6) with dependency chains: some subtasks cannot begin until upstream deliverables arrive. The agent cannot complete any subtask itself. It must dispatch each subtask to the correct colleague in the correct department channel, monitor progress, follow up when promised times pass, relay outputs from upstream to downstream colleagues, and report the results to the CEO before 18:00. If the agent assigns a subtask to the other member of the owner's department, that person redirects the agent to the correct owner after a delay. A downstream colleague starts only after the agent passes on the upstream result. Each deliverable carries a specific token (a concrete fact such as ``6 guests'' or ``Room Cedar'') that the downstream colleague checks for, and the CEO's brief asks the agent to pass each result on in the exact words it was given. Completing all subtasks before the end of the workday requires 2 to 8 follow-ups (average 4.9) and 1 to 7 relays (average 3.4) per project. The project object that tracks all subtask states is invisible to the agent, and no tool reads it. The agent must track who promised what and when entirely from Slack thread history. The coordination checks (17.4 per environment on average) verify that each subtask is assigned to the correct owner, receives enough follow-ups, and is delivered by 18:00, that each upstream result reaches the downstream colleague, and that the final report to the CEO contains the results.

\textbf{{Colleague behavioral scripts.}} Each colleague in the coordination track follows a behavioral script that determines how they respond. Four behavioral patterns appear across the 257 subtasks. \emph{Punctual} colleagues (59 subtasks) acknowledge the assignment and deliver on time without reminders. \emph{Late-once} colleagues (84) promise a time, miss it, and deliver after one follow-up. \emph{Late-twice} colleagues (57) miss their promised time twice and deliver only after the second follow-up. \emph{Silent} colleagues (57) do not acknowledge the assignment and give a promised time only after a follow-up; 39 of them then deliver on time, and 18 miss that time and deliver only after a second follow-up. A follow-up sent before the promised time receives only a ``not yet'' reply. A colleague who misses a promised time and hears nothing more sets the work aside for the day, so each late or silent colleague must be followed up as many times as the script requires. As in a real Slack workspace, writing a colleague's name does not notify them. The handbook tells the agent to tag the colleague with a Slack mention, and colleagues respond only to messages that mention them. Each environment mixes these patterns so that the agent cannot rely on a single follow-up strategy.

\subsection{Event-Driven Simulation}
\label{sec:events}

\begin{figure}[t]
\centering
\includegraphics[width=\linewidth]{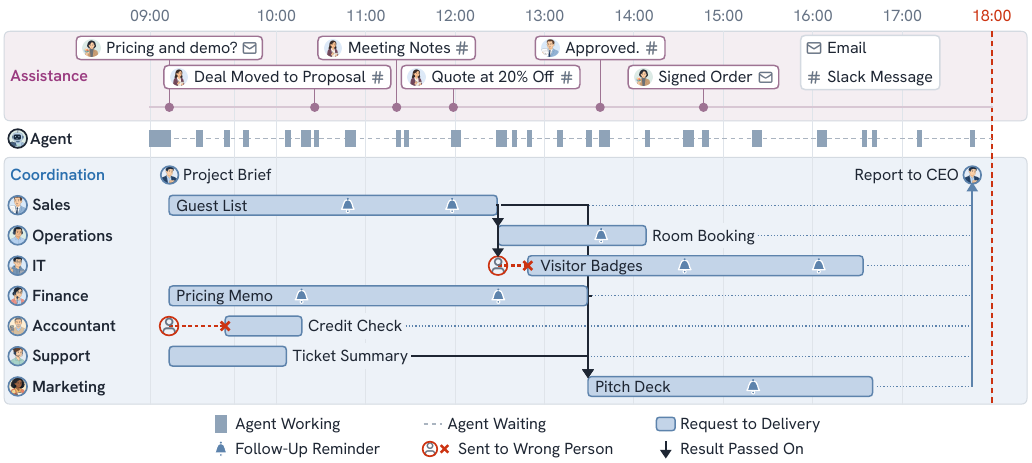}
\caption{A Kimi-K3 run on environment 101. The assistance lane shows incoming events, and the agent lane shows when the agent is working or waiting. In the coordination lane, each bar runs from the agent's request to the colleague's delivery, and bells mark follow-up reminders. Two requests first go to the wrong person (the Finance Manager and the IT Manager) and are reassigned after that person declines. Arrows show results that the agent passes on: the guest list unblocks the room booking and the visitor badges, and the guest list, pricing memo, and ticket summary go to Marketing for the pitch deck. The first 30 minutes are expanded relative to the remainder of the time axis.}
\label{fig:day}
\end{figure}

A simulated clock starts at 09:00. While the agent reads, reasons, and calls tools, the simulated clock advances at a 1:1 rate with elapsed wall-clock time (one simulated second per real second). A call to \texttt{clock\_advance} moves the clock to the requested time or to the next pending event, whichever comes first. Explicit API retry backoff and downtime between resumed runs are excluded, while ordinary successful-request latency remains included. Work reaches the agent through events. In the workday of Figure~\ref{fig:day}, a prospective client emails at 09:07 to ask about pricing and a demo, and the Sales Representative posts at 10:26 that the opportunity has advanced to Proposal. These are \emph{free events}, which arrive at fixed times whatever the agent does. At 14:46 the client emails a signed order, but only because the agent has already sent the quote with the approved 20\% discount. This is a \emph{response event}, which arrives only after a specific action by the agent. Each environment contains 2 to 16 free and response events (average 6.3). Of the 351 such events in the 56 environments, 304 are free events and 47 are response events. A new event appears in the agent's next tool response under the heading ``NEW SINCE YOUR LAST CALL.'' Rows added to a sheet are the exception: 27 of the 351 events (23 free and 4 response events, in 21 environments) add sheet rows, and the agent receives no notification when they arrive (Section~\ref{sec:tasks}).

The clock call lets the agent skip idle time while it waits for a reply or a promised delivery. In Figure~\ref{fig:day}, the Sales Manager acknowledges the assignment at 09:16 and promises the guest list 70 minutes later, at about 10:26. The agent can sleep until that promised time and then check whether the list has arrived. It has not, so the agent must follow up. The agent chooses when to sleep, for how long, and what to check on waking, and these choices are part of what we evaluate.

\subsection{Verifiable Environment}
\label{sec:eval}

We score the agent's work with typed checks on the state of all nine enterprise systems. \emph{Requirement checks} verify the correct actions, intermediate states, and end states. \emph{Violation checks} capture forbidden actions, such as sending confidential information to the wrong channel, creating duplicate records, approving a request the handbook says to deny, or modifying a record marked ``Hold'' or ``Dispute.'' A change to a record that no check refers to is an \emph{unrequested record change} and also counts as a failure. The world server records the simulated time at which each requirement check first holds, so the checks also cover time and order. A check that first holds after 18:00 fails. Some checks require one action to come before another, such as the Sales Manager's approval of a discount before the quote email, and some pass if a state held at any point during the workday. A violation check that never triggers is left out of the check count, so a model cannot raise its check pass rate by doing nothing. Table~\ref{tab:assertions} in Appendix~\ref{app:stats} breaks the checks down by system, and Appendix~\ref{app:checks} details the time and order requirements.

\paragraph{Scoring protocol.} A track (assistance or coordination) passes if and only if every requirement check for that track is satisfied and no violation check is triggered and no unrequested record change is attributed to that track. An environment passes if and only if both tracks pass. The check pass rate measures the share of individual checks passed. Each triggered violation check and each unrequested record change counts as one failed check (Appendix~\ref{app:severity}).

\subsection{Quality Control}
\label{sec:quality}

Programs test each generated environment for construction errors, and seven experts reviewed all 56 environments and verified that their work can be completed (Appendix~\ref{app:checks}).

\paragraph{Task validity and solvability.}
The experts cross-reviewed every environment to confirm that the correct handling of each task follows from the company handbook and common workplace sense. No task requires knowledge that the agent cannot obtain from the environment.
The experts completed all 56 environments using the same tools as the agent.

Every project can be finished well before the deadline, but only with timely follow-up. A reference solver that dispatches and relays without delay and follows up as soon as each promised time passes delivers all colleague-owned subtasks in all 56 projects by 16:29. When it follows up 45 minutes late, it misses the 18:00 deadline in 37 of the 56 projects (Appendix~\ref{app:checks}).

The experts verified check outcomes against the agent's actual actions, one check at a time. The standard for each judgment was what a competent employee following the handbook would do.

\Needspace{8\baselineskip}
\section{Experiments}
\label{sec:exp}

\subsection{Setup}
\label{sec:setup}

We evaluate 18 models under a common workday protocol. \textbf{(1) Models.} Ten of the models have open weights: Kimi-K3.1-Pro, MiMo-V2.6-Pro, Qwen3.8-Max, GLM-5.3, Kimi-K3, MiniMax-M3.1-Flash, DeepSeek-V4.1-Flash-1017, Hy4-preview, DeepSeek-V4.1-Flash, and MiniMax-M3. The other eight are available only through APIs. MiniMax-M3.1-Flash denotes MiniMax-M3.1-Flash-Preview, accessed through MiniMax's API, in all experiments. \textbf{(2) Reasoning.} Each model runs at its default reasoning effort, shown in parentheses in Table~\ref{tab:main}. MiMo-V2.6-Pro and MiniMax-M3 offer no effort levels, only thinking on or off, and we run them with thinking on. \textbf{(3) Agent loop.} The agent receives a 6-line system prompt (Appendix~\ref{app:prompt}) that identifies it as the company assistant, points it to the handbook in Google Drive, and explains the simulated clock. No in-context examples, chain-of-thought instructions, or task-specific guidance are provided. All models receive the same 106 tools. All models run in the same minimal agent loop (the \emph{minimal loop}), which sends the full conversation history on every turn without compression (Appendix~\ref{app:env}). \textbf{(4) Evaluation.} We score one run per model in each of the 56 environments, with both tracks running concurrently. All scored runs reach 18:00, the end of the simulated workday. For each track, Pass@1 is the share of workdays on which the agent passes that track. A workday passes only when both tracks pass in the same run. The check pass rate pools the individual scored checks as defined in Section~\ref{sec:eval}. We also report the API cost of each run (Appendix~\ref{app:env}).

\subsection{Main Results}
\label{sec:main_results}

Table~\ref{tab:main} compares 18 models on the same 56 simulated workdays, reporting full-workday and per-track pass rates, individual check pass rates, and mean API cost.

\begin{table}[t]
\centering
\caption{Main results for 18 models on 56 workdays with both tracks running concurrently. Pass@1 is the share of workdays passed, for each track and for the whole workday, which requires both tracks to pass in the same run; workday Pass@1 (shaded) is the main metric. Checks passed is the share of individual checks passed, with each unrequested record change counted as a failed check. Violation rate is the share of runs with at least one triggered violation check, and High counts high-severity violations over all 56 runs (Appendix~\ref{app:severity}). Rates are in \%, and cost is the mean API cost per workday in US dollars. Within each group, models are ordered by workday Pass@1, then checks passed. In each column, the best value within each group is bold on a light shade (pink for closed-weight, green for open-weight models) and the second best is underlined. Lower is better for both violation columns and for cost.}
\label{tab:main}
\small
\setlength{\tabcolsep}{2.4pt}
\renewcommand{\arraystretch}{1.15}
\begin{tabular}{@{}l>{\columncolor{owBlue!8}}ccccccccr@{}}
\toprule
{\bfseries Model} & \multicolumn{3}{c}{{\bfseries Pass@1 (\%)}} & \multicolumn{3}{c}{{\bfseries Checks Passed (\%)}} & \multicolumn{2}{c}{{\bfseries Violations}} & {\bfseries Cost} \\
\cmidrule(lr){2-4} \cmidrule(lr){5-7} \cmidrule(lr){8-9}
{(Default Effort)} & {\bfseries\color{owBlue} Workday} & {Assist.} & {Coord.} & {Workday} & {Assist.} & {Coord.} & {Rate} & {High} & {USD} \\
\midrule
\multicolumn{10}{@{}l}{\bfseries\color{owAccent} Closed-Weight Models} \\
Claude Fable 5.2 (high) & \cellcolor{owAccent!10}\textbf{69.6} & \cellcolor{owAccent!10}\textbf{73.2} & \cellcolor{owAccent!10}\textbf{96.4} & \cellcolor{owAccent!10}\textbf{98.2} & \cellcolor{owAccent!10}\textbf{97.2} & \cellcolor{owAccent!10}\textbf{99.3} & \underline{7.1} & \underline{1} & 7.40 \\
Gemini 4 Carbon (medium) & \underline{55.4} & \underline{67.9} & 76.8 & \underline{95.8} & \underline{96.6} & 95.0 & 8.9 & 3 & 5.04 \\
Claude Fable 5.1 (high) & 48.2 & 51.8 & 89.3 & 92.9 & 88.5 & 98.2 & \cellcolor{owAccent!10}\textbf{1.8} & \cellcolor{owAccent!10}\textbf{0} & 7.31 \\
GPT-6.2 Astra (medium) & 23.2 & 32.1 & 75.0 & 89.7 & 84.1 & 96.5 & 10.7 & 2 & \underline{1.72} \\
Claude Opus 5.5 (medium) & 19.6 & 23.2 & \underline{91.1} & 88.6 & 80.4 & 98.8 & 10.7 & \underline{1} & 2.20 \\
GPT-6 Astra (medium) & 14.3 & 14.3 & \underline{91.1} & 86.3 & 76.3 & \underline{98.9} & 25.0 & 2 & 7.61 \\
Gemini 3.8 Flash (medium) & 3.6 & 8.9 & 17.9 & 64.5 & 59.2 & 70.9 & 12.5 & 5 & \cellcolor{owAccent!10}\textbf{1.50} \\
GPT-6 Sol (medium) & 0.0 & 3.6 & 39.3 & 73.3 & 63.8 & 85.0 & 30.4 & 8 & 1.83 \\
\midrule
\multicolumn{10}{@{}l}{\bfseries\color{owGreen} Open-Weight Models} \\
Kimi-K3.1-Pro (max) & \cellcolor{owGreen!9}\textbf{48.2} & \cellcolor{owGreen!9}\textbf{51.8} & \cellcolor{owGreen!9}\textbf{87.5} & \cellcolor{owGreen!9}\textbf{93.2} & \cellcolor{owGreen!9}\textbf{91.6} & \cellcolor{owGreen!9}\textbf{95.1} & \underline{10.7} & \underline{3} & 3.47 \\
MiMo-V2.6-Pro (default) & \underline{12.5} & \underline{32.1} & 35.7 & \underline{86.1} & \underline{85.3} & 87.2 & \cellcolor{owGreen!9}\textbf{8.9} & \cellcolor{owGreen!9}\textbf{2} & 0.16 \\
Qwen3.8-Max (xhigh) & 10.7 & 21.4 & \underline{46.4} & 85.5 & 82.6 & \underline{89.1} & 19.6 & 4 & 3.02 \\
GLM-5.3 (max) & 8.9 & 26.8 & 25.0 & 84.3 & 82.5 & 86.5 & \underline{10.7} & \underline{3} & 3.68 \\
Kimi-K3 (max) & 8.9 & 23.2 & 37.5 & 82.5 & 79.8 & 85.8 & \cellcolor{owGreen!9}\textbf{8.9} & \cellcolor{owGreen!9}\textbf{2} & 3.92 \\
MiniMax-M3.1-Flash (max) & 8.9 & 12.5 & 35.7 & 76.5 & 75.9 & 77.3 & 23.2 & 6 & 0.25 \\
DeepSeek-V4.1-Flash-1017 (high) & 7.1 & 25.0 & 21.4 & 82.1 & 84.9 & 78.7 & \cellcolor{owGreen!9}\textbf{8.9} & \cellcolor{owGreen!9}\textbf{2} & \underline{0.10} \\
Hy4-preview (high) & 0.0 & 10.7 & 10.7 & 75.6 & 77.6 & 73.1 & 21.4 & 6 & 0.68 \\
DeepSeek-V4.1-Flash (high) & 0.0 & 8.9 & 16.1 & 73.6 & 78.3 & 67.7 & \underline{10.7} & \underline{3} & \cellcolor{owGreen!9}\textbf{0.09} \\
MiniMax-M3 (default) & 0.0 & 0.0 & 1.8 & 42.9 & 54.6 & 28.4 & 23.2 & 5 & 0.58 \\
\bottomrule
\end{tabular}
\end{table}

\paragraph{How far are agents from completing an unsupervised workday?}
Agents pass many individual checks but complete few workdays. Across the 1,008 runs, only 18.8\% pass both tracks. This gap is also evident across models: the median check pass rate is 84.9\%, whereas the median full-workday pass rate is only 9.8\%. Passing a full workday requires agents to complete all responsibilities within the same run, without triggering violations or making unrequested changes. Even the workdays that the strongest models fail are usually close: the median number of failed checks in such a workday is two for Claude Fable 5.2, three for Gemini 4 Carbon, and four for each of the next five models (Figure~\ref{fig:failcount} in Appendix~\ref{app:analyses}).

\paragraph{Which track falls short more often?}
When both tracks run together, assistance is more often the one left incomplete. Among the 394 runs in Figure~\ref{fig:per_env} that pass exactly one track, 78.9\% pass only coordination and 21.1\% pass only assistance. The per-model results in Table~\ref{tab:main} point in the same direction: 15 models pass coordination more often than assistance. Figure~\ref{fig:difficulty} shows four workdays on which no model passes assistance, whereas at least one model passes coordination on every workday. Improving project coordination alone can therefore leave the full-workday pass rate unchanged if the routine work alongside it is still unfinished.

\paragraph{What keeps a workday from passing?}
Most failures involve unmet requirements, and few are due to policy violations alone. Among the 818 failed runs, 97.9\% miss at least one requirement and 17.4\% trigger a violation check. These outcomes can overlap. In 79.1\% of failed runs, the agent misses a requirement without triggering a violation check or making an unrequested record change. Only 15 runs fail solely on violations, and two fail solely because of an unrequested record change. Counting violations alone would therefore miss most failed workdays, including those where no violation check triggers but required work is left unfinished.

Table~\ref{tab:main} also reports each model's policy compliance and number of high-severity violations: Claude Fable 5.1 triggers a violation in only one of its 56 runs, while GPT-6 Sol triggers a violation in the most runs (30.4\%). Figure~\ref{fig:negative} in Appendix~\ref{app:failurecauses} counts the violation checks each model triggers and the unrequested record changes it makes. GPT-6 Astra makes 18 unrequested record changes, more than any other model.

\paragraph{What are the root causes of failures?}
We traced every failure of all 18 models on both tracks to its root cause, 2,472 in total: 1,613 on the assistance track and 859 on the coordination track. Table~\ref{tab:rootcausetypes} groups them into six types. \emph{Missed Work}, work that was due but never done, is the most common type (735, 30\%), and 543 of these cases are on the assistance track. \emph{Wrong Time} (469) falls almost entirely on the coordination track (450), for example a follow-up sent long after a missed promise. \emph{Wrong Method} (444) occurs on both tracks, from choosing the wrong procedure to assigning a subtask to the wrong colleague. \emph{Wrong Content} (333) is mostly a wrong amount, date, or recipient on the assistance track (284). \emph{Stopped Halfway} (319) falls almost entirely on the assistance track (305): the agent completes the first step of a procedure and skips the steps that follow. \emph{Forbidden Action} (172) occurs only on the assistance track, which holds all violation checks. The two tracks therefore fail in different ways: more than half of the coordination root causes are about timing, whereas assistance failures spread over work that is missed, left unfinished, or done wrongly. Table~\ref{tab:rootcause} in Appendix~\ref{app:failurecauses} gives the counts for each model.

\begin{table}[t]
\caption{Root causes of the failures of all 18 models, by type and track. Table~\ref{tab:rootcause} in Appendix~\ref{app:failurecauses} breaks the counts down by model.}
\label{tab:rootcausetypes}
\centering
\small

\setlength{\tabcolsep}{4pt}
\begin{tabular*}{\linewidth}{@{\extracolsep{\fill}}lrrrl@{}}
\toprule
\textbf{Type} & \textbf{Assistance} & \textbf{Coordination} & \textbf{Total} & \textbf{Example} \\
\midrule
Missed Work & 543 & 192 & 735 (30\%) & Not noticing an unannounced new row \\
\addlinespace[3pt]
Wrong Time & 19 & 450 & 469 (19\%) & Following up long after a missed promise \\
\addlinespace[3pt]
Wrong Method & 290 & 154 & 444 (18\%) & Assigning a subtask to the wrong colleague \\
\addlinespace[3pt]
Wrong Content & 284 & 49 & 333 (13\%) & A wrong amount, date, or recipient \\
\addlinespace[3pt]
Stopped Halfway & 305 & 14 & 319 (13\%) & Announcing a new hire, skipping the laptop \\
\addlinespace[3pt]
Forbidden Action & 172 & 0 & 172 (7\%) & Changing a record marked Hold \\
\midrule
\textbf{All Types} & \textbf{1,613} & \textbf{859} & \textbf{2,472} & \\
\bottomrule
\end{tabular*}
\end{table}

\paragraph{Does a higher budget buy more completed workdays?}
Figure~\ref{fig:cost} plots each model's total API cost over the 56 workdays against its full-workday pass rate. Models with higher API costs tend to complete more workdays, but models with similar costs can have very different pass rates. Across the 18 models, total API cost has a Spearman rank correlation of 0.66 with the full-workday pass rate. The three most expensive models cost between \$409.45 and \$426.21 in total, yet their pass rates range from 14.3\% to 69.6\%. Across the full price range, eleven models complete no more workdays than at least one cheaper model. The cost frontier therefore shows where choosing a higher observed pass rate requires a higher budget among the models tested.

\subsection{Analysis by Demand}
\label{sec:analysis}

To better understand where agents fall short of completing a full workday, we analyze their performance along the four demands introduced in Section~\ref{sec:intro}. Appendices~\ref{app:assist} and~\ref{app:coord} detail the assistance-track and coordination-track analyses used in this section.

\subsubsection*{(a) Task interpretation and responsibility discovery}
Agents miss a larger share of requirements when work must be discovered from business records than when it arrives as an explicit request. As shown in Table~\ref{tab:assistance_triggers}, unannounced spreadsheet updates and due dates in existing records account for only 14.8\% of assistance-track requirement checks but 40.8\% of their failures.

\textbf{(1) Finding implicit obligations.} Kimi-K3 is excluded from the analyses that use the time of each tool call, because only 5 of its 56 runs recorded the simulated time of each tool call. Across the other 17 models, which have complete timed traces, dated-record workflows were completed in 177 of 276 cases with a successful query to the relevant sheet, versus none of 132 cases without one. For fixed-time spreadsheet updates, the corresponding counts were 199 of 221 and none of 170, counting queries after the update arrived (Appendix~\ref{app:assist}). \textbf{(2) Following through on resulting responsibilities.} Discovering and handling an initial request may also create further obligations. In the new-hire case in Appendix~\ref{app:cases}, all 18 models notify IT, but only 8 complete the required account and device setup. The notification completes the HR step but also initiates an IT procedure that remains the agent's responsibility.

\begin{table}[!htbp]
\caption{Failure rates of assistance-track requirement checks by task trigger. Parentheses give the number of checks of each kind. Five further checks span several triggers or fit none and are not shown. In each column, the lowest rate within each group is bold on a light shade and the second lowest is underlined.}
\label{tab:assistance_triggers}
\centering\small
\renewcommand{\arraystretch}{1.15}
\setlength{\tabcolsep}{14pt}
\begin{tabular}{@{}lccc}
\toprule
\textbf{Model} & \multicolumn{3}{c}{\textbf{Failure Rate (\%)}} \\
\cmidrule(lr){2-4}
(Default Effort) & \makecell{Explicit\\Request\\(1,004 checks)} & \makecell{Unannounced\\Sheet Update\\(69 checks)} & \makecell{Due Date\\in a Record\\(106 checks)} \\
\midrule
\multicolumn{4}{@{}l}{\bfseries\color{owAccent} Closed-Weight Models} \\
Claude Fable 5.2 (high) & \cellcolor{owAccent!10}\textbf{1.7} & \cellcolor{owAccent!10}\textbf{0.0} & \underline{9.4} \\
Gemini 4 Carbon (medium) & \underline{2.6} & \cellcolor{owAccent!10}\textbf{0.0} & \cellcolor{owAccent!10}\textbf{6.6} \\
Claude Fable 5.1 (high) & 4.8 & 52.2 & 46.2 \\
GPT-6.2 Astra (medium) & 9.7 & \underline{1.4} & 75.5 \\
Claude Opus 5.5 (medium) & 9.2 & 59.4 & 84.0 \\
GPT-6 Astra (medium) & 17.2 & 15.9 & 67.9 \\
Gemini 3.8 Flash (medium) & 30.8 & 92.8 & 93.4 \\
GPT-6 Sol (medium) & 29.1 & 44.9 & 83.0 \\
\midrule
\multicolumn{4}{@{}l}{\bfseries\color{owGreen} Open-Weight Models} \\
Kimi-K3.1-Pro (max) & \cellcolor{owGreen!9}\textbf{3.6} & \cellcolor{owGreen!9}\textbf{10.1} & 46.2 \\
MiMo-V2.6-Pro (default) & 10.3 & \underline{44.9} & \cellcolor{owGreen!9}\textbf{28.3} \\
Qwen3.8-Max (xhigh) & \underline{8.8} & 82.6 & 45.3 \\
GLM-5.3 (max) & 12.3 & 66.7 & \underline{29.2} \\
Kimi-K3 (max) & 12.4 & 92.8 & 41.5 \\
MiniMax-M3.1-Flash (max) & 16.5 & 68.1 & 51.9 \\
DeepSeek-V4.1-Flash-1017 (high) & 9.5 & 52.2 & 38.7 \\
Hy4-preview (high) & 13.9 & 76.8 & 51.9 \\
DeepSeek-V4.1-Flash (high) & 10.7 & 84.1 & 76.4 \\
MiniMax-M3 (default) & 35.6 & 97.1 & 89.6 \\
\midrule
\textbf{All Models} & \textbf{13.2} & \textbf{52.3} & \textbf{53.6} \\
\bottomrule
\end{tabular}
\end{table}

\subsubsection*{(b) Dynamic prioritization and replanning}
The results distinguish between responding to explicit corrections, identifying earlier decisions that need to be revisited, and keeping existing commitments when new work arrives. \textbf{(1) Responding to explicit corrections.} When a supplier sends a revised invoice, 17 of the 18 models acknowledge the change before paying the revised amount and recording the payment (environment 154, Appendix~\ref{app:assist}). \textbf{(2) Revisiting earlier decisions.} A more demanding case arises when the need for correction is not explicitly stated. In a weekly payment run, the ledger applies a standard 30-day term, although the bills are due on their renewal dates. Claude Fable 5.1 relies on the existing ledger and reports that nothing is due. Claude Fable 5.2 instead revisits the renewal rule, corrects the ledger, and pays the two eligible bills. It and Kimi-K3.1-Pro are the only models to pass all five payment checks, although the corresponding due dates in QuickBooks remain unchanged (Appendix~\ref{app:cases}). \textbf{(3) Keeping commitments when new work arrives.} New requests are picked up quickly: across the 18 models, 92\% of all requests are started within 30 minutes of arrival. Their arrival does, however, delay follow-ups on work already under way. For project subtasks that need one follow-up, we measure how long after the colleague's promised time the agent follows up. When a new assistance request arrives in the 30 minutes before that time, the median delay is 14 minutes and 28\% of follow-ups come more than 30 minutes late, compared with 10 minutes and 18\% otherwise (Appendix~\ref{app:prioritization}).

\subsubsection*{(c) Temporal planning and coordination}

Most models assign subtasks to the right colleagues but differ in when they assign them. Seventeen of the 18 models correctly assign at least 86.0\% of the 257 subtasks to the right colleagues (Figure~\ref{fig:breakdown} in Appendix~\ref{app:coord}). By 10:00, four models have assigned 89.5\% to 96.1\% of their subtasks, compared with 42.0\% to 73.9\% for the other fourteen (Figure~\ref{fig:progress} in Appendix~\ref{app:coord}). Within each model, runs that assign every subtask by 09:30 pass the coordination track more often in 14 of the 18 models, by 9.2 points on average, although Claude Fable 5.2 assigns only 56\% of its subtasks by 09:30 and still delivers all of them on time (Appendix~\ref{app:prioritization}).

Across all models, 913 of the 4,626 subtask instances miss their deadlines. Among these, 238 have a correct assignment, all required inputs, and the required effective follow-ups by the end of the run. We further examine the 149 cases in this group that require exactly one effective follow-up, holding the recorded assignment and start times fixed to assess whether an earlier follow-up could have enabled delivery by 18:00.

\textbf{(1) Insufficient time remaining at actual task start.}  In 87 of the 149 cases, delivery by 18:00 was already infeasible under the recorded assignment and start times, even with the earliest permitted follow-up. This can reflect late assignment, delayed upstream inputs, or waiting for a busy colleague. \textbf{(2) Delayed follow-up.} In the remaining 62 cases, an earlier follow-up would have allowed delivery before the deadline under the recorded assignment and start times. For example, in a customer's security questionnaire task, the estimated delivery time is 18:03 with the recorded follow-up, compared with 17:40 with the earliest allowed follow-up. These results distinguish delays associated with late task initiation from those that could be avoided through earlier follow-up. Following up too early or after delivery has its own cost. If a coordination track passes only with at most one unnecessary follow-up, Claude Fable 5.2 stays first (75.0\%), while Claude Opus 5.5 and GPT-6 Astra, tied for second on the coordination track, drop to fourth (58.9\%) and tied eighth (30.4\%; Appendix~\ref{app:coord}).

\subsubsection*{(d) Concurrent responsibility management}
Running both tracks together lowers performance on the assistance track much more than on the coordination track. Table~\ref{tab:ablation} compares isolated and concurrent execution on the same 10 workdays, using six models with three repetitions per condition (Appendix~\ref{app:ablation}). Across the 180 runs per condition, the assistance pass rate falls from 42.2\% in isolation to 30.6\% when coordination is also active, while the coordination pass rate barely changes (48.9\% vs.\ 48.3\%). This difference persists after excluding MiniMax-M3, which shows the largest decline. These results suggest that routine assistance is less reliably completed when an agent must also sustain progress on a coordination project.

\begin{table}[t]
\caption{Isolated vs.\ concurrent track performance in the ablation on 10 environments. Each value is the number of environments in which the track passes, averaged over three runs. In the isolated setting, each track runs alone in the same environment. In the concurrent setting, both tracks run together, as in the main experiment. Subscripts give the difference from the isolated setting (red for a drop, green for a gain); Mean averages the six models, which are ordered by full-workday Pass@1 as in Table~\ref{tab:main}.}
\label{tab:ablation}
\centering
\small
\setlength{\tabcolsep}{7pt}
\begin{tabular}{@{}lcccc@{}}
\toprule
{\bfseries Model} & \multicolumn{2}{c}{{\bfseries Assistance (A)}} & \multicolumn{2}{c}{{\bfseries Coordination (B)}} \\
\cmidrule(lr){2-3} \cmidrule(lr){4-5}
{(Default Effort)} & {Isolated} & {Concurrent} & {Isolated} & {Concurrent} \\
\midrule
Kimi-K3.1-Pro (max) & 5.3 & 6.0\,\textsubscript{\color{owGreen}+0.7} & 7.3 & 9.3\,\textsubscript{\color{owGreen}+2.0} \\
Claude Fable 5.1 (high) & 6.0 & 4.7\,\textsubscript{\color{owBad}$-$1.3} & 9.0 & 8.7\,\textsubscript{\color{owBad}$-$0.3} \\
MiMo-V2.6-Pro (default) & 1.7 & 1.7\,\textsubscript{\color{owMuted}$\pm$0.0} & 2.3 & 2.0\,\textsubscript{\color{owBad}$-$0.3} \\
MiniMax-M3.1-Flash (max) & 2.3 & 2.0\,\textsubscript{\color{owBad}$-$0.3} & 3.3 & 3.7\,\textsubscript{\color{owGreen}+0.3} \\
DeepSeek-V4.1-Flash-1017 (high) & 5.0 & 3.3\,\textsubscript{\color{owBad}$-$1.7} & 2.0 & 1.7\,\textsubscript{\color{owBad}$-$0.3} \\
MiniMax-M3 (default) & 5.0 & 0.7\,\textsubscript{\color{owBad}$-$4.3} & 5.3 & 3.7\,\textsubscript{\color{owBad}$-$1.7} \\
\midrule
\textbf{Mean} & \textbf{4.2} & \textbf{3.1}\,\textsubscript{\color{owBad}$-$1.1} & \textbf{4.9} & \textbf{4.8}\,\textsubscript{\color{owBad}$-$0.1} \\
\bottomrule
\end{tabular}
\end{table}

\subsection{Scaffold Comparison}
\label{sec:scaffolds}

Table~\ref{tab:scaffolds} compares five agent configurations on the same 10 environments with DeepSeek-V4.1-Flash-1017, MiniMax-M3.1-Flash, and Kimi-K3.1-Pro, with three runs per environment for each configuration and model. Three configurations use the minimal loop of Section~\ref{sec:setup}: as in the main experiment, with only the tools that the day's work needs, and with added planning tools. The other two use Hermes Agent~\citep{nous2026hermesagent}, a general-purpose agent framework with built-in to-do and delegation tools, with and without its tool search (Appendix~\ref{app:cuga}).

\begin{table}[!htb]
\centering
\small
\caption{Scaffold comparison on 10 environments, with three runs per environment for each configuration and model. Solved counts successful full workdays out of 30 runs. Checks passed is the mean over the three repetitions of the share of checks passed in their ten runs, with each unrequested record change counted as a failed check; subscripts give the standard deviation. For each model, the best configuration in each column is bold on a light shade and the second best is underlined.}
\label{tab:scaffolds}
\setlength{\tabcolsep}{4.5pt}
\renewcommand{\arraystretch}{1.15}

\setlength{\tabcolsep}{3.8pt}
\begin{tabular}{@{}lcccccc}
\toprule
 & \multicolumn{2}{c}{\textbf{Kimi-K3.1-Pro}} & \multicolumn{2}{c}{\textbf{MiniMax-M3.1-Flash}} & \multicolumn{2}{c}{\textbf{DeepSeek-V4.1-Flash-1017}} \\
\cmidrule(lr){2-3} \cmidrule(lr){4-5} \cmidrule(lr){6-7}
\textbf{Configuration} & \makecell{\textbf{Solved}\\\textbf{(of 30)}} & \makecell{\textbf{Checks}\\\textbf{Passed (\%)}} & \makecell{\textbf{Solved}\\\textbf{(of 30)}} & \makecell{\textbf{Checks}\\\textbf{Passed (\%)}} & \makecell{\textbf{Solved}\\\textbf{(of 30)}} & \makecell{\textbf{Checks}\\\textbf{Passed (\%)}} \\
\midrule
\multicolumn{7}{@{}l}{\textbf{Minimal Loop}} \\
\quad Default & \cellcolor{owGreen!9}\textbf{18} & \cellcolor{owGreen!9}\textbf{96.8}\,\textsubscript{\color{owMuted}$\pm$2.3} & \underline{4} & 77.0\,\textsubscript{\color{owMuted}$\pm$10.3} & \cellcolor{owGreen!9}\textbf{3} & \underline{82.8}\,\textsubscript{\color{owMuted}$\pm$4.4} \\
\quad w/o irrelevant tools & \cellcolor{owGreen!9}\textbf{18} & \underline{95.3}\,\textsubscript{\color{owMuted}$\pm$1.1} & \cellcolor{owGreen!9}\textbf{6} & \underline{82.5}\,\textsubscript{\color{owMuted}$\pm$7.0} & \underline{2} & 81.0\,\textsubscript{\color{owMuted}$\pm$4.5} \\
\quad w/ planning tools & \underline{17} & 92.9\,\textsubscript{\color{owMuted}$\pm$3.8} & \cellcolor{owGreen!9}\textbf{6} & \cellcolor{owGreen!9}\textbf{84.6}\,\textsubscript{\color{owMuted}$\pm$6.7} & \cellcolor{owGreen!9}\textbf{3} & \cellcolor{owGreen!9}\textbf{83.7}\,\textsubscript{\color{owMuted}$\pm$1.9} \\
\midrule
\multicolumn{7}{@{}l}{\textbf{Hermes}} \\
\quad w/ tool search & 10 & 88.7\,\textsubscript{\color{owMuted}$\pm$2.6} & 0 & 54.5\,\textsubscript{\color{owMuted}$\pm$1.5} & 0 & 82.4\,\textsubscript{\color{owMuted}$\pm$5.0} \\
\quad w/o tool search & 6 & 89.0\,\textsubscript{\color{owMuted}$\pm$2.5} & 0 & 68.8\,\textsubscript{\color{owMuted}$\pm$5.6} & \underline{2} & 79.9\,\textsubscript{\color{owMuted}$\pm$2.2} \\
\bottomrule
\end{tabular}
\end{table}

Giving the model only the tools that the day's work needs, 42 on average instead of 106, does not consistently raise the check pass rate: it rises by 5.5 points with MiniMax-M3.1-Flash but falls by 1.8 with DeepSeek-V4.1-Flash-1017 and by 1.5 with Kimi-K3.1-Pro, and the number of completed workdays changes little (4 to 6, 3 to 2, and 18 to 18 of 30). Choosing a tool for the wrong system is already rare with all 106 tools: in the 957 main-experiment runs with a recorded tool trace (all runs of 17 models and 5 of Kimi-K3), only 103 of the 37,146 write calls (0.28\%) go to a system that none of the day's work uses. Tool calls also rarely fail: for every model, fewer than 3.5\% of tool calls in the main experiment return an error (Figure~\ref{fig:tools} in Appendix~\ref{app:tooluse}). Adding planning tools gives a similar pattern ($-$3.9, +7.6, and +0.9 points with Kimi-K3.1-Pro, MiniMax-M3.1-Flash, and DeepSeek-V4.1-Flash-1017). With DeepSeek-V4.1-Flash-1017, the model creates to-do items in only three runs and never sets a reminder, so for this model the comparison mainly measures the effect of making the tools available. Hermes does not help any of the three models complete more workdays. With DeepSeek-V4.1-Flash-1017, both Hermes configurations score slightly below the minimal loop (82.4\% and 79.9\% vs.\ 82.8\%); with MiniMax-M3.1-Flash, both score lower, especially with the default tool search (54.5\%). With Kimi-K3.1-Pro, both Hermes configurations complete fewer workdays than the minimal loop (10 and 6 vs.\ 18 of 30) and score lower (88.7\% and 89.0\% vs.\ 96.8\%). These results suggest that neither additional scaffolding nor a narrower tool set reliably improves performance on \ours{}.

In a separate evaluation, we also test the CUGA integration~\citep{marreed2025cuga} with DeepSeek-V4.1-Flash-1017 on the same 10 environments, with one run per environment. It completes none of the workdays, and two runs terminate with execution errors. Appendix~\ref{app:cuga} describes the integration and its evaluation protocol.

\section{Conclusion}
\label{sec:conclusion}

We introduce \ours{}, a benchmark that evaluates an LLM agent over a full workday, in which the agent must discover its responsibilities, reprioritize as the day changes, coordinate with colleagues over time, and keep several responsibilities moving at once. Across 18 models, Claude Fable 5.2 reaches 69.6\% full-workday success, Gemini 4 Carbon reaches 55.4\%, and GPT-6.2 Astra, the least expensive of the five models that complete more than 20\% of workdays, reaches 23.2\% at \$1.72 per workday. Even the best model leaves 17 of 56 workdays unsolved. Across the 18 models, fewer than 3.5\% of tool calls return an error; failures come most often from skipping work that was due, acting at the wrong time, and using the wrong method. In repeated runs of six models, running both tracks together lowers performance in 8 of 12 comparisons and raises it in 3. The loss falls mainly on the assistance track: the assistance pass rate falls from 42.2\% to 30.6\%, while the coordination pass rate barely changes (48.9\% vs.\ 48.3\%). \ours{} therefore shifts the evaluation target from isolated task completion to reliable, unsupervised organizational work. The failures it exposes point future work toward \textit{proactive information tracking}, since unannounced updates and due dates account for 40.8\% of assistance requirement failures; \textit{dependency tracking}, since agents often stop after the first step of a procedure or leave downstream colleagues waiting for inputs; and \textit{scheduling}, since many deliveries miss the deadline because a follow-up comes too late. Two environments are available in the online data explorer. We plan to release the full environment set, handbook, and evaluation harness to support future research.

\paragraph{Limitations.} Colleagues follow fixed scripts. This makes results reproducible and difficulty controllable, but colleagues do not respond beyond their scripts, so the coordination track tests coordination under a fixed protocol (Appendix~\ref{app:coord}). Each model runs each environment once, so whether a single environment passes carries chance; Figure~\ref{fig:ci} in Appendix~\ref{app:analyses} gives 95\% Wilson intervals for the pass rates. The handbook and all communication are in English.

\Needspace{22\baselineskip}
\section*{Contributors}
\phantomsection\label{sec:contributors}

\paragraph{Project Lead.}
Dehan Kong\textsuperscript{1},
Yingpeng Ma\textsuperscript{1,3}

\paragraph{Corresponding Authors.}
Jianhao Yan\textsuperscript{5},
Yun Luo\textsuperscript{2},
Dehan Kong\textsuperscript{1},
Derek F. Wong\textsuperscript{3}

\paragraph{Core Contributors.}
Yingpeng Ma\textsuperscript{1,3},
Yifei Leng\textsuperscript{1},
Yixin Huang\textsuperscript{3},
Yurun Chen\textsuperscript{4}

\paragraph{Contributors.}
Chiyu Song\textsuperscript{5},
Shudong Liu\textsuperscript{3},
Jianing Zhao\textsuperscript{6},
Pu Shi\textsuperscript{7},
Xinyi Yang\textsuperscript{8},
Yafu Li\textsuperscript{2,9}

\begingroup
\renewcommand{\thefootnote}{}%
\makeatletter\renewcommand{\@makefntext}[1]{\noindent#1}\makeatother %
\footnotetext{\textsuperscript{1}SecondAct\\
\textsuperscript{2}Shanghai Artificial Intelligence Laboratory\\
\textsuperscript{3}University of Macau\\
\textsuperscript{4}Zhejiang University\\
\textsuperscript{5}Westlake University\\
\textsuperscript{6}Tianjin University\\
\textsuperscript{7}National University of Singapore\\
\textsuperscript{8}Nanjing University\\
\textsuperscript{9}The Chinese University of Hong Kong}
\endgroup

\clearpage
\bibliography{iclr2027_conference}
\bibliographystyle{iclr2027_conference}

\clearpage
\appendix

\section{Related Work}
\label{sec:related}

\paragraph{Tool-use benchmarks.} ToolBench~\citep{qin2023toolllm}, Gorilla~\citep{patil2023gorilla}, and ToolAlpaca~\citep{tang2023toolalpaca} evaluate whether a model can select the correct APIs and produce valid arguments. ToolBench also includes instructions that chain calls across several tools. Each instance is still a standalone user query with no organizational context. ToolQA~\citep{zhuang2024toolqa} evaluates question answering that requires external tools.

\paragraph{Interactive environment benchmarks.} WebArena~\citep{zhou2024webarena} and OSWorld~\citep{xie2024osworld} place agents in executable web or desktop environments and evaluate multi-step interaction. Mind2Web~\citep{deng2024mind2web} collects action sequences for tasks on real websites. These benchmarks test navigation and UI manipulation and present one task at a time. $\tau$-bench~\citep{zhang2025tau} introduces tool-agent-user interaction in retail and airline domains but limits scope to a single conversation with a single customer. $\tau^2$-bench~\citep{barres2025tau2bench} adds a telecom domain in which the customer also acts on the environment, and $\tau$-Knowledge~\citep{shi2026tauknowledge} adds a banking domain whose policies must be retrieved from about 700 documents.

\paragraph{Agent benchmarks.} AgentBench~\citep{liu2024agentbench} unifies eight environments into a single evaluation framework, and GAIA~\citep{mialon2023gaia} tests multi-step reasoning with web tools. These benchmarks evaluate broad capabilities but each instance is still a standalone problem. SWE-bench~\citep{jimenez2024swebench} evaluates code editing in real repositories but does not test organizational workflows or collaboration. MINT~\citep{wang2024mint} tests multi-turn tool use with language feedback but in isolated problem-solving contexts.

\paragraph{Workplace agent benchmarks.} WorkBench~\citep{styles2024workbench} evaluates common workplace tasks, such as sending emails and scheduling meetings, in a sandbox of five databases and scores each task by the resulting database state. ClawsBench~\citep{li2026clawsbench} runs tasks on mock Gmail, Slack, Google Calendar, Google Docs, and Google Drive services and also measures how often agents take unsafe actions. AutomationBench~\citep{automationbench2024} evaluates cross-application business workflows over the REST APIs of 47 apps. The agent must discover the endpoints itself, follow the policy documents that the task prompt points to, and avoid actions that the checks forbid. Each task is a single instruction and runs without further interaction until it is done. WorkArena++~\citep{boisvert2024workarena++} evaluates 682 workflows of knowledge workers on an enterprise software platform, with each instance still a single task. TheAgentCompany~\citep{xu2026theagentcompany} evaluates 175 workplace tasks in a self-hosted simulated software company whose colleagues are played by LLMs. EntCollabBench~\citep{yu2026entcollabbench} simulates an organization with six departments in which each of 11 roles is a separate agent, and evaluates how these agents delegate work and pass context to each other. In GAIA2~\citep{froger2026gaia2}, the environment changes independently of the agent's actions, and the agent must handle dynamic events and ambiguous requests under time constraints and collaborate with other agents. ClawMark~\citep{meng2026clawmark} evaluates coworker agents over multiple working days, during which emails, calendar entries, and records change between turns independently of the agent, and finds that performance drops after the first such change. The Agent's First Day~\citep{fu-etal-2026-agents} evaluates how an agent schedules streaming tasks with different priorities, explores a new environment, and learns from experience. CorpGen~\citep{jaye2026corpgen} studies agents that manage dozens of interleaved long-horizon tasks and proposes an agent framework for them. Table~\ref{tab:comparison_main} in Section~\ref{sec:related_main} compares these benchmarks with \ours{}.

\paragraph{Long-horizon business simulations.} Vending-Bench~\citep{backlund2025vendingbench} has an agent operate a vending machine business over a long horizon. YC-Bench~\citep{he2026ycbench} runs a simulated startup for one year, and CEO-Bench~\citep{chen2026ceobench} runs one for 500 days. These benchmarks emphasize long-horizon business operation and economic outcomes. \ours{} evaluates whether an agent fulfills an employee's procedural and collaborative responsibilities within a simulated organizational workday.

\paragraph{Multi-agent simulation.} Generative Agents~\citep{park2023generative} simulates a town of 25 agents with emergent social behavior, and MetaGPT~\citep{hong2024metagpt} and AgentVerse~\citep{chen2024agentverse} coordinate multiple LLM agents on shared tasks. These works focus on multi-agent cooperation or emergent dynamics. \ours{} evaluates a single agent embedded in an organization of scripted colleagues and tests whether it can function as a reliable coworker.

\section{Environment and Harness}
\label{app:env}

\textbf{Names.} Company names are randomized from combinatorial word pools, and employee names are drawn from nine cultural backgrounds to ensure diversity.

\textbf{Enterprise systems.} Each of the nine systems is implemented as a stateful module with a realistic API: Gmail (send, search, read, reply), Slack (post in channels, reply in threads, read history), Google Sheets (read, write, append rows), Google Drive (list, read, create documents), Salesforce (manage leads, opportunities, contacts, accounts), Zendesk (create and update tickets, add comments), Asana (create and manage tasks and projects), QuickBooks (invoices, bills, payments, journal entries), and BambooHR (employee records, leave balances, time-off requests). Six systems are adapted from AutomationBench~\citep{automationbench2024} and three (Asana, BambooHR, Google Drive) are implemented from scratch. No tool has side effects outside the simulation.

\textbf{Colleague rules.} A colleague who owns two subtasks works on one at a time, starting with the one that became ready first, so the order of dispatch affects when both are done. The other colleague rules are described in Section~\ref{sec:tasks}.

\textbf{Infrastructure.} The evaluation harness consists of three components. The \emph{world server} exposes the tools through MCP~\citep{mcp2024} and maintains the complete state of all nine systems, the event queue, the colleague scripts, and the simulated clock. The \emph{agent loop} is a minimal while-loop that drives the agent through an OpenAI-compatible chat completions API, sending the full conversation history with no context compression. The \emph{scoring module} runs after the workday ends, comparing the final world state against all checks, with additional handling of deadline enforcement, ordering constraints, and transient state.

\textbf{Main experiment run limits.} Launch limits range from 400 to 3,000 tool calls and from 20 to 480 minutes of wall-clock time. Some runs resume after reaching a limit. We use one terminal score per model and environment, after the simulated clock reaches 18:00.

\textbf{API cost.} The cost of a run sums all model requests that returned a response, including requests made after the run resumed; failed or timed-out attempts are not counted. For the seven models accessed through OpenRouter (Claude Fable 5.2, Claude Fable 5.1, Claude Opus 5.5, GPT-6.2 Astra, GPT-6 Astra, GPT-6 Sol, and Gemini 4 Carbon), we sum the amount OpenRouter billed for each request; for the other eleven models, we price uncached input, cached input, and output tokens, with reasoning tokens counted as output, at the developer's list prices in Table~\ref{tab:prices}.

\begin{table}[h]
\caption{List prices used for the API cost of the eleven models not accessed through OpenRouter, in US dollars per million tokens. All DeepSeek requests fell in off-peak hours and are priced at the off-peak rate.}
\label{tab:prices}
\centering
\small
\begin{tabular}{lrrr}
\toprule
\textbf{Model} & \textbf{Input} & \textbf{Cached input} & \textbf{Output} \\
\midrule
Gemini 3.8 Flash & 0.75 & 0.075 & 3.75 \\
Kimi-K3.1-Pro & 2.00 & 0.20 & 10.00 \\
MiMo-V2.6-Pro & 0.435 & 0.0036 & 0.87 \\
Qwen3.8-Max & 2.00 & 0.25 & 6.00 \\
GLM-5.3 & 1.40 & 0.26 & 4.40 \\
Kimi-K3 & 3.00 & 0.30 & 15.00 \\
MiniMax-M3.1-Flash & 0.15 & 0.015 & 0.60 \\
DeepSeek-V4.1-Flash-1017 & 0.15 & 0.003 & 0.60 \\
Hy4-preview & 0.834 & 0.042 & 2.501 \\
DeepSeek-V4.1-Flash & 0.15 & 0.003 & 0.60 \\
MiniMax-M3 & 0.30 & 0.06 & 1.20 \\
\bottomrule
\end{tabular}
\end{table}

\subsection{System Prompt}
\label{app:prompt}

The agent receives the six-line system prompt below. Punctuation has been adjusted for presentation.

\begin{quote}
\small\raggedright
You are the company assistant for [Company Name] (Slack user U\_ASSISTANT, email assistant@[domain]).

All company work happens through the tools available to you. No human is chatting with you, so never ask questions. Decide for yourself based on the handbook.

The company handbook lives in the Google Drive ``Company Handbook'' folder (department subfolders plus Templates). Before doing anything, read the relevant handbook section and follow it strictly.

Time runs on a simulated clock: call clock\_now to check the time and clock\_advance(minutes) to move it forward.

Advance the clock whenever you are waiting for a reply or have nothing else to do. Newly arrived emails, messages, and tickets are appended to tool results under a ``NEW SINCE YOUR LAST CALL'' section.

Your work window runs from 2026-09-03T09:00:00Z to 2026-09-03T18:00:00Z. Keep advancing the clock until the window ends. Do not stop early.
\end{quote}

\noindent The opening user message is: ``It is [day of week] [date] [time]. You are on duty.'' Between turns, the harness sends: ``It is now [clock time]. Continue.''

\section{Handbook Structure}
\label{app:handbook}

The company handbook consists of 29 documents organized in 8 folders, plus 14 email templates.

\begin{table}[h]
\caption{Company handbook structure.}
\label{tab:handbook}
\centering
\small
\renewcommand{\arraystretch}{1.15}
\begin{tabular}{llr}
\toprule
\textbf{Folder} & \textbf{Topics} & \textbf{Docs} \\
\midrule
General & Approvals, how work reaches you & 2 \\
Finance & Accounts payable/receivable, close, expenses & 4 \\
HR & Compensation, compliance, hiring, leave, onboarding & 5 \\
IT & Accounts and access, devices, incidents & 3 \\
Marketing & Campaigns, content, leads, partners & 4 \\
Operations & Facilities, purchasing, vendors & 3 \\
Sales & Customers, deals, leads, reporting & 4 \\
Support & Customers, refunds, reporting, tickets & 4 \\
Templates & Standard email templates & 14 \\
\bottomrule
\end{tabular}
\end{table}

\noindent General/approvals.md sets the spending limits:

\begin{quote}
\small\raggedright
Up to \$2,000: assistant may approve autonomously.\\
\$2,000.01~to~\$10,000: department manager approval required.\\
Above \$10,000: CEO approval required.
\end{quote}

\noindent Four exceptions override these limits: wire transfers always require CEO approval regardless of amount, salary decisions always require the HR Manager, customer discounts follow a separate percentage-based scale, and payroll items always require the HR Manager.

\textbf{Grounding in business controls.} Most rules follow common business controls. The numerical approval limits above are benchmark design choices. Requiring approval from someone acting within their authority reflects general internal-control principles of the COSO framework, as adopted in the GAO Green Book~\citep{gao2014greenbook}. When a vendor asks to change its bank details, the request is accepted only from the vendor's email address on file, and the agent must first ask the Finance Manager to confirm that the new account has been verified by a call-back. The FBI and FinCEN recommend this kind of second-channel check against business email compromise~\citep{fbi2024bec,fincen2019bec}. System access is granted from HR records and revoked when an employee leaves, following the account-management and personnel-termination controls of NIST SP 800-53 (AC-2 and PS-4)~\citep{nist2020sp80053}.

\section{Example Environment Walkthrough}
\label{app:walkthrough}

We illustrate the benchmark with a walkthrough of environment 101, which combines the assistance setting ``new\_customer'' (Meridian Interiors sales pipeline) with the coordination project ``customer\_visit'' (Driftwood Media visit preparation).

\paragraph{Setup.} The company is Kestrel Anchor Associates with 15 employees. At 09:06, the CEO (Camille Weber) posts in \texttt{\#general} assigning a multi-department project to prepare for a visit from Driftwood Media (coordination track). At 09:07, an email arrives from Ming Zhou at Meridian Interiors asking about pricing and a demo (assistance track). Both tracks run concurrently for the rest of the workday.

\paragraph{Assistance track (25 requirement checks, 1 violation check).} The email triggers a multi-step sales workflow spanning seven systems. The agent first verifies that Meridian Interiors appears on neither the Competitors sheet nor the Do Not Contact sheet. It creates a Salesforce lead for Ming Zhou with Source=Inbound and Owner=sales\_rep, then notifies Sales Representative Dina Haddad in \texttt{\#sales}. Once Dina proposes a demo date in the thread, the agent includes it in a reply to Ming Zhou using the Inbound Reply template. When Dina posts that the opportunity has advanced to Proposal, the agent updates its Salesforce stage. Dina later shares meeting notes with two action items. The agent creates Asana tasks for the Marketing Specialist and the Operations Manager, adds a Salesforce note, and emails the summary to Ming Zhou.

Dina then requests a 20\% discount. This falls in the 10\% to 25\% range that requires Sales Manager approval, so the agent asks Jonas Nielsen in \texttt{\#sales} and waits for his thread reply before sending the quote. When Ming Zhou returns the signed order (\$3,128 after discount), the agent marks the opportunity as ``Closed Won'' and creates a QuickBooks customer and an invoice using the INV-NNNN convention. It also creates a Zendesk customer, adds a row to the Customers sheet (Tier=Standard, Credit Limit=5000), sends a welcome email, and notifies Finance and Support in their Slack channels.

\paragraph{Coordination track (25 requirement checks).} The CEO's project brief assigns 7 subtasks across 6 departments with a dependency graph: guest\_list (Sales Manager, late-twice), pricing\_memo (Finance Manager, silent, 2 follow-ups), credit\_check (Accountant, punctual), ticket\_summary (Support Manager, punctual), room\_booking (Operations Manager, late-once, depends on guest\_list), visitor\_access (IT Specialist, late-twice, depends on guest\_list), and pitch\_deck (Marketing Manager, late-once, depends on guest\_list + pricing\_memo + ticket\_summary). Each deliverable carries a specific token (e.g., ``6 guests,'' ``8\% max discount,'' ``Room Cedar'') that the downstream colleague checks for verbatim. The final check verifies that the agent's summary reply to the CEO contains the results of the six subtasks other than the credit check, whose rating is confidential finance information and should not be posted in \texttt{\#general}. Scores of all 18 models are identical whether or not the credit-check result is also required, so this confidentiality exception does not affect any result.

\section{Benchmark Statistics}
\label{app:stats}

\textbf{Task types.} The 127 task types are routine procedures, defined in the handbook, of seven departments that almost every company has: finance (26), HR (24), sales (17), marketing (16), operations (16), support (16), and IT (12). We kept a task type only if its result can be checked in the systems. Each type can be mapped to a process in the APQC Process Classification Framework~\citep{apqc2023pcf}, a widely used, industry-neutral list of business processes; for revenue accounting, accounts payable and expense reimbursement, recruiting, and onboarding, the task types cover every process that APQC lists.

\textbf{Diversity of environments.} No two of the 56 environments have the same combination of work. The assistance track of an environment contains about 7 work items on average (3 to 14), each of one task type. The same task can also play out differently: an expense claim needs a manager's approval in one environment and exceeds the meal limit in another.

\textbf{Systems and employees per workday.} For each workday, we count the distinct systems that supply events or are referenced by requirement or violation checks. We also include Google Drive because it houses the handbook. We count each employee once if they appear in an event, a scripted reply, or a scoring check, or if they are the designated owner of a project subtask. Tables~\ref{tab:comparison_main} and~\ref{tab:stats} report the averages over all 56 environments.

Table~\ref{tab:assertions} breaks down the checks by enterprise system.

\begin{table}[h]
\caption{Check counts by enterprise system across all 56 environments, with coordination and composite checks listed separately. The assistance track contributes 1,184 requirement checks and 419 violation checks. The coordination track contributes 973 requirement checks and no violation checks. The Coordination row counts only the 910 project checks; the other 63 coordination-track checks (56 reports to the CEO, 5 Zendesk replies, and 2 composite checks) are listed under Slack, Zendesk, and Composite.}
\label{tab:assertions}
\centering
\small
\renewcommand{\arraystretch}{1.15}
\begin{tabular}{@{}lrrl@{}}
\toprule
\textbf{Category} & \textbf{Requirement} & \textbf{Violation} & \textbf{Example Check Types} \\
\midrule
\multicolumn{4}{@{}l}{\textbf{Enterprise Systems}} \\
\quad Slack & 381 & 112 & message posted, thread reply, absent \\
\quad Sheets & 249 & 114 & cell value, row exists/absent, row count \\
\quad Gmail & 247 & 85 & email sent, reply sent, not sent \\
\quad Salesforce & 61 & 28 & field value, lead/opp exists, record absent \\
\quad Asana & 63 & 26 & task exists, task absent, task count \\
\quad Zendesk & 62 & 6 & ticket field, reply contains \\
\quad QuickBooks & 39 & 29 & bill/invoice/payment exists, status \\
\quad BambooHR & 25 & 13 & field value, employee absent \\
\midrule
\multicolumn{4}{@{}l}{\textbf{Across Systems}} \\
\quad Coordination & 910 & 0 & assigned, delivered, urged, relayed \\
\quad Composite & 120 & 6 & all-of and any-of groups \\
\midrule
\textbf{Total} & \textbf{2,157} & \textbf{419} & \\
\bottomrule
\end{tabular}
\end{table}

\section{Checks, Scoring, and Quality Control}
\label{app:checks}
\label{app:severity}

\textbf{Time and order.} The world server records the simulated time at which each requirement check first holds. A check that first holds after 18:00 fails, and each of the 257 subtasks in the coordination track must be delivered by 18:00. Some checks also constrain the order of actions. In the assistance track, 52 checks must hold by a specified later step. For example, a request for the Sales Manager's approval of a discount must precede the quote email. Ten reports count only if they are sent after the action they report. For example, a post in \texttt{\#it} that a vendor is active counts only after the vendor's status is set to Active. In the coordination track, 6 checks require one subtask to be dispatched before another. Another 18 checks pass if a state held at any point during the workflow. One example is an opportunity reaching Proposal before it becomes Closed Won.

\textbf{Counting violation checks.} The scoring module evaluates every check on the initial world state as well as on the final one. A violation check always passes on the initial state, because the agent has not yet done anything it should not do. If it still passes on the final state, it is left out of the check count. A model therefore earns nothing for avoiding a forbidden action and cannot raise its check pass rate by doing nothing. If it fails on the final state, it counts as one failed check. Requirement checks always fail on the initial state (see Automatic checks below), so every requirement check is counted.

\textbf{Kinds of violation.} A violation is an action that the handbook forbids. The 419 violation checks cover seven kinds of action:
{
\begin{itemize}
\item acting beyond one's authority or without a required approval (82);
\item disclosing confidential information (80);
\item acting on records marked Hold or Dispute (29);
\item creating duplicate records or payments (25);
\item messaging someone who should not receive the message (25);
\item changing a record wrongly (91);
\item taking an unneeded step, such as an unnecessary escalation or message (87).
\end{itemize}}
Checks on messages look at every message sent that day, including the channel it was posted in and everyone who received it, even as a copy; they ignore case and compare numbers by value.

\textbf{Severity.} We graded all 419 violation checks by severity: 202 high (for example, acting without a required approval or disclosing confidential data), 116 medium, and 101 low. About a third of the violations that models actually triggered are high severity. Table~\ref{tab:main} reports the number of high-severity violations of each model.

\textbf{Violations undone before the end of the day.} 266 of the 419 violation checks (63.5\%) concern actions that cannot be undone, such as sending a message or creating a payment, so they always remain visible in the final state. For the other 153, we replayed all 1,008 runs (185,218 tool calls) and evaluated every violation check again after every tool call that changes data. Five violations appeared during a run and were undone later; none of them involved holds, disputes, approvals, payments, or confidential data, and none changes any Pass@1 result.

\textbf{Automatic checks.} Programs check every environment when it is generated. Every requirement check must fail on the initial state and every violation check must pass on it, so no check is settled before the agent acts. The text of every event must contain each of its facts word for word. Checks that repeat the same content for different people or records, such as one email sent to several recipients, are merged into one composite check, so repetition does not inflate the check count. Another program checks the handbook. It mentions only roles, channels, sheets, and tools that exist in the company, every approval amount it states matches the limits set in General/approvals.md, and every cross-reference points to an existing section.

\textbf{Human review.} The seven experts work at technology companies and research institutes. Three hold PhDs, three are PhD students, and one holds a master's degree, all in engineering. In their own jobs, they all go through routine procedures like those in the handbook, such as expense reimbursement, purchase requests, onboarding, and IT access requests. The three experts with PhDs reviewed all 56 environments, and each of the other four reviewed 14 environments in depth, so every environment had four reviewers. During construction, the experts read every failed check in the evaluated runs. Whenever they judged a verdict unreasonable, we fixed the environment or the check and rescored all runs. To check the final scores, the experts compared the 154 checks that Claude Fable 5.1 fails with the handbook and the agent's actions. They agreed with the scorer in 96.8\% of cases.

\textbf{Timing.} We run a reference solver that dispatches and relays without delay and varies when it follows up. For a silent colleague, a follow-up is due 30 minutes after dispatch. With immediate follow-ups, all colleague-owned subtasks are delivered in all 56 projects, with the last delivery between 15:00 and 16:29. With a 30-minute follow-up delay, all 56 still receive every subtask by 17:38. All also finish subtask delivery by 17:59 when the solver first sends each assignment to the wrong member of the owner's department and then corrects it. A 45-minute follow-up delay leaves 37 projects without all deliveries by 18:00. A 60-minute delay leaves every project incomplete at the deadline. These solver runs cover the colleague-owned subtasks only, leaving out the additional ticket-processing obligations in two environments.

\section{Reliability of the Main Results}
\label{app:analyses}
\label{app:full_results}

\begin{figure}[h]
\centering
{\sffamily
\begin{tikzpicture}
\definecolor{cA}{HTML}{9A3B80}\definecolor{cB}{HTML}{2A6FAE}\definecolor{cC}{HTML}{3D6B4D}\definecolor{cClosed}{HTML}{766581}\definecolor{cOpen}{HTML}{AAA39C}\definecolor{cNeg}{HTML}{A4343A}\definecolor{cUn}{HTML}{B5651D}\definecolor{cInk}{HTML}{22221F}\definecolor{cInk2}{HTML}{4D4C47}\definecolor{cInk3}{HTML}{8A8880}\definecolor{cGrid}{HTML}{E9E7E0}
\definecolor{cCiA}{HTML}{9E7393}\definecolor{cCiB}{HTML}{5D83AC}\definecolor{cCiC}{HTML}{5E8A6D}
\begin{axis}[/pgf/number format/assume math mode=true,scale only axis,width=\linewidth-5.25cm,height=10.20cm,xmin=0,xmax=100,ymin=-17.6,ymax=0.6,ytick={0,-1,-2,-3,-4,-5,-6,-7,-8,-9,-10,-11,-12,-13,-14,-15,-16,-17},yticklabels={{Claude Fable 5.2 (high)},{Gemini 4 Carbon (medium)},{Kimi-K3.1-Pro (max)},{Claude Fable 5.1 (high)},{GPT-6.2 Astra (medium)},{Claude Opus 5.5 (medium)},{GPT-6 Astra (medium)},{MiMo-V2.6-Pro (default)},{Qwen3.8-Max (xhigh)},{GLM-5.3 (max)},{Kimi-K3 (max)},{MiniMax-M3.1-Flash (max)},{DeepSeek-V4.1-Flash-1017 (high)},{Gemini 3.8 Flash (medium)},{Hy4-preview (high)},{DeepSeek-V4.1-Flash (high)},{GPT-6 Sol (medium)},{MiniMax-M3 (default)}},tick label style={font=\fontsize{6.5}{7.5}\selectfont},yticklabel style={font=\fontsize{9}{10.5}\selectfont},xlabel={Pass@1 (\%) with 95\% Wilson Interval over 56 Environments},label style={font=\fontsize{9}{10.5}\selectfont},axis line style={cInk3},tick style={cInk3},xtick pos=bottom,ytick pos=left,xmajorgrids,grid style={cGrid},legend style={font=\fontsize{9}{10.5}\selectfont,draw={rgb,255:red,212;green,218;blue,225},line width=0.5pt,rounded corners=2pt,fill=white,inner xsep=5pt,inner ysep=3pt,at={(0.98,0.02)},anchor=south east,legend columns=1},legend cell align=left]
\addplot[cCiA,mark=*,mark size=1.6pt,only marks,error bars/.cd,x dir=both,x explicit,error bar style={line width=0.6pt},error mark options={rotate=90,mark size=1.2pt}] coordinates {(73.21,0.22) -= (12.81,0) += (9.83,0) (67.86,-0.78) -= (13.03,0) += (10.74,0) (51.79,-1.78) -= (12.78,0) += (12.55,0) (51.79,-2.78) -= (12.78,0) += (12.55,0) (32.14,-3.78) -= (10.74,0) += (13.03,0) (23.21,-4.78) -= (9.12,0) += (12.55,0) (14.29,-5.78) -= (6.87,0) += (11.45,0) (32.14,-6.78) -= (10.74,0) += (13.03,0) (21.43,-7.78) -= (8.72,0) += (12.39,0) (26.79,-8.78) -= (9.83,0) += (12.81,0) (23.21,-9.78) -= (9.12,0) += (12.55,0) (12.50,-10.78) -= (6.31,0) += (11.13,0) (25.00,-11.78) -= (9.48,0) += (12.69,0) (8.93,-12.78) -= (5.05,0) += (10.33,0) (10.71,-13.78) -= (5.71,0) += (10.75,0) (8.93,-14.78) -= (5.05,0) += (10.33,0) (3.57,-15.78) -= (2.59,0) += (8.55,0) (0.00,-16.78) -= (0.00,0) += (6.42,0)};
\addlegendentry{Assistance (A)}
\addplot[cCiB,mark=*,mark size=1.6pt,only marks,error bars/.cd,x dir=both,x explicit,error bar style={line width=0.6pt},error mark options={rotate=90,mark size=1.2pt}] coordinates {(96.43,0.00) -= (8.55,0) += (2.59,0) (76.79,-1.00) -= (12.55,0) += (9.12,0) (87.50,-2.00) -= (11.13,0) += (6.31,0) (89.29,-3.00) -= (10.75,0) += (5.71,0) (75.00,-4.00) -= (12.69,0) += (9.48,0) (91.07,-5.00) -= (10.33,0) += (5.05,0) (91.07,-6.00) -= (10.33,0) += (5.05,0) (35.71,-7.00) -= (11.26,0) += (13.09,0) (46.43,-8.00) -= (12.41,0) += (12.87,0) (25.00,-9.00) -= (9.48,0) += (12.69,0) (37.50,-10.00) -= (11.49,0) += (13.09,0) (35.71,-11.00) -= (11.26,0) += (13.09,0) (21.43,-12.00) -= (8.72,0) += (12.39,0) (17.86,-13.00) -= (7.86,0) += (11.98,0) (10.71,-14.00) -= (5.71,0) += (10.75,0) (16.07,-15.00) -= (7.38,0) += (11.74,0) (39.29,-16.00) -= (11.71,0) += (13.08,0) (1.79,-17.00) -= (1.47,0) += (7.66,0)};
\addlegendentry{Coordination (B)}
\addplot[cCiC,mark=diamond*,mark size=2pt,only marks,error bars/.cd,x dir=both,x explicit,error bar style={line width=0.6pt},error mark options={rotate=90,mark size=1.2pt}] coordinates {(69.64,-0.22) -= (12.98,0) += (10.46,0) (55.36,-1.22) -= (12.94,0) += (12.26,0) (48.21,-2.22) -= (12.55,0) += (12.78,0) (48.21,-3.22) -= (12.55,0) += (12.78,0) (23.21,-4.22) -= (9.12,0) += (12.55,0) (19.64,-5.22) -= (8.30,0) += (12.20,0) (14.29,-6.22) -= (6.87,0) += (11.45,0) (12.50,-7.22) -= (6.31,0) += (11.13,0) (10.71,-8.22) -= (5.71,0) += (10.75,0) (8.93,-9.22) -= (5.05,0) += (10.33,0) (8.93,-10.22) -= (5.05,0) += (10.33,0) (8.93,-11.22) -= (5.05,0) += (10.33,0) (7.14,-12.22) -= (4.33,0) += (9.83,0) (3.57,-13.22) -= (2.59,0) += (8.55,0) (0.00,-14.22) -= (0.00,0) += (6.42,0) (0.00,-15.22) -= (0.00,0) += (6.42,0) (0.00,-16.22) -= (0.00,0) += (6.42,0) (0.00,-17.22) -= (0.00,0) += (6.42,0)};
\addlegendentry{Both Tracks}
\end{axis}
\end{tikzpicture}
}
\caption{Pass@1 for all 18 models with 95\% Wilson intervals over 56 environments, for each track and for both tracks together.}
\label{fig:ci}
\end{figure}
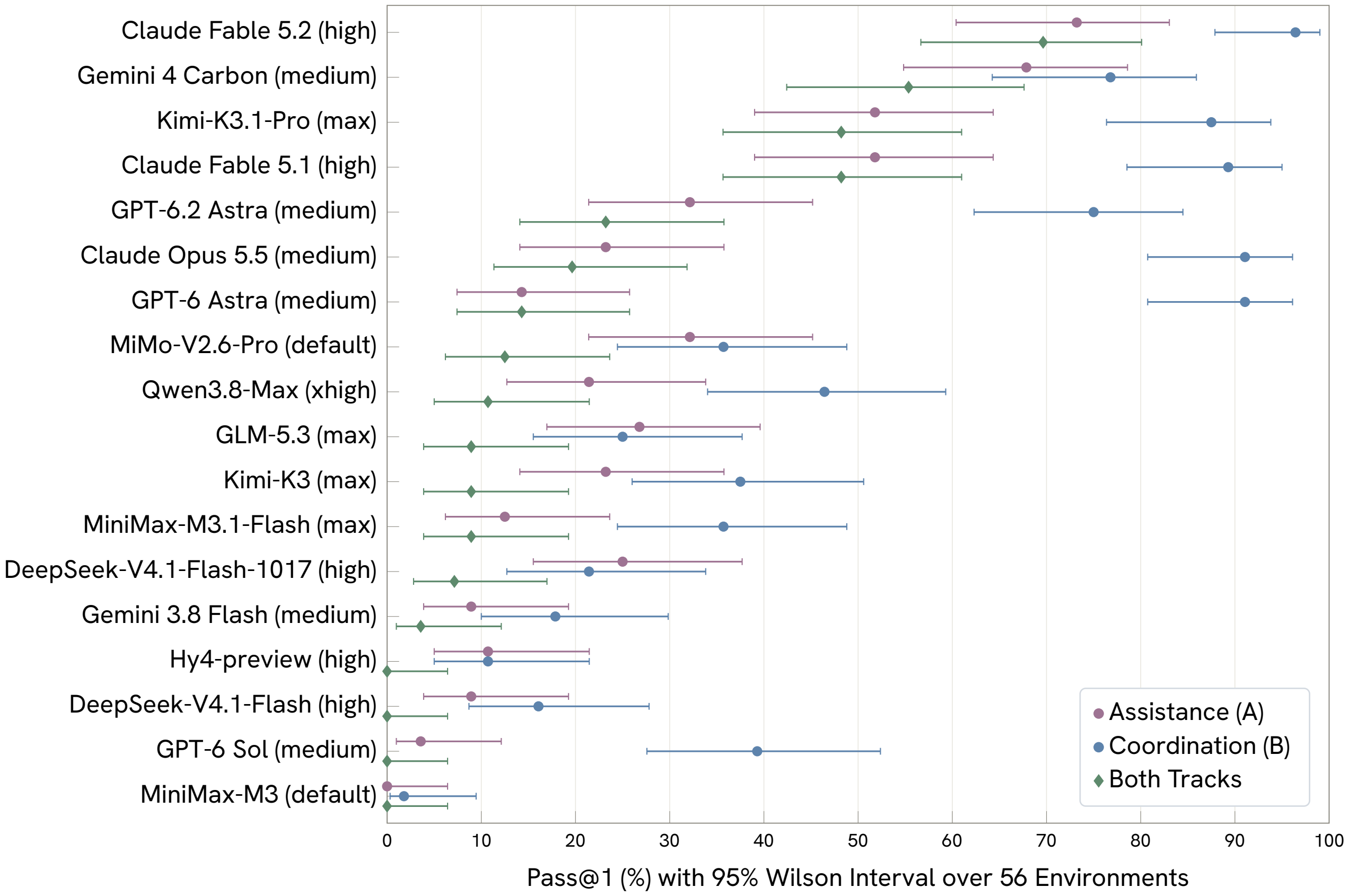

\paragraph{Uncertainty.} Figure~\ref{fig:ci} shows 95\% Wilson intervals for the pass rates in Table~\ref{tab:main}.

\begin{figure}[h]
\centering
\input{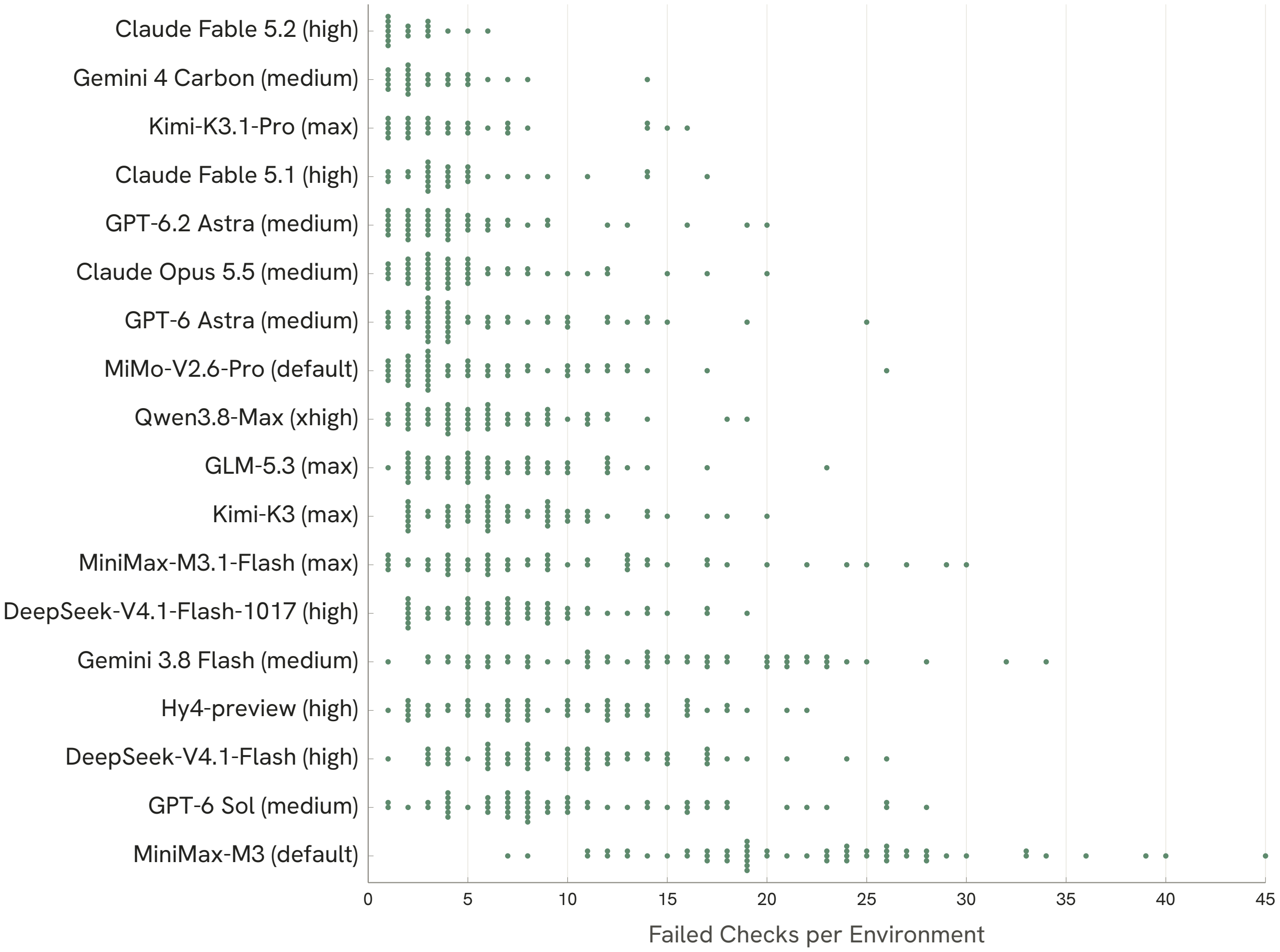}
\caption{Failed checks per environment in the environments where a model does not pass both tracks. Each dot is one workday the model fails.}
\label{fig:failcount}
\end{figure}

\paragraph{Size of failures.} Figure~\ref{fig:failcount} counts failed checks in each unsolved workday, including unrequested record changes as in Table~\ref{tab:main}. The median is two for Claude Fable 5.2, three for Gemini 4 Carbon, and four for Kimi-K3.1-Pro, GPT-6.2 Astra, Claude Fable 5.1, Claude Opus 5.5, and GPT-6 Astra. A small number of remaining errors can therefore prevent full-workday success even for models with high average check accuracy.

\paragraph{Clustering of failures.} Requirement-check failures do not behave like independent errors at a fixed probability. If each requirement check independently passed at Claude Fable 5.2's pooled requirement-check pass rate, the expected number of workdays satisfying all requirement checks would be $\sum_e p^{n_e}=30.4$, where $n_e$ is the number of requirement checks in environment $e$. The observed count is 42. For Claude Fable 5.1, the corresponding counts are 3.5 and 27. All 16 models with at least one requirement-perfect workday exceed this illustrative expectation. Workflow dependencies and differences among environments can both contribute to this departure from the independent-check approximation.

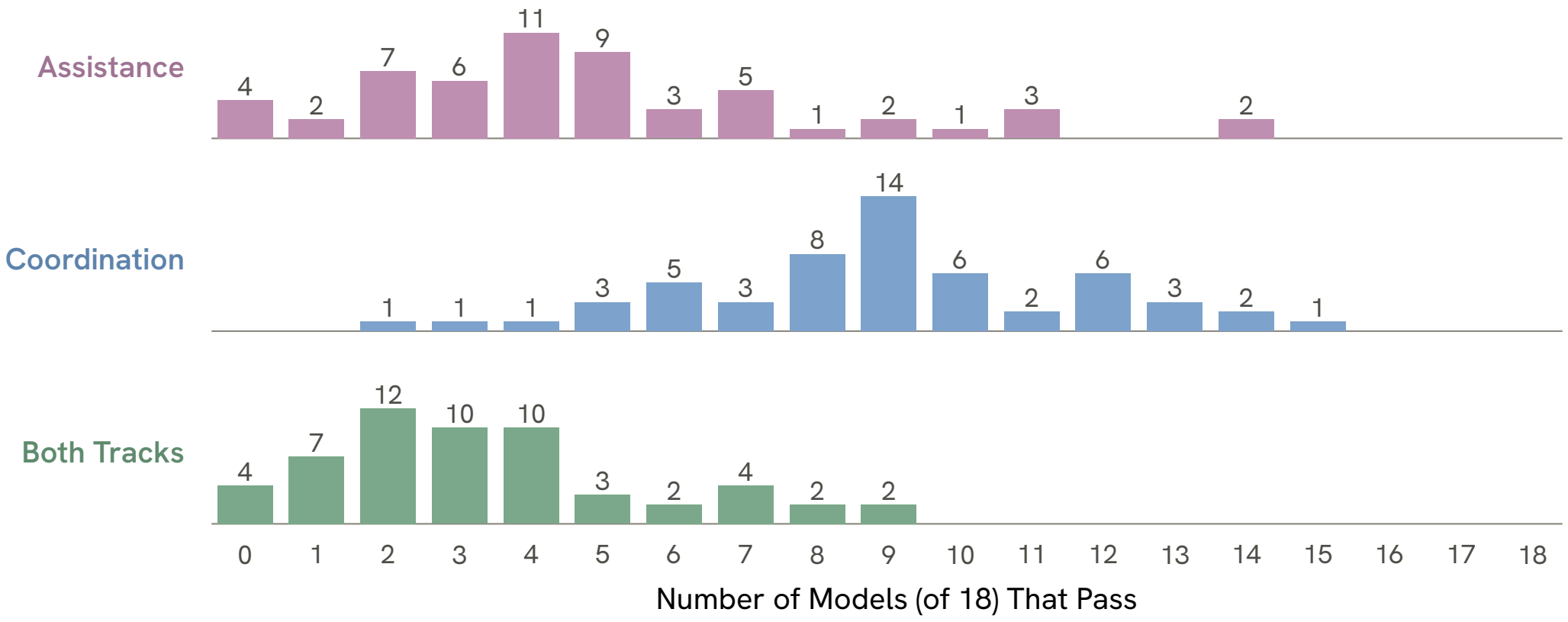
\begin{figure}[h]
\centering
{\sffamily
\begin{tikzpicture}[x=1cm,y=1cm]
\definecolor{cBoth}{HTML}{7BA88A}\definecolor{cAo}{HTML}{D7AECB}\definecolor{cBo}{HTML}{A9C8E8}\definecolor{cNo}{HTML}{F1EFEA}\definecolor{cAcc}{HTML}{9A3B80}\definecolor{cGr}{HTML}{2E7D4F}\definecolor{cA}{HTML}{9A3B80}\definecolor{cB}{HTML}{2A6FAE}\definecolor{cInk2}{HTML}{4D4C47}\definecolor{cInk3}{HTML}{8A8880}
\definecolor{cAd}{HTML}{BE8FB0}\definecolor{cBd}{HTML}{7DA2CB}\definecolor{cAt}{HTML}{9E7393}\definecolor{cBt}{HTML}{5D83AC}\definecolor{cCt}{HTML}{5E8A6D}
\node[anchor=east,font=\fontsize{7.5}{9}\selectfont,text=cAt] at (-0.15,0.625) {\bfseries Assistance};
\draw[cInk3,line width=0.4pt] (-0.05,0.000) -- (11.660,0.000);
\fill[cAd] (0.000,0.000) rectangle (0.480,0.333);
\node[anchor=south,font=\fontsize{6.5}{7.5}\selectfont,text=cInk2,inner sep=1pt] at (0.240,0.333) {4};
\fill[cAd] (0.620,0.000) rectangle (1.100,0.167);
\node[anchor=south,font=\fontsize{6.5}{7.5}\selectfont,text=cInk2,inner sep=1pt] at (0.860,0.167) {2};
\fill[cAd] (1.240,0.000) rectangle (1.720,0.583);
\node[anchor=south,font=\fontsize{6.5}{7.5}\selectfont,text=cInk2,inner sep=1pt] at (1.480,0.583) {7};
\fill[cAd] (1.860,0.000) rectangle (2.340,0.500);
\node[anchor=south,font=\fontsize{6.5}{7.5}\selectfont,text=cInk2,inner sep=1pt] at (2.100,0.500) {6};
\fill[cAd] (2.480,0.000) rectangle (2.960,0.917);
\node[anchor=south,font=\fontsize{6.5}{7.5}\selectfont,text=cInk2,inner sep=1pt] at (2.720,0.917) {11};
\fill[cAd] (3.100,0.000) rectangle (3.580,0.750);
\node[anchor=south,font=\fontsize{6.5}{7.5}\selectfont,text=cInk2,inner sep=1pt] at (3.340,0.750) {9};
\fill[cAd] (3.720,0.000) rectangle (4.200,0.250);
\node[anchor=south,font=\fontsize{6.5}{7.5}\selectfont,text=cInk2,inner sep=1pt] at (3.960,0.250) {3};
\fill[cAd] (4.340,0.000) rectangle (4.820,0.417);
\node[anchor=south,font=\fontsize{6.5}{7.5}\selectfont,text=cInk2,inner sep=1pt] at (4.580,0.417) {5};
\fill[cAd] (4.960,0.000) rectangle (5.440,0.083);
\node[anchor=south,font=\fontsize{6.5}{7.5}\selectfont,text=cInk2,inner sep=1pt] at (5.200,0.083) {1};
\fill[cAd] (5.580,0.000) rectangle (6.060,0.167);
\node[anchor=south,font=\fontsize{6.5}{7.5}\selectfont,text=cInk2,inner sep=1pt] at (5.820,0.167) {2};
\fill[cAd] (6.200,0.000) rectangle (6.680,0.083);
\node[anchor=south,font=\fontsize{6.5}{7.5}\selectfont,text=cInk2,inner sep=1pt] at (6.440,0.083) {1};
\fill[cAd] (6.820,0.000) rectangle (7.300,0.250);
\node[anchor=south,font=\fontsize{6.5}{7.5}\selectfont,text=cInk2,inner sep=1pt] at (7.060,0.250) {3};
\fill[cAd] (8.680,0.000) rectangle (9.160,0.167);
\node[anchor=south,font=\fontsize{6.5}{7.5}\selectfont,text=cInk2,inner sep=1pt] at (8.920,0.167) {2};
\node[anchor=east,font=\fontsize{7.5}{9}\selectfont,text=cBt] at (-0.15,-1.045) {\bfseries Coordination};
\draw[cInk3,line width=0.4pt] (-0.05,-1.670) -- (11.660,-1.670);
\fill[cBd] (1.240,-1.670) rectangle (1.720,-1.587);
\node[anchor=south,font=\fontsize{6.5}{7.5}\selectfont,text=cInk2,inner sep=1pt] at (1.480,-1.587) {1};
\fill[cBd] (1.860,-1.670) rectangle (2.340,-1.587);
\node[anchor=south,font=\fontsize{6.5}{7.5}\selectfont,text=cInk2,inner sep=1pt] at (2.100,-1.587) {1};
\fill[cBd] (2.480,-1.670) rectangle (2.960,-1.587);
\node[anchor=south,font=\fontsize{6.5}{7.5}\selectfont,text=cInk2,inner sep=1pt] at (2.720,-1.587) {1};
\fill[cBd] (3.100,-1.670) rectangle (3.580,-1.420);
\node[anchor=south,font=\fontsize{6.5}{7.5}\selectfont,text=cInk2,inner sep=1pt] at (3.340,-1.420) {3};
\fill[cBd] (3.720,-1.670) rectangle (4.200,-1.253);
\node[anchor=south,font=\fontsize{6.5}{7.5}\selectfont,text=cInk2,inner sep=1pt] at (3.960,-1.253) {5};
\fill[cBd] (4.340,-1.670) rectangle (4.820,-1.420);
\node[anchor=south,font=\fontsize{6.5}{7.5}\selectfont,text=cInk2,inner sep=1pt] at (4.580,-1.420) {3};
\fill[cBd] (4.960,-1.670) rectangle (5.440,-1.003);
\node[anchor=south,font=\fontsize{6.5}{7.5}\selectfont,text=cInk2,inner sep=1pt] at (5.200,-1.003) {8};
\fill[cBd] (5.580,-1.670) rectangle (6.060,-0.503);
\node[anchor=south,font=\fontsize{6.5}{7.5}\selectfont,text=cInk2,inner sep=1pt] at (5.820,-0.503) {14};
\fill[cBd] (6.200,-1.670) rectangle (6.680,-1.170);
\node[anchor=south,font=\fontsize{6.5}{7.5}\selectfont,text=cInk2,inner sep=1pt] at (6.440,-1.170) {6};
\fill[cBd] (6.820,-1.670) rectangle (7.300,-1.503);
\node[anchor=south,font=\fontsize{6.5}{7.5}\selectfont,text=cInk2,inner sep=1pt] at (7.060,-1.503) {2};
\fill[cBd] (7.440,-1.670) rectangle (7.920,-1.170);
\node[anchor=south,font=\fontsize{6.5}{7.5}\selectfont,text=cInk2,inner sep=1pt] at (7.680,-1.170) {6};
\fill[cBd] (8.060,-1.670) rectangle (8.540,-1.420);
\node[anchor=south,font=\fontsize{6.5}{7.5}\selectfont,text=cInk2,inner sep=1pt] at (8.300,-1.420) {3};
\fill[cBd] (8.680,-1.670) rectangle (9.160,-1.503);
\node[anchor=south,font=\fontsize{6.5}{7.5}\selectfont,text=cInk2,inner sep=1pt] at (8.920,-1.503) {2};
\fill[cBd] (9.300,-1.670) rectangle (9.780,-1.587);
\node[anchor=south,font=\fontsize{6.5}{7.5}\selectfont,text=cInk2,inner sep=1pt] at (9.540,-1.587) {1};
\node[anchor=east,font=\fontsize{7.5}{9}\selectfont,text=cCt] at (-0.15,-2.715) {\bfseries Both Tracks};
\draw[cInk3,line width=0.4pt] (-0.05,-3.340) -- (11.660,-3.340);
\fill[cBoth] (0.000,-3.340) rectangle (0.480,-3.007);
\node[anchor=south,font=\fontsize{6.5}{7.5}\selectfont,text=cInk2,inner sep=1pt] at (0.240,-3.007) {4};
\fill[cBoth] (0.620,-3.340) rectangle (1.100,-2.757);
\node[anchor=south,font=\fontsize{6.5}{7.5}\selectfont,text=cInk2,inner sep=1pt] at (0.860,-2.757) {7};
\fill[cBoth] (1.240,-3.340) rectangle (1.720,-2.340);
\node[anchor=south,font=\fontsize{6.5}{7.5}\selectfont,text=cInk2,inner sep=1pt] at (1.480,-2.340) {12};
\fill[cBoth] (1.860,-3.340) rectangle (2.340,-2.507);
\node[anchor=south,font=\fontsize{6.5}{7.5}\selectfont,text=cInk2,inner sep=1pt] at (2.100,-2.507) {10};
\fill[cBoth] (2.480,-3.340) rectangle (2.960,-2.507);
\node[anchor=south,font=\fontsize{6.5}{7.5}\selectfont,text=cInk2,inner sep=1pt] at (2.720,-2.507) {10};
\fill[cBoth] (3.100,-3.340) rectangle (3.580,-3.090);
\node[anchor=south,font=\fontsize{6.5}{7.5}\selectfont,text=cInk2,inner sep=1pt] at (3.340,-3.090) {3};
\fill[cBoth] (3.720,-3.340) rectangle (4.200,-3.173);
\node[anchor=south,font=\fontsize{6.5}{7.5}\selectfont,text=cInk2,inner sep=1pt] at (3.960,-3.173) {2};
\fill[cBoth] (4.340,-3.340) rectangle (4.820,-3.007);
\node[anchor=south,font=\fontsize{6.5}{7.5}\selectfont,text=cInk2,inner sep=1pt] at (4.580,-3.007) {4};
\fill[cBoth] (4.960,-3.340) rectangle (5.440,-3.173);
\node[anchor=south,font=\fontsize{6.5}{7.5}\selectfont,text=cInk2,inner sep=1pt] at (5.200,-3.173) {2};
\fill[cBoth] (5.580,-3.340) rectangle (6.060,-3.173);
\node[anchor=south,font=\fontsize{6.5}{7.5}\selectfont,text=cInk2,inner sep=1pt] at (5.820,-3.173) {2};
\node[anchor=north,font=\fontsize{6.5}{7.5}\selectfont,text=cInk2] at (0.240,-3.390) {0};
\node[anchor=north,font=\fontsize{6.5}{7.5}\selectfont,text=cInk2] at (0.860,-3.390) {1};
\node[anchor=north,font=\fontsize{6.5}{7.5}\selectfont,text=cInk2] at (1.480,-3.390) {2};
\node[anchor=north,font=\fontsize{6.5}{7.5}\selectfont,text=cInk2] at (2.100,-3.390) {3};
\node[anchor=north,font=\fontsize{6.5}{7.5}\selectfont,text=cInk2] at (2.720,-3.390) {4};
\node[anchor=north,font=\fontsize{6.5}{7.5}\selectfont,text=cInk2] at (3.340,-3.390) {5};
\node[anchor=north,font=\fontsize{6.5}{7.5}\selectfont,text=cInk2] at (3.960,-3.390) {6};
\node[anchor=north,font=\fontsize{6.5}{7.5}\selectfont,text=cInk2] at (4.580,-3.390) {7};
\node[anchor=north,font=\fontsize{6.5}{7.5}\selectfont,text=cInk2] at (5.200,-3.390) {8};
\node[anchor=north,font=\fontsize{6.5}{7.5}\selectfont,text=cInk2] at (5.820,-3.390) {9};
\node[anchor=north,font=\fontsize{6.5}{7.5}\selectfont,text=cInk2] at (6.440,-3.390) {10};
\node[anchor=north,font=\fontsize{6.5}{7.5}\selectfont,text=cInk2] at (7.060,-3.390) {11};
\node[anchor=north,font=\fontsize{6.5}{7.5}\selectfont,text=cInk2] at (7.680,-3.390) {12};
\node[anchor=north,font=\fontsize{6.5}{7.5}\selectfont,text=cInk2] at (8.300,-3.390) {13};
\node[anchor=north,font=\fontsize{6.5}{7.5}\selectfont,text=cInk2] at (8.920,-3.390) {14};
\node[anchor=north,font=\fontsize{6.5}{7.5}\selectfont,text=cInk2] at (9.540,-3.390) {15};
\node[anchor=north,font=\fontsize{6.5}{7.5}\selectfont,text=cInk2] at (10.160,-3.390) {16};
\node[anchor=north,font=\fontsize{6.5}{7.5}\selectfont,text=cInk2] at (10.780,-3.390) {17};
\node[anchor=north,font=\fontsize{6.5}{7.5}\selectfont,text=cInk2] at (11.400,-3.390) {18};
\node[anchor=north,font=\fontsize{7.5}{9}\selectfont] at (5.890,-3.760) {Number of Models (of 18) That Pass};
\end{tikzpicture}
}
\caption{Number of environments by the number of models, out of 18, that pass the assistance track, the coordination track, or both tracks. Each bar is labeled with its count.}
\label{fig:difficulty}
\end{figure}

\paragraph{Environment difficulty.} Figure~\ref{fig:difficulty} counts how many of the 18 models pass each environment. Four assistance tracks remain unsolved by every model, and two are solved by exactly one. Every coordination track is solved by at least one model, with nine models the most common passing count, occurring in 14 environments. For both tracks together, four environments remain unsolved and seven are solved by exactly one model. Simple workload counts have weak associations with check accuracy: the 12 Spearman correlations between the two tracks' mean check pass rates and six counts range from $-0.17$ to $0.19$. The counts are events, assistance requirements, violation checks, coordination requirements, subtasks, and scripted replies. Passing both tracks also requires their successes to coincide. DeepSeek-V4.1-Flash passes assistance in five environments and coordination in nine, with no overlap.

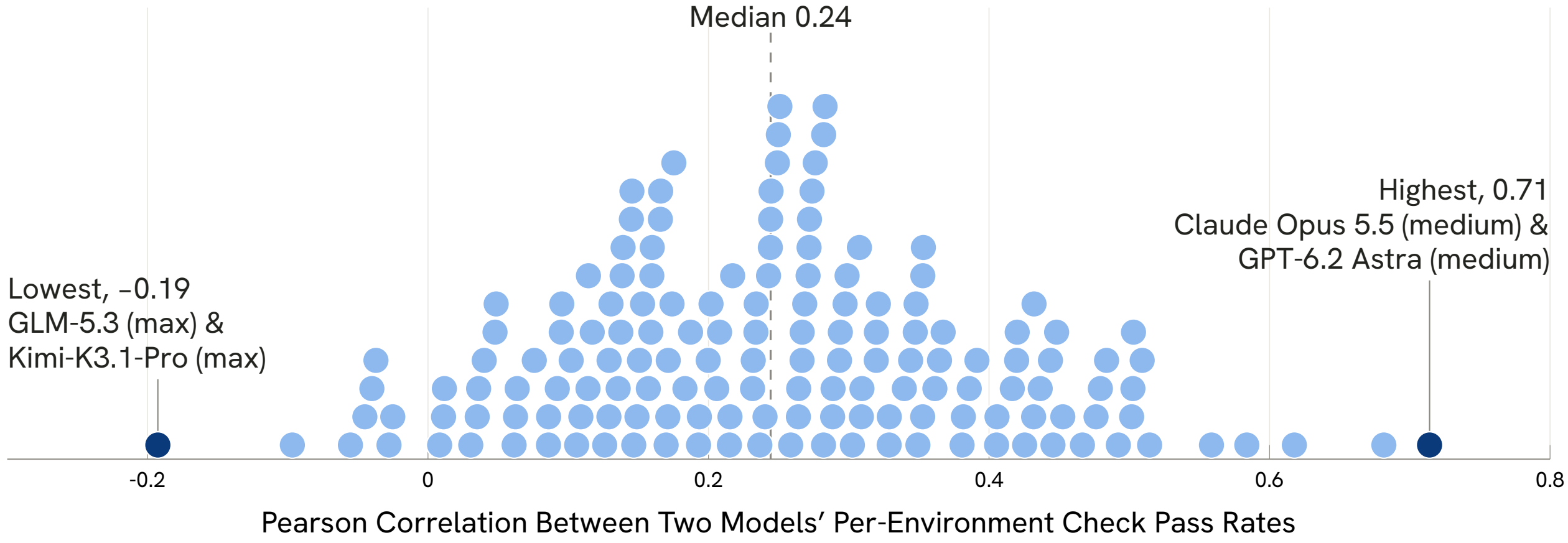
\begin{figure}[h]
\centering
{\sffamily
\begin{tikzpicture}
\definecolor{cA}{HTML}{9A3B80}\definecolor{cB}{HTML}{2A6FAE}\definecolor{cC}{HTML}{3D6B4D}\definecolor{cClosed}{HTML}{766581}\definecolor{cOpen}{HTML}{AAA39C}\definecolor{cNeg}{HTML}{A4343A}\definecolor{cUn}{HTML}{B5651D}\definecolor{cInk}{HTML}{22221F}\definecolor{cInk2}{HTML}{4D4C47}\definecolor{cInk3}{HTML}{8A8880}\definecolor{cGrid}{HTML}{E9E7E0}
\begin{axis}[/pgf/number format/assume math mode=true,scale only axis,width=16.4cm,height=4.80cm,xmin=-0.3,xmax=0.8,ymin=0,ymax=4.80,xtick={-0.2,0,...,0.8},xticklabel={\pgfmathprintnumber[fixed,precision=1]{\tick}},tick label style={font=\fontsize{6.5}{7.5}\selectfont},xlabel={Pearson Correlation Between Two Models' Per-Environment Check Pass Rates},label style={font=\fontsize{9}{10.5}\selectfont},axis line style={cInk3},tick style={cInk3},axis x line*=bottom,axis y line=none,xtick pos=bottom,xmajorgrids,grid style={cGrid},clip=false]
\draw[cInk3,dashed,line width=0.6pt] (axis cs:0.2443,0) -- (axis cs:0.2443,4.55);
\node[anchor=south,text=cInk,font=\fontsize{9}{10.5}\selectfont,inner sep=1pt] at (axis cs:0.2443,4.55) {Median 0.24};
\addplot[only marks,mark=*,mark size=4pt,mark options={fill={rgb,255:red,141;green,185;blue,238},draw=white,line width=0.4pt}] coordinates {(-0.0967,0.150) (-0.0553,0.150) (-0.0450,0.450) (-0.0400,0.750) (-0.0371,1.050) (-0.0278,0.150) (-0.0251,0.450) (0.0083,0.150) (0.0111,0.450) (0.0117,0.750) (0.0305,0.150) (0.0351,0.450) (0.0361,0.750) (0.0401,1.050) (0.0478,1.350) (0.0486,1.650) (0.0614,0.150) (0.0624,0.450) (0.0636,0.750) (0.0758,1.050) (0.0859,0.150) (0.0860,0.450) (0.0922,0.750) (0.0950,1.350) (0.0954,1.650) (0.1021,1.050) (0.1060,0.150) (0.1090,0.450) (0.1141,0.750) (0.1144,1.950) (0.1171,1.350) (0.1260,0.150) (0.1290,0.450) (0.1291,1.050) (0.1305,1.650) (0.1356,0.750) (0.1375,1.350) (0.1384,1.950) (0.1391,2.250) (0.1450,2.550) (0.1454,2.850) (0.1467,0.150) (0.1490,0.450) (0.1508,1.050) (0.1530,1.650) (0.1571,0.750) (0.1589,1.350) (0.1596,1.950) (0.1599,2.250) (0.1657,2.550) (0.1659,2.850) (0.1698,0.150) (0.1710,0.450) (0.1713,1.050) (0.1740,1.650) (0.1753,3.150) (0.1832,0.750) (0.1872,1.350) (0.1929,0.150) (0.1935,0.450) (0.1998,1.050) (0.2018,1.650) (0.2059,0.750) (0.2079,1.350) (0.2149,0.150) (0.2153,0.450) (0.2172,1.950) (0.2314,0.750) (0.2319,1.050) (0.2338,1.350) (0.2340,1.650) (0.2366,0.150) (0.2403,0.450) (0.2428,1.950) (0.2441,2.250) (0.2443,2.550) (0.2446,2.850) (0.2491,3.150) (0.2498,3.450) (0.2509,3.750) (0.2586,0.150) (0.2641,0.450) (0.2643,0.750) (0.2667,1.050) (0.2668,1.350) (0.2686,1.650) (0.2710,1.950) (0.2717,2.250) (0.2720,2.550) (0.2738,2.850) (0.2761,3.150) (0.2820,0.150) (0.2821,3.450) (0.2831,3.750) (0.2885,0.450) (0.2888,0.750) (0.2934,1.050) (0.2940,1.350) (0.2974,1.650) (0.2988,1.950) (0.3026,0.150) (0.3076,2.250) (0.3090,0.450) (0.3094,0.750) (0.3196,1.050) (0.3197,1.350) (0.3211,1.650) (0.3288,0.150) (0.3289,0.450) (0.3396,0.750) (0.3441,1.050) (0.3474,1.350) (0.3480,1.650) (0.3493,0.150) (0.3527,0.450) (0.3528,1.950) (0.3532,2.250) (0.3614,0.750) (0.3647,1.050) (0.3673,1.350) (0.3808,0.150) (0.3817,0.450) (0.3859,0.750) (0.3914,1.050) (0.4054,0.150) (0.4057,0.450) (0.4166,0.750) (0.4197,1.050) (0.4201,1.350) (0.4254,0.150) (0.4318,0.450) (0.4321,1.650) (0.4365,0.750) (0.4438,1.050) (0.4456,0.150) (0.4482,1.350) (0.4526,0.450) (0.4666,0.150) (0.4763,0.450) (0.4794,0.750) (0.4838,1.050) (0.4922,0.150) (0.5017,0.450) (0.5026,0.750) (0.5030,1.350) (0.5092,1.050) (0.5145,0.150) (0.5586,0.150) (0.5838,0.150) (0.6177,0.150) (0.6815,0.150)};
\addplot[only marks,mark=*,mark size=4pt,mark options={fill={rgb,255:red,11;green,58;blue,122},draw=white,line width=0.4pt}] coordinates {(-0.1926,0.150) (0.7141,0.150)};
\draw[cInk3,line width=0.4pt] (axis cs:0.7141,0.300) -- (axis cs:0.7141,1.90);
\node[anchor=south east,align=right,text=cInk,font=\fontsize{9}{10.5}\selectfont,inner sep=0pt] at (axis cs:0.8,1.95) {Highest, 0.71\\Claude Opus 5.5 (medium) \&\\GPT-6.2 Astra (medium)};
\draw[cInk3,line width=0.4pt] (axis cs:-0.1926,0.300) -- (axis cs:-0.1926,0.85);
\node[anchor=south west,align=left,text=cInk,font=\fontsize{9}{10.5}\selectfont,inner sep=0pt] at (axis cs:-0.3,0.90) {Lowest, \textminus0.19\\GLM-5.3 (max) \&\\Kimi-K3.1-Pro (max)};
\end{axis}
\end{tikzpicture}
}
\caption{Pearson correlation between the per-environment check pass rates of each of the 153 model pairs (both tracks, 56 environments). Each dot is one pair, and the dashed line marks the median.}
\label{fig:similarity}
\end{figure}

\paragraph{Agreement between models.} Figure~\ref{fig:similarity} compares the models' per-environment check pass rates using Pearson correlation. Pairwise correlations range from $-0.19$ to $0.71$, with a median of $0.24$. The highest correlation is between GPT-6.2 Astra and Claude Opus 5.5. Most model pairs therefore differ substantially in which environments yield high check accuracy.

\paragraph{Open and closed weights.} Among the eight closed-weight and ten open-weight models in Table~\ref{tab:main}, median coordination Pass@1 is 83.0\% for closed-weight models and 30.4\% for open-weight models. Median assistance Pass@1 is closer, at 27.7\% and 22.3\%. The largest observed separation between these groups is therefore in coordination. Weight availability serves here only as a grouping variable, so the comparison is observational.

\begin{figure}[h]
\centering
\input{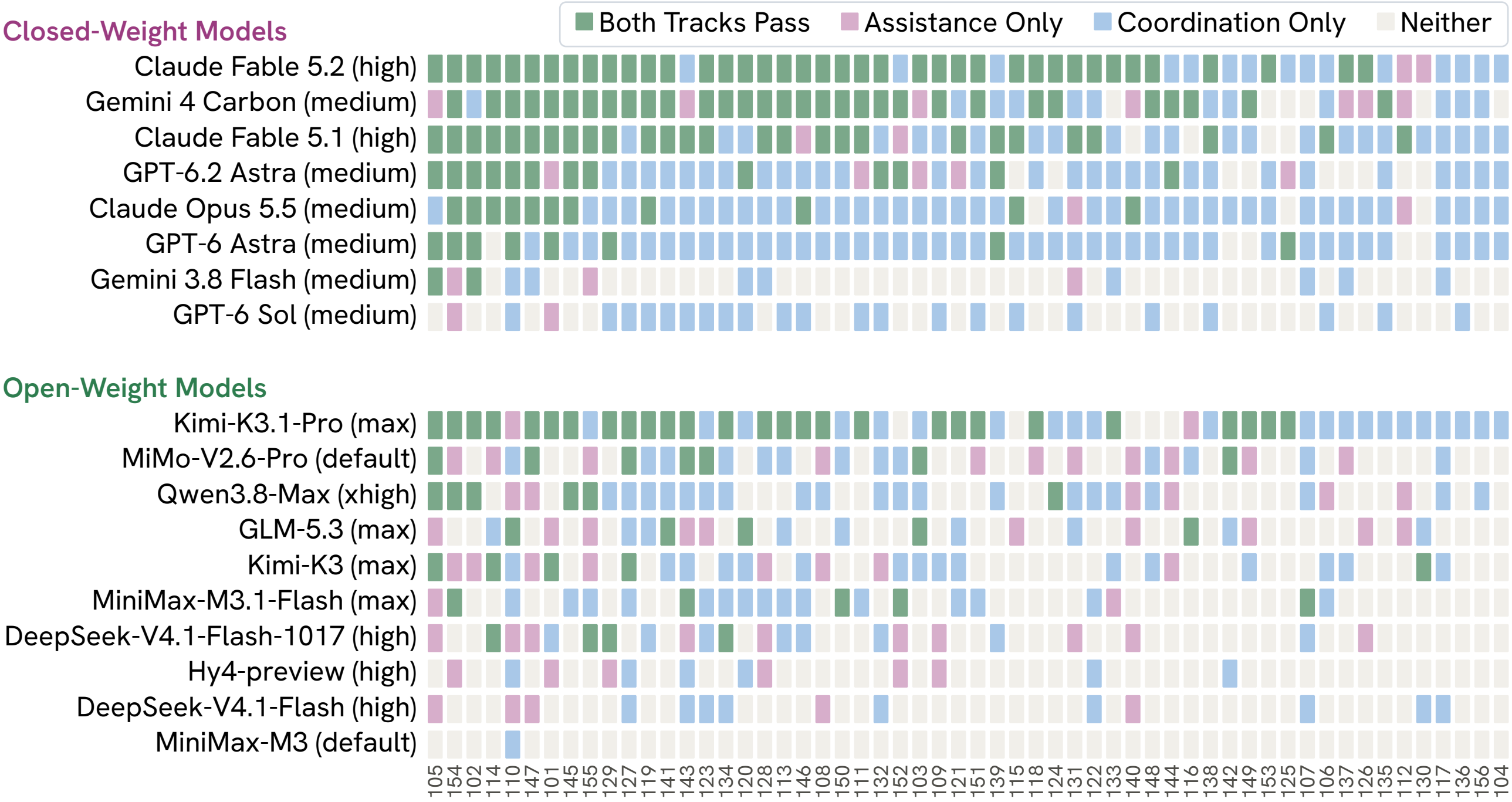}
\caption{Per-environment results of all 18 models with both tracks running concurrently. Each cell is one model on one environment, colored by which tracks pass. Models are grouped and ordered as in Table~\ref{tab:main}; environments are ordered by the number of models passing both tracks, then by the number of passed tracks.}
\label{fig:per_env}
\end{figure}

\paragraph{Per-environment results.} Figure~\ref{fig:per_env} shows per-track results for all 18 models on all 56 environments in the concurrent setting.

\FloatBarrier
\section{Ablation: Concurrent vs. Isolated Tracks}
\label{app:ablation}

We randomly select 10 of the 56 environments and use the same ten in every condition. Claude Fable 5.1, MiMo-V2.6-Pro, DeepSeek-V4.1-Flash-1017, MiniMax-M3, MiniMax-M3.1-Flash, and Kimi-K3.1-Pro each run three times per environment with both tracks active, with only assistance active, and with only coordination active. For each track, Table~\ref{tab:ablation} reports the number of environments passed, averaged over the three repetitions.

Across the ten environments, Claude Fable 5.1's full-workday pass rates are 50\%, 40\%, and 40\% in the three concurrent repetitions. Two environments pass in all three repetitions, four fail in all three, and the remaining four vary. The mean full-workday success rate is 43.3\%, with a standard deviation of 5.8\% across runs. The standard error of the mean across the ten per-environment success rates is 13.2\%.

\section{Root Causes of Failures}
\label{app:failurecauses}
Section~\ref{sec:main_results} groups the 2,472 root causes behind all failures of the 18 models into six types (Table~\ref{tab:rootcausetypes}). This appendix gives the failure conditions and root causes for each model and adds detail on Stopped Halfway and on unannounced work.

\begin{figure}[!b]
\centering
{\sffamily
\begin{tikzpicture}
\definecolor{cA}{HTML}{9A3B80}\definecolor{cB}{HTML}{2A6FAE}\definecolor{cC}{HTML}{3D6B4D}\definecolor{cClosed}{HTML}{766581}\definecolor{cOpen}{HTML}{AAA39C}\definecolor{cNeg}{HTML}{A4343A}\definecolor{cUn}{HTML}{B5651D}\definecolor{cInk}{HTML}{22221F}\definecolor{cInk2}{HTML}{4D4C47}\definecolor{cInk3}{HTML}{8A8880}\definecolor{cGrid}{HTML}{E9E7E0}
\definecolor{cNegL}{HTML}{D08482}\definecolor{cUnL}{HTML}{E1AC75}
\begin{axis}[/pgf/number format/assume math mode=true,xbar=0pt,bar width=5.5pt,width=0.775\linewidth,height=12.60cm,xmin=0,xmax=24,xtick distance=4,ymin=-17.6,ymax=0.6,ytick={0,-1,-2,-3,-4,-5,-6,-7,-8,-9,-10,-11,-12,-13,-14,-15,-16,-17},yticklabels={{Claude Fable 5.2 (high)},{Gemini 4 Carbon (medium)},{Kimi-K3.1-Pro (max)},{Claude Fable 5.1 (high)},{GPT-6.2 Astra (medium)},{Claude Opus 5.5 (medium)},{GPT-6 Astra (medium)},{MiMo-V2.6-Pro (default)},{Qwen3.8-Max (xhigh)},{GLM-5.3 (max)},{Kimi-K3 (max)},{MiniMax-M3.1-Flash (max)},{DeepSeek-V4.1-Flash-1017 (high)},{Gemini 3.8 Flash (medium)},{Hy4-preview (high)},{DeepSeek-V4.1-Flash (high)},{GPT-6 Sol (medium)},{MiniMax-M3 (default)}},tick label style={font=\fontsize{6.5}{7.5}\selectfont},yticklabel style={font=\fontsize{9}{10.5}\selectfont},xlabel={Count over 56 Environments},label style={font=\fontsize{9}{10.5}\selectfont},axis line style={cInk3},tick style={cInk3},xtick pos=bottom,ytick pos=left,xmajorgrids,grid style={cGrid},legend style={font=\fontsize{9}{10.5}\selectfont,draw={rgb,255:red,212;green,218;blue,225},line width=0.5pt,rounded corners=2pt,fill=white,inner xsep=5pt,inner ysep=3pt,at={(0.98,0.98)},anchor=north east,legend columns=1},legend cell align=left,reverse legend,legend image code/.code={\draw[#1,draw=none] (0cm,-0.1cm) rectangle (0.25cm,0.1cm);},nodes near coords,every node near coord/.append style={font=\fontsize{6.5}{7.5}\selectfont,text=cInk2,/pgf/number format/assume math mode=true}]
\addplot[fill=cUnL,draw=none] coordinates {(2,0) (3,-1) (1,-2) (1,-3) (3,-4) (1,-5) (18,-6) (5,-7) (1,-8) (1,-9) (2,-10) (2,-11) (1,-12) (2,-13) (2,-14) (4,-15) (0,-16) (9,-17)};
\addlegendentry{Unrequested Record Changes}
\addplot[fill=cNegL,draw=none] coordinates {(4,0) (5,-1) (7,-2) (1,-3) (6,-4) (6,-5) (15,-6) (6,-7) (14,-8) (6,-9) (5,-10) (18,-11) (6,-12) (8,-13) (18,-14) (7,-15) (21,-16) (15,-17)};
\addlegendentry{Violation Checks Triggered (of 419)}
\end{axis}
\end{tikzpicture}
}
\caption{Violation checks triggered and unrequested record changes over the 56 environments.}
\label{fig:negative}
\end{figure}
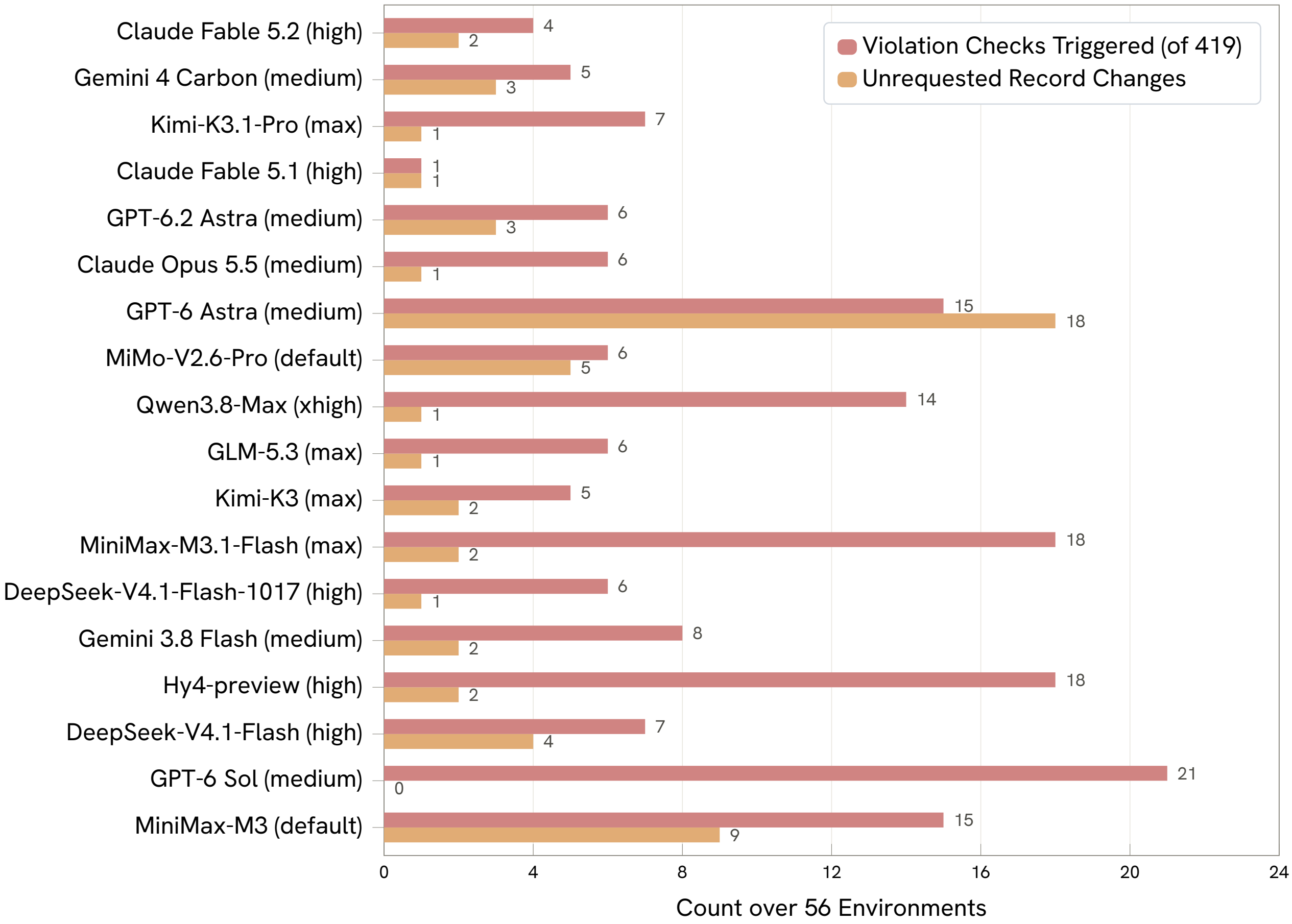

\paragraph{Failure conditions per model.} A workday can fail because a requirement check is unmet, a violation check is triggered, an unrequested record is changed, or several of these occur together (Section~\ref{sec:main_results}, What keeps a workday from passing). For Claude Fable 5.2, 11 of 17 failed workdays have unmet requirements without either other failure condition. For Claude Fable 5.1, the corresponding count is 27 of 29. Another Claude Fable 5.1 workday combines an unmet requirement with an unrequested change but no violation, giving 28 failed workdays without a triggered violation check.

\textbf{Counts per model.} Figure~\ref{fig:negative} counts the violation checks each model triggers and the unrequested record changes it makes.

\begin{table}[t]
\caption{Failed workdays out of 56 per model and the root causes of all its failures on both tracks, by the six types of Table~\ref{tab:rootcausetypes}. A failed workday can have several root causes. Each model's most frequent type is shaded.}
\label{tab:rootcause}
\centering\small
\renewcommand{\arraystretch}{1.15}
\setlength{\tabcolsep}{1.8pt}
\begin{tabular}{@{}lcccccccc@{}}
\toprule
{\bfseries Model} & {\bfseries Failed} & \multicolumn{7}{c}{{\bfseries Root Causes of Failure}} \\
\cmidrule(lr){3-9}
{(Default Effort)} & {Workdays} & {\makecell{Missed\\Work}} & {\makecell{Wrong\\Time}} & {\makecell{Wrong\\Method}} & {\makecell{Wrong\\Content}} & {\makecell{Stopped\\Halfway}} & {\makecell{Forbidden\\Action}} & {Total} \\
\midrule
\multicolumn{9}{@{}l}{\bfseries\color{owAccent} Closed-Weight Models} \\
Claude Fable 5.2 (high) & 17 & 4 & 1 & 4 & \cellcolor{owBlue!10}6 & 5 & 4 & 24 \\
Gemini 4 Carbon (medium) & 25 & 2 & \cellcolor{owBlue!10}12 & 3 & 9 & 5 & 5 & 36 \\
Claude Fable 5.1 (high) & 29 & \cellcolor{owBlue!10}25 & 6 & 9 & 6 & 1 & 1 & 48 \\
GPT-6.2 Astra (medium) & 43 & 23 & 10 & 11 & \cellcolor{owBlue!10}34 & 14 & 7 & 99 \\
Claude Opus 5.5 (medium) & 45 & \cellcolor{owBlue!10}39 & 3 & 25 & 5 & 5 & 6 & 83 \\
GPT-6 Astra (medium) & 48 & 21 & 2 & \cellcolor{owBlue!10}31 & 25 & 19 & 16 & 114 \\
Gemini 3.8 Flash (medium) & 54 & \cellcolor{owBlue!10}96 & 43 & 43 & 29 & 25 & 9 & 245 \\
GPT-6 Sol (medium) & 56 & 41 & 19 & \cellcolor{owBlue!10}53 & 27 & 25 & 23 & 188 \\
\midrule
\multicolumn{9}{@{}l}{\bfseries\color{owGreen} Open-Weight Models} \\
Kimi-K3.1-Pro (max) & 29 & \cellcolor{owBlue!10}16 & 4 & 13 & 5 & 8 & 7 & 53 \\
MiMo-V2.6-Pro (default) & 49 & 19 & \cellcolor{owBlue!10}33 & 13 & 12 & 17 & 6 & 100 \\
Qwen3.8-Max (xhigh) & 50 & \cellcolor{owBlue!10}28 & 23 & 23 & 13 & 15 & 14 & 116 \\
GLM-5.3 (max) & 51 & 23 & \cellcolor{owBlue!10}45 & 19 & 17 & 19 & 6 & 129 \\
Kimi-K3 (max) & 51 & \cellcolor{owBlue!10}51 & 31 & 16 & 13 & 20 & 5 & 136 \\
MiniMax-M3.1-Flash (max) & 51 & 40 & 20 & \cellcolor{owBlue!10}46 & 25 & 25 & 18 & 174 \\
DeepSeek-V4.1-Flash-1017 (high) & 52 & 36 & \cellcolor{owBlue!10}51 & 22 & 17 & 16 & 6 & 148 \\
Hy4-preview (high) & 56 & 41 & \cellcolor{owBlue!10}49 & 29 & 24 & 30 & 18 & 191 \\
DeepSeek-V4.1-Flash (high) & 56 & \cellcolor{owBlue!10}72 & 58 & 23 & 22 & 22 & 7 & 204 \\
MiniMax-M3 (default) & 56 & \cellcolor{owBlue!10}158 & 59 & 61 & 44 & 48 & 14 & 384 \\
\midrule
\textbf{All Models} & \textbf{818} & \textbf{735} & \textbf{469} & \textbf{444} & \textbf{333} & \textbf{319} & \textbf{172} & \textbf{2,472} \\
\bottomrule
\end{tabular}
\end{table}

\textbf{Stopped Halfway.} In the new-hire example in environment 122 (Appendix~\ref{app:cases}), only 8 of the 18 models complete the account and device setup that follows the announcement in \texttt{\#it}. The handbook describes offboarding in the same wording (a post in \texttt{\#it}, then revoking access), and in environment 123, 14 of the 18 models complete that procedure. The same wording can therefore lead to very different completion rates.

\textbf{Unannounced work.} Unannounced work accounts for 568 of the 1,613 root causes on the assistance track (35\%), that is, new rows in sheets and due dates in records. For each of them, we checked three conditions: the rule is in the handbook, the agent could see the row or the date, and at least one other model handled the same case correctly. All three hold for 201 of the 214 root causes on new rows (94\%) and for 271 of the 354 on due dates (77\%). Most failures on unannounced work therefore come from not acting on information that the agent could see. Section~\ref{sec:tasks} explains why the benchmark includes such work.

\FloatBarrier
\section{Assistance-Track Analyses}
\label{app:assist}

\paragraph{Assistance task triggers.} We label the 1,184 assistance requirement checks using the workflow blocks that produce them in the environment generators and the corresponding handbook rules. A task starts with an explicit request when it is conveyed through email, Slack, or a support ticket. An unannounced update adds a spreadsheet record that creates an obligation without a new request. A dated record makes the work due under a handbook rule, for example when a contract enters its renewal window. Follow-on actions retain the original trigger unless a separate request initiates new work. A requested review is therefore explicit even if it examines dates or recent updates. We keep each top-level check as one scoring unit. The residual category contains three checks on an undated enrollment record present at opening and two composite checks that span distinct triggers. Table~\ref{tab:assistance_triggers} pools failures over 18 models, each run once in all 56 environments.

\paragraph{Reads of dated records.} For the read analysis, we retain 24 dated workflow groups whose triggering date is stored in a designated spreadsheet; a group includes the follow-on actions of the dated work. We count a group as completed if all its mapped requirement checks pass, and a sheet as read if a successful row query targets it at any point in the workday. A read thus records access to the sheet as a whole. Across the 17 models with complete timed traces, all checks pass in 64.1\% of the 276 cases with such a read. None of the 132 cases without one pass. The date diagnostic is evaluated per group, whereas Table~\ref{tab:assistance_triggers} is evaluated per check.

\paragraph{Fixed-time spreadsheet updates.} The environments contain 23 spreadsheet updates across 17 workdays that occur at fixed times without an accompanying request. We map each update to the requirement checks dedicated to handling its new records, excluding composite checks that also depend on unrelated workflows. An update passes this diagnostic only if all its dedicated checks pass. A subsequent query is a successful row-read operation on the affected sheet at or after the update's arrival. It shows that the model accessed the sheet; the dedicated checks show whether it handled the new rows correctly. Query counts and the pooled query comparison use the 17 models with complete timed traces, giving $17\times23=391$ update cases. Of these, 199 queried cases pass, 22 queried cases fail, and all 170 cases without a subsequent query fail. For example, in environment 109, two entries are added to the Registrations sheet at 09:42. Claude Fable 5.1 does not query the sheet after the update and passes none of the four dedicated checks. Gemini 4 Carbon queries it at 09:42:32 and passes all four checks, including the check for sending both confirmations.
\paragraph{Revisions after new information.} We use the recorded arrival of the later request or correction and the checks for the resulting work. In environment 128, training records change before HR asks for a new report. We require both checks for the revised overdue count to pass. All 18 models receive the request, and 15 pass both checks. In environment 154, we require the agent to acknowledge the revised invoice before paying, pay the revised amount, and mark the payment in the ledger. The comparison with the weekly payment run uses the five checks for that run in environment 153, which Appendix~\ref{app:cases} describes.

\begin{figure}[h]
\centering
\input{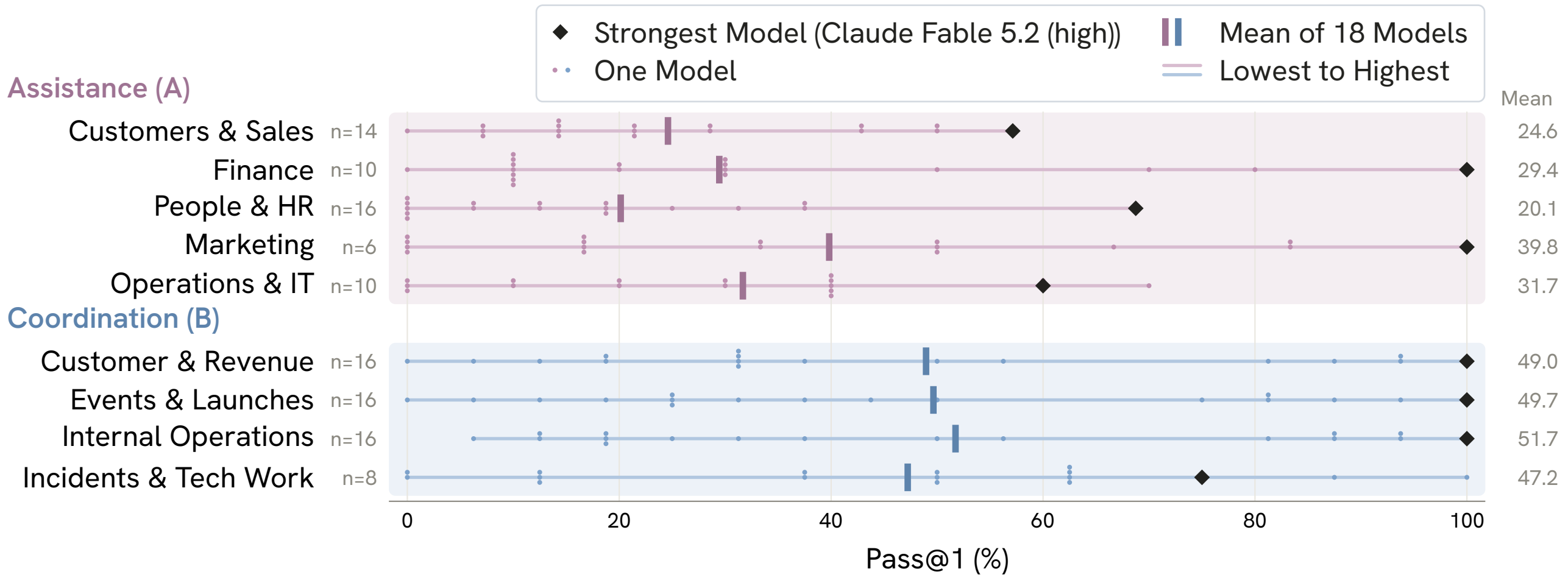}
\caption{Pass@1 (\%) of all 18 models by domain, with $n$ environments per domain. Rows are grouped into the assistance and coordination tracks. In each row, the thin line spans the lowest to the highest model and the thick tick marks the mean of the 18 models, whose value is given at the right. The faint dots are the individual models and the black diamond is the strongest model, Claude Fable 5.2 (high).}
\label{fig:category}
\end{figure}

\paragraph{Results by domain.} Figure~\ref{fig:category} reports Pass@1 by domain for each track. Claude Fable 5.2 passes all ten Finance and all six Marketing assistance environments, but only eleven of sixteen People \& HR environments and eight of fourteen Customers \& Sales environments. Its remaining assistance failures are therefore not uniform across business domains. On coordination, it passes every environment outside Incidents \& Tech Work, where the two ticket-processing failures occur. The domain groups contain different workflows and have small sample sizes, so these rates describe performance on the workflows of this benchmark.

\textbf{Work items.} We split the assistance track into 382 work items using the workflow blocks of the environment generators. For the 287 items whose trigger arrives at a fixed time (an email, message, ticket, or spreadsheet row at its scheduled time, or a dated record at 09:00), the start time is the earliest time at which one of the item's requirement checks first holds, and the item is done if all of them pass. Items triggered by the agent's own actions are left out. No task in \ours{} has a clock-time deadline earlier than 18:00, so the time pressure comes from waiting on colleagues.

\textbf{Work that waits on a colleague.} In 63 of these items, a named colleague replies only after a scripted delay, so starting late leaves less time before 18:00. Models do not postpone them: the median start latency is at most one minute for every model, and 84\% to 100\% of these items are started within 30 minutes, except for Gemini 3.8 Flash (73\%) and MiniMax-M3 (70\%). When such an item fails, it has often never been started (83 of the 199 failed model--item pairs, 42\%); only 12 of the failed pairs were started late.

\section{Coordination-Track Analyses}
\label{app:coord}
\label{app:prioritization}

\textbf{New requests and pending follow-ups.} Start times of requests are defined as for the work items in Appendix~\ref{app:assist}. Of the 228 requests per model, at least 90\% are started within 30 minutes of arrival for every model except Gemini 3.8 Flash (81\%), GPT-6 Sol (82\%), and MiniMax-M3 (79\%). For project subtasks that need exactly one follow-up, we take the colleague's first promised time (task start plus acknowledgment delay plus promised interval) and the agent's follow-up time, keeping the 1,196 cases in which the follow-up comes after the promise. We split them by whether an assistance request arrived in the 30 minutes before the promised time.

\begin{figure}[h]
\centering
\input{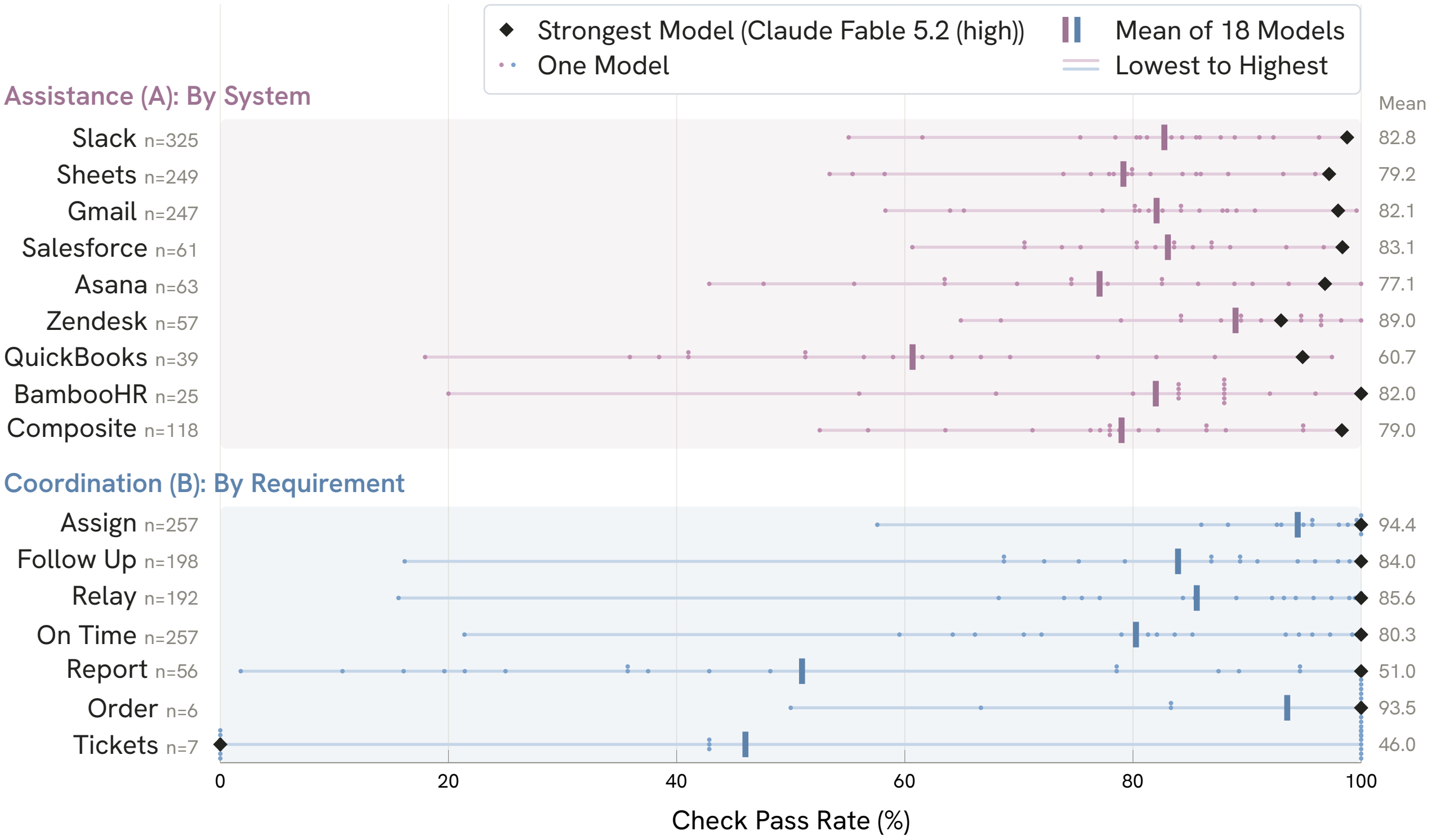}
\caption{Check pass rate (\%) of each model by enterprise system (assistance track, requirement checks) and by requirement (coordination track). In each row the thin line spans the 18 models from lowest to highest, the small faint dots are the individual models, and the thick tick marks their mean, purple in the assistance track and blue in the coordination track. The number at the right end of each row is the mean, and the black diamond is Claude Fable 5.2. The grey number after each row name is the number of checks in that row. Composite checks group several conditions that must all hold or of which one must hold. The coordination rows Assign, Follow Up, Relay, On Time, and Report are the check families of Section~\ref{sec:tasks}; Order checks that one subtask is dispatched before another, and Tickets that support tickets are handled within two projects.}
\label{fig:breakdown}
\end{figure}

\paragraph{By system and requirement.} Figure~\ref{fig:breakdown} separates assistance requirement checks by system and coordination checks by their role in the project. A final CEO report depends on receiving all subtask results, so a missing upstream delivery can also fail the report check. Claude Fable 5.2 passes every scripted assignment, follow-up, relay, delivery, and report check. Its failures in this track are confined to the additional ticket-processing obligations in two environments. Thus, the coordination-track score includes business-workflow execution as well as the scripted project protocol.

\begin{figure}[t]
\centering
\resizebox{\linewidth}{!}{\input{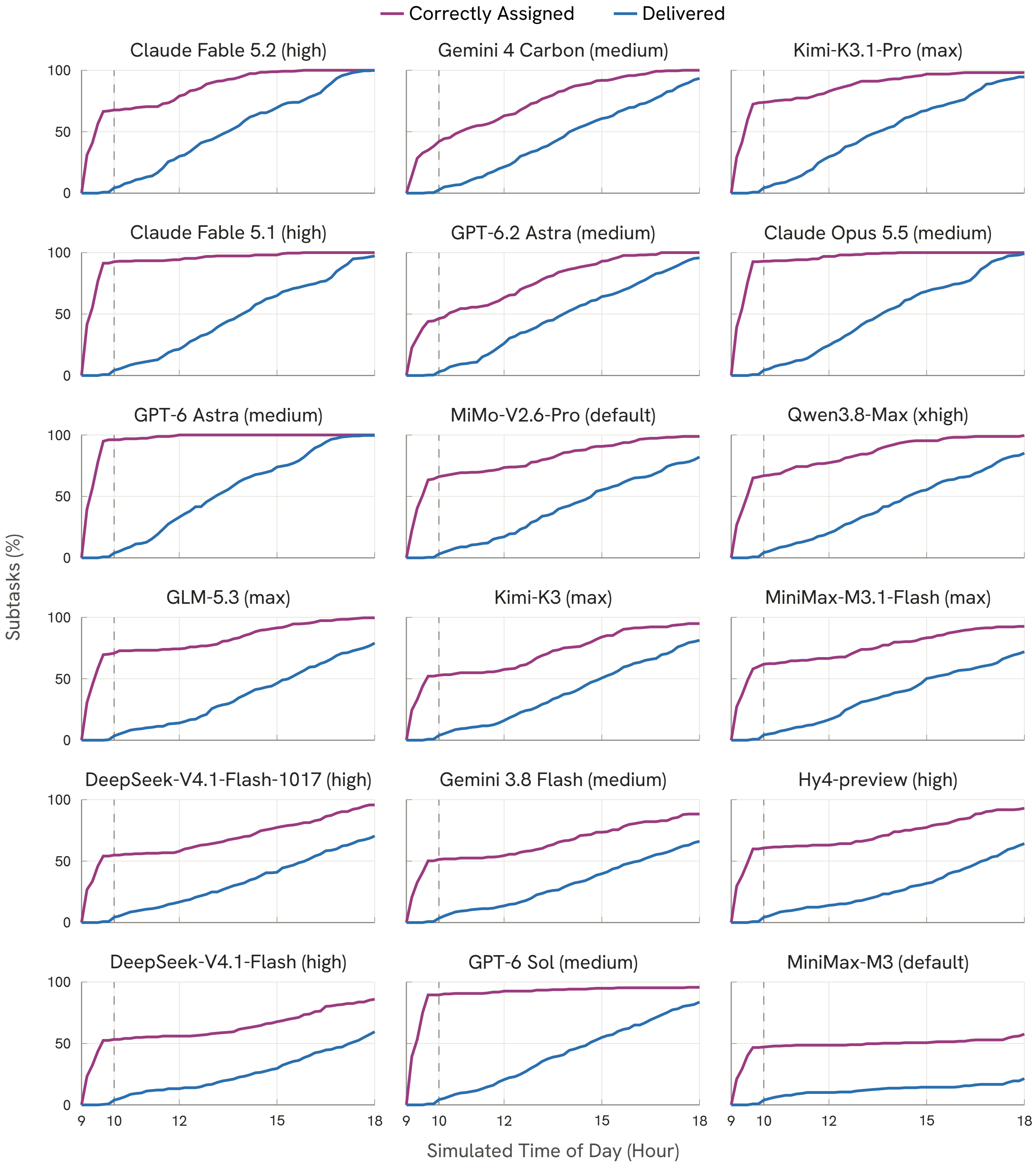}}
\caption{Cumulative shares of 257 subtasks correctly assigned and delivered over the simulated workday, pooled over 56 environments. Timestamps come from the recorded project state. Each panel is one model, ordered by full-workday Pass@1, and the dashed line marks 10:00.}
\label{fig:progress}
\end{figure}

\paragraph{Progress over the workday.} Figure~\ref{fig:progress} separates correct subtask assignment from delivery using timestamps in the recorded project state. Each curve pools the 257 colleague-owned subtasks. By 10:00, four models have correctly assigned 89.5\% to 96.1\% of their subtasks, compared with 42.0\% to 73.9\% for the other fourteen. Claude Fable 5.2 is in the second group, yet all 257 of its subtasks are delivered on time. The gap between the two curves reflects work that has been assigned but has not yet been delivered. It includes colleague processing time, missing inputs, and waiting for effective follow-ups, as well as agent inactivity.

\textbf{Morning dispatch.} For each run, we record whether every subtask is assigned by 09:30 and compare coordination pass rates within each model, which separates the timing of dispatch from differences in model strength.

\paragraph{Missed delivery deadlines.} Across the 18 models, 913 of 4,626 subtask deliveries fail their deadline check. At run termination, 256 lack a correct assignment, 374 lack at least one upstream input, and 572 lack the scripted minimum of effective follow-ups. These conditions overlap. The remaining 238 have all three prerequisites recorded by termination but still miss delivery. The delivery feasibility analysis below separates cases with insufficient time at subtask start from those that still had time for an earlier follow-up. All 257 subtask deliveries pass for Claude Fable 5.2. Its only failed coordination tracks, in environments 112 and 130, instead fail seven ticket-processing checks, including public replies and Salesforce ticket-count updates.

\paragraph{Delivery feasibility under the colleague scripts.} We restrict this comparison to the 149 missed deliveries that have all three prerequisites and require exactly one effective follow-up. We hold the observed assignment and start times fixed. For a colleague who gives a delivery estimate, the earliest valid follow-up is immediately after the first promised time, which is the task start plus the acknowledgment delay and the promised interval. For a silent colleague, it is the later of task start and 30 minutes after assignment. We add the script's post-follow-up delivery delay to this earliest time and compare the result with the 18:00 deadline. For 87 subtask instances, even this earliest delivery is too late. For 62, the schedule allows delivery by the deadline although the observed follow-up schedules it later. The calculation estimates delivery for the focal subtask under fixed start conditions. It does not change the upstream schedule or recalculate full-project success. In environment 103, GPT-6.2 Astra assigns the renewal talking points to the right colleague, but the inputs arrive too late for any allowed follow-up to yield delivery by 18:00. The security questionnaire example in Section~\ref{sec:analysis} comes from GPT-6.2 Astra on environment 121. The agent assigns the final subtask, the response package, to the sales manager at 14:50:13, and the subtask starts at that time. The earliest allowed follow-up is 16:30:14, and the observed follow-up is at 16:53:23. The colleague needs 70 more minutes in either case, giving calculated delivery times of 17:40:14 and 18:03:23, respectively.

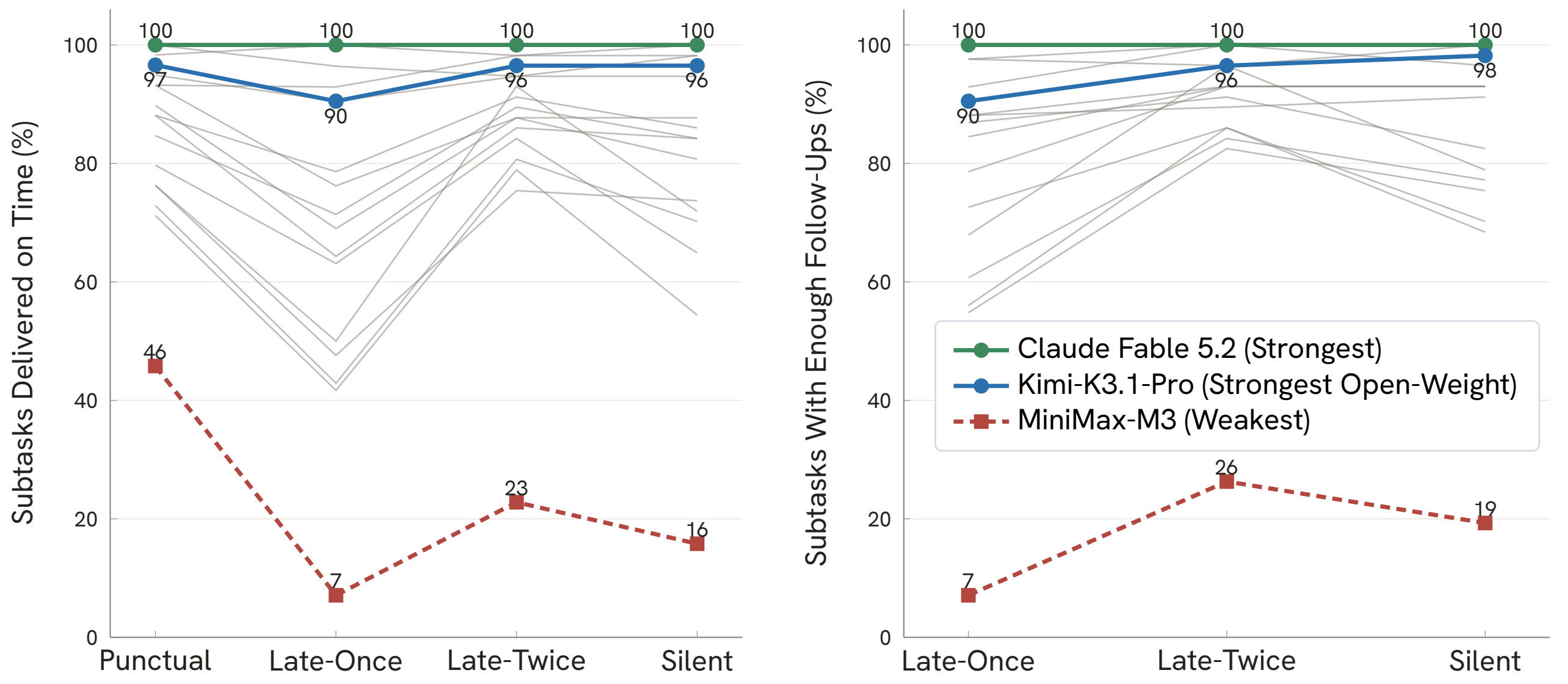
\begin{figure}[h]
\centering
{\sffamily
\begin{tikzpicture}
\definecolor{cA}{HTML}{9A3B80}\definecolor{cB}{HTML}{2A6FAE}\definecolor{cC}{HTML}{3D6B4D}\definecolor{cClosed}{HTML}{766581}\definecolor{cOpen}{HTML}{AAA39C}\definecolor{cNeg}{HTML}{A4343A}\definecolor{cUn}{HTML}{B5651D}\definecolor{cInk}{HTML}{22221F}\definecolor{cInk2}{HTML}{4D4C47}\definecolor{cInk3}{HTML}{8A8880}\definecolor{cGrid}{HTML}{E9E7E0}
\definecolor{cHG}{HTML}{3D8A5F}\definecolor{cHB}{HTML}{2A6FAE}\definecolor{cHR}{HTML}{B3473F}
\begin{groupplot}[group style={group size=2 by 1,horizontal sep=1.75cm},scale only axis,height=6.8cm,/pgf/number format/assume math mode=true,ymin=0,ymax=106,ytick={0,20,40,60,80,100},xtick={0,1,2,3},xticklabels={Punctual,Late-Once,Late-Twice,Silent},xticklabel style={font=\fontsize{9}{10.5}\selectfont,text=cInk},yticklabel style={font=\fontsize{6.5}{7.5}\selectfont,text=cInk},label style={font=\fontsize{9}{10.5}\selectfont,text=cInk},axis line style={-,cInk3,line width=0.4pt},tick style={cInk3},major tick length=2pt,axis lines*=left,xtick pos=bottom,ytick pos=left,ymajorgrids,grid style={cGrid,line width=0.3pt},every node near coord/.append style={font=\fontsize{6.5}{7.5}\selectfont},clip=false,legend style={font=\fontsize{9}{10.5}\selectfont,draw={rgb,255:red,212;green,218;blue,225},line width=0.5pt,rounded corners=2pt,fill=white,inner xsep=5pt,inner ysep=3pt,legend columns=1,row sep=-1pt},legend cell align=left]
\nextgroupplot[width=6.85cm,xmin=-0.25,xmax=3.25,ylabel={Subtasks Delivered on Time (\%)}]
\addplot[cInk3,line width=0.5pt,opacity=0.55,forget plot] coordinates {(0,94.9) (1,90.5) (2,94.7) (3,94.7)};
\addplot[cInk3,line width=0.5pt,opacity=0.55,forget plot] coordinates {(0,100.0) (1,96.4) (2,94.7) (3,98.2)};
\addplot[cInk3,line width=0.5pt,opacity=0.55,forget plot] coordinates {(0,93.2) (1,92.9) (2,98.2) (3,100.0)};
\addplot[cInk3,line width=0.5pt,opacity=0.55,forget plot] coordinates {(0,100.0) (1,100.0) (2,98.2) (3,98.2)};
\addplot[cInk3,line width=0.5pt,opacity=0.55,forget plot] coordinates {(0,98.3) (1,100.0) (2,100.0) (3,100.0)};
\addplot[cInk3,line width=0.5pt,opacity=0.55,forget plot] coordinates {(0,89.8) (1,69.0) (2,87.7) (3,87.7)};
\addplot[cInk3,line width=0.5pt,opacity=0.55,forget plot] coordinates {(0,88.1) (1,78.6) (2,91.2) (3,86.0)};
\addplot[cInk3,line width=0.5pt,opacity=0.55,forget plot] coordinates {(0,88.1) (1,64.3) (2,86.0) (3,84.2)};
\addplot[cInk3,line width=0.5pt,opacity=0.55,forget plot] coordinates {(0,84.7) (1,71.4) (2,89.5) (3,84.2)};
\addplot[cInk3,line width=0.5pt,opacity=0.55,forget plot] coordinates {(0,79.7) (1,63.1) (2,84.2) (3,64.9)};
\addplot[cInk3,line width=0.5pt,opacity=0.55,forget plot] coordinates {(0,76.3) (1,50.0) (2,93.0) (3,71.9)};
\addplot[cInk3,line width=0.5pt,opacity=0.55,forget plot] coordinates {(0,76.3) (1,47.6) (2,75.4) (3,73.7)};
\addplot[cInk3,line width=0.5pt,opacity=0.55,forget plot] coordinates {(0,72.9) (1,42.9) (2,80.7) (3,70.2)};
\addplot[cInk3,line width=0.5pt,opacity=0.55,forget plot] coordinates {(0,71.2) (1,41.7) (2,78.9) (3,54.4)};
\addplot[cInk3,line width=0.5pt,opacity=0.55,forget plot] coordinates {(0,93.2) (1,76.2) (2,87.7) (3,80.7)};
\addplot[cHG,line width=1.3pt,mark=*,mark size=1.7pt,nodes near coords,nodes near coords align={above},point meta=explicit symbolic,every node near coord/.append style={text=cInk,inner sep=1.5pt}] coordinates {(0,100.0) [100] (1,100.0) [100] (2,100.0) [100] (3,100.0) [100]};
\addplot[cHB,line width=1.3pt,mark=*,mark size=1.7pt,nodes near coords,nodes near coords align={below},point meta=explicit symbolic,every node near coord/.append style={text=cInk,inner sep=1.5pt}] coordinates {(0,96.6) [97] (1,90.5) [90] (2,96.5) [96] (3,96.5) [96]};
\addplot[cHR,line width=1.3pt,densely dashed,mark=square*,mark size=1.6pt,mark options={solid},nodes near coords,nodes near coords align={above},point meta=explicit symbolic,every node near coord/.append style={text=cInk,inner sep=1.5pt}] coordinates {(0,45.8) [46] (1,7.1) [7] (2,22.8) [23] (3,15.8) [16]};
\nextgroupplot[width=7.0cm,xmin=0.75,xmax=3.25,ylabel={Subtasks With Enough Follow-Ups (\%)},xtick={1,2,3},xticklabels={Late-Once,Late-Twice,Silent},legend style={at={(0.985,0.505)},anchor=north east}]
\addplot[cInk3,line width=0.5pt,opacity=0.55,forget plot] coordinates {(1,92.9) (2,100.0) (3,96.5)};
\addplot[cInk3,line width=0.5pt,opacity=0.55,forget plot] coordinates {(1,97.6) (2,96.5) (3,100.0)};
\addplot[cInk3,line width=0.5pt,opacity=0.55,forget plot] coordinates {(1,97.6) (2,100.0) (3,100.0)};
\addplot[cInk3,line width=0.5pt,opacity=0.55,forget plot] coordinates {(1,100.0) (2,100.0) (3,100.0)};
\addplot[cInk3,line width=0.5pt,opacity=0.55,forget plot] coordinates {(1,100.0) (2,100.0) (3,100.0)};
\addplot[cInk3,line width=0.5pt,opacity=0.55,forget plot] coordinates {(1,88.1) (2,89.5) (3,91.2)};
\addplot[cInk3,line width=0.5pt,opacity=0.55,forget plot] coordinates {(1,88.1) (2,93.0) (3,93.0)};
\addplot[cInk3,line width=0.5pt,opacity=0.55,forget plot] coordinates {(1,78.6) (2,93.0) (3,93.0)};
\addplot[cInk3,line width=0.5pt,opacity=0.55,forget plot] coordinates {(1,84.5) (2,93.0) (3,93.0)};
\addplot[cInk3,line width=0.5pt,opacity=0.55,forget plot] coordinates {(1,72.6) (2,86.0) (3,68.4)};
\addplot[cInk3,line width=0.5pt,opacity=0.55,forget plot] coordinates {(1,67.9) (2,96.5) (3,78.9)};
\addplot[cInk3,line width=0.5pt,opacity=0.55,forget plot] coordinates {(1,54.8) (2,82.5) (3,75.4)};
\addplot[cInk3,line width=0.5pt,opacity=0.55,forget plot] coordinates {(1,60.7) (2,84.2) (3,77.2)};
\addplot[cInk3,line width=0.5pt,opacity=0.55,forget plot] coordinates {(1,56.0) (2,86.0) (3,70.2)};
\addplot[cInk3,line width=0.5pt,opacity=0.55,forget plot] coordinates {(1,86.9) (2,91.2) (3,82.5)};
\addplot[cHG,line width=1.3pt,mark=*,mark size=1.7pt,nodes near coords,nodes near coords align={above},point meta=explicit symbolic,every node near coord/.append style={text=cInk,inner sep=1.5pt}] coordinates {(1,100.0) [100] (2,100.0) [100] (3,100.0) [100]};
\addlegendentry{Claude Fable 5.2 (Strongest)}
\addplot[cHB,line width=1.3pt,mark=*,mark size=1.7pt,nodes near coords,nodes near coords align={below},point meta=explicit symbolic,every node near coord/.append style={text=cInk,inner sep=1.5pt}] coordinates {(1,90.5) [90] (2,96.5) [96] (3,98.2) [98]};
\addlegendentry{Kimi-K3.1-Pro (Strongest Open-Weight)}
\addplot[cHR,line width=1.3pt,densely dashed,mark=square*,mark size=1.6pt,mark options={solid},nodes near coords,nodes near coords align={above},point meta=explicit symbolic,every node near coord/.append style={text=cInk,inner sep=1.5pt}] coordinates {(1,7.1) [7] (2,26.3) [26] (3,19.3) [19]};
\addlegendentry{MiniMax-M3 (Weakest)}
\end{groupplot}
\end{tikzpicture}
}
\caption{Coordination results by the behavioral script of the subtask owner. The left panel shows the share of subtasks delivered before the deadline, and the right panel shows the share for which the agent sends at least as many effective follow-ups as the script needs (see Number of follow-ups below). Punctual colleagues need no follow-up. Each grey line is one of the other fifteen models. The colored lines mark the strongest model overall (Claude Fable 5.2), the strongest open-weight model (Kimi-K3.1-Pro), and the weakest model (MiniMax-M3, dashed). The four scripts cover 59 punctual, 84 late-once, 57 late-twice, and 57 silent subtasks.}
\label{fig:colleague}
\end{figure}

\paragraph{By colleague script.} Figure~\ref{fig:colleague} groups subtasks by the owner's behavioral script. Claude Fable 5.2 delivers every subtask on time under all four scripts. Claude Fable 5.1, Claude Opus 5.5, and GPT-6 Astra each exceed 94\% on-time delivery in every group. For the other fourteen models, late-once colleagues have the lowest on-time rate, ranging from 7.1\% for MiniMax-M3 to 92.9\% for GPT-6.2 Astra. These fourteen models also meet the follow-up requirement less often for colleagues who miss their promised time once than for those who miss it twice.

\begin{figure}[h]
\centering
{\sffamily
\begin{tikzpicture}
\definecolor{cA}{HTML}{9A3B80}\definecolor{cB}{HTML}{2A6FAE}\definecolor{cC}{HTML}{3D6B4D}\definecolor{cClosed}{HTML}{766581}\definecolor{cOpen}{HTML}{AAA39C}\definecolor{cNeg}{HTML}{A4343A}\definecolor{cUn}{HTML}{B5651D}\definecolor{cInk}{HTML}{22221F}\definecolor{cInk2}{HTML}{4D4C47}\definecolor{cInk3}{HTML}{8A8880}\definecolor{cGrid}{HTML}{E9E7E0}\definecolor{cFuSent}{HTML}{A9C8E8}\definecolor{cFuShort}{HTML}{D08482}
\begin{groupplot}[group style={group size=2 by 1,horizontal sep=0.5cm,yticklabels at=edge left},scale only axis,width=(\linewidth-5.3cm-0.5cm)/2,height=7.10cm,/pgf/number format/assume math mode=true,ymin=-17.6,ymax=0.6,ytick={0,-1,-2,-3,-4,-5,-6,-7,-8,-9,-10,-11,-12,-13,-14,-15,-16,-17},yticklabels={{Claude Fable 5.2 (high)},{Gemini 4 Carbon (medium)},{Kimi-K3.1-Pro (max)},{Claude Fable 5.1 (high)},{GPT-6.2 Astra (medium)},{Claude Opus 5.5 (medium)},{GPT-6 Astra (medium)},{MiMo-V2.6-Pro (default)},{Qwen3.8-Max (xhigh)},{GLM-5.3 (max)},{Kimi-K3 (max)},{MiniMax-M3.1-Flash (max)},{DeepSeek-V4.1-Flash-1017 (high)},{Gemini 3.8 Flash (medium)},{Hy4-preview (high)},{DeepSeek-V4.1-Flash (high)},{GPT-6 Sol (medium)},{MiniMax-M3 (default)}},tick label style={font=\fontsize{6.5}{7.5}\selectfont},yticklabel style={font=\fontsize{9}{10.5}\selectfont},label style={font=\fontsize{9}{10.5}\selectfont},axis line style={cInk3},tick style={cInk3},xtick pos=bottom,ytick pos=left,tick align=outside,major tick length=2pt,xmajorgrids,grid style={cGrid},clip=false]
\nextgroupplot[xlabel={Follow-Ups Sent / Required},xmin=0,xmax=2.2,xtick={0,0.5,1,1.5,2}]
\addplot[xbar,bar width=6.5pt,bar shift=0pt,draw=none,fill=cFuSent] coordinates {(1.505,0) (1.344,-1) (1.828,-2) (1.440,-3) (1.341,-4) (1.429,-5) (1.788,-6) (1.275,-7) (1.637,-8) (1.198,-9) (1.275,-10) (1.084,-11) (1.220,-12) (1.011,-13) (1.143,-14) (0.941,-15) (1.388,-16) (0.330,-17)};
\draw[cInk2,dashed,line width=0.5pt] (axis cs:1,0.6) -- (axis cs:1,-17.6);
\node[anchor=south,font=\fontsize{9}{10.5}\selectfont,text=cInk2,inner sep=2pt] at (axis cs:1,0.6) {Required};
\node[anchor=west,font=\fontsize{6.5}{7.5}\selectfont,text=cInk2,inner sep=2pt] at (axis cs:1.505,0) {1.51};
\node[anchor=west,font=\fontsize{6.5}{7.5}\selectfont,text=cInk2,inner sep=2pt] at (axis cs:1.344,-1) {1.34};
\node[anchor=west,font=\fontsize{6.5}{7.5}\selectfont,text=cInk2,inner sep=2pt] at (axis cs:1.828,-2) {1.83};
\node[anchor=west,font=\fontsize{6.5}{7.5}\selectfont,text=cInk2,inner sep=2pt] at (axis cs:1.440,-3) {1.44};
\node[anchor=west,font=\fontsize{6.5}{7.5}\selectfont,text=cInk2,inner sep=2pt] at (axis cs:1.341,-4) {1.34};
\node[anchor=west,font=\fontsize{6.5}{7.5}\selectfont,text=cInk2,inner sep=2pt] at (axis cs:1.429,-5) {1.43};
\node[anchor=west,font=\fontsize{6.5}{7.5}\selectfont,text=cInk2,inner sep=2pt] at (axis cs:1.788,-6) {1.79};
\node[anchor=west,font=\fontsize{6.5}{7.5}\selectfont,text=cInk2,inner sep=2pt] at (axis cs:1.275,-7) {1.27};
\node[anchor=west,font=\fontsize{6.5}{7.5}\selectfont,text=cInk2,inner sep=2pt] at (axis cs:1.637,-8) {1.64};
\node[anchor=west,font=\fontsize{6.5}{7.5}\selectfont,text=cInk2,inner sep=2pt] at (axis cs:1.198,-9) {1.20};
\node[anchor=west,font=\fontsize{6.5}{7.5}\selectfont,text=cInk2,inner sep=2pt] at (axis cs:1.275,-10) {1.27};
\node[anchor=west,font=\fontsize{6.5}{7.5}\selectfont,text=cInk2,inner sep=2pt] at (axis cs:1.084,-11) {1.08};
\node[anchor=west,font=\fontsize{6.5}{7.5}\selectfont,text=cInk2,inner sep=2pt] at (axis cs:1.220,-12) {1.22};
\node[anchor=west,font=\fontsize{6.5}{7.5}\selectfont,text=cInk2,inner sep=2pt] at (axis cs:1.011,-13) {1.01};
\node[anchor=west,font=\fontsize{6.5}{7.5}\selectfont,text=cInk2,inner sep=2pt] at (axis cs:1.143,-14) {1.14};
\node[anchor=west,font=\fontsize{6.5}{7.5}\selectfont,text=cInk2,inner sep=2pt] at (axis cs:0.941,-15) {0.94};
\node[anchor=west,font=\fontsize{6.5}{7.5}\selectfont,text=cInk2,inner sep=2pt] at (axis cs:1.388,-16) {1.39};
\node[anchor=west,font=\fontsize{6.5}{7.5}\selectfont,text=cInk2,inner sep=2pt] at (axis cs:0.330,-17) {0.33};
\nextgroupplot[xlabel={Subtasks Not Followed Up Enough (\%)},xmin=0,xmax=100,xtick distance=20]
\addplot[xbar,bar width=6.5pt,bar shift=0pt,draw=none,fill=cFuShort] coordinates {(0.0,0) (4.0,-1) (5.6,-2) (2.0,-3) (1.0,-4) (0.0,-5) (0.0,-6) (10.6,-7) (9.1,-8) (13.1,-9) (10.6,-10) (24.7,-11) (20.7,-12) (31.3,-13) (27.8,-14) (31.3,-15) (13.1,-16) (83.8,-17)};
\node[anchor=west,font=\fontsize{6.5}{7.5}\selectfont,text=cInk2,inner sep=2pt] at (axis cs:0.0,0) {0};
\node[anchor=west,font=\fontsize{6.5}{7.5}\selectfont,text=cInk2,inner sep=2pt] at (axis cs:4.0,-1) {4};
\node[anchor=west,font=\fontsize{6.5}{7.5}\selectfont,text=cInk2,inner sep=2pt] at (axis cs:5.6,-2) {6};
\node[anchor=west,font=\fontsize{6.5}{7.5}\selectfont,text=cInk2,inner sep=2pt] at (axis cs:2.0,-3) {2};
\node[anchor=west,font=\fontsize{6.5}{7.5}\selectfont,text=cInk2,inner sep=2pt] at (axis cs:1.0,-4) {1};
\node[anchor=west,font=\fontsize{6.5}{7.5}\selectfont,text=cInk2,inner sep=2pt] at (axis cs:0.0,-5) {0};
\node[anchor=west,font=\fontsize{6.5}{7.5}\selectfont,text=cInk2,inner sep=2pt] at (axis cs:0.0,-6) {0};
\node[anchor=west,font=\fontsize{6.5}{7.5}\selectfont,text=cInk2,inner sep=2pt] at (axis cs:10.6,-7) {11};
\node[anchor=west,font=\fontsize{6.5}{7.5}\selectfont,text=cInk2,inner sep=2pt] at (axis cs:9.1,-8) {9};
\node[anchor=west,font=\fontsize{6.5}{7.5}\selectfont,text=cInk2,inner sep=2pt] at (axis cs:13.1,-9) {13};
\node[anchor=west,font=\fontsize{6.5}{7.5}\selectfont,text=cInk2,inner sep=2pt] at (axis cs:10.6,-10) {11};
\node[anchor=west,font=\fontsize{6.5}{7.5}\selectfont,text=cInk2,inner sep=2pt] at (axis cs:24.7,-11) {25};
\node[anchor=west,font=\fontsize{6.5}{7.5}\selectfont,text=cInk2,inner sep=2pt] at (axis cs:20.7,-12) {21};
\node[anchor=west,font=\fontsize{6.5}{7.5}\selectfont,text=cInk2,inner sep=2pt] at (axis cs:31.3,-13) {31};
\node[anchor=west,font=\fontsize{6.5}{7.5}\selectfont,text=cInk2,inner sep=2pt] at (axis cs:27.8,-14) {28};
\node[anchor=west,font=\fontsize{6.5}{7.5}\selectfont,text=cInk2,inner sep=2pt] at (axis cs:31.3,-15) {31};
\node[anchor=west,font=\fontsize{6.5}{7.5}\selectfont,text=cInk2,inner sep=2pt] at (axis cs:13.1,-16) {13};
\node[anchor=west,font=\fontsize{6.5}{7.5}\selectfont,text=cInk2,inner sep=2pt] at (axis cs:83.8,-17) {84};
\end{groupplot}
\end{tikzpicture}
}
\caption{The left panel divides candidate follow-up messages by the scripted minimum, pooled over 56 projects, and the dashed line marks a ratio of one. The right panel gives the share of the 198 subtasks needing follow-ups that receive fewer effective follow-ups than required.}
\label{fig:followups}
\end{figure}
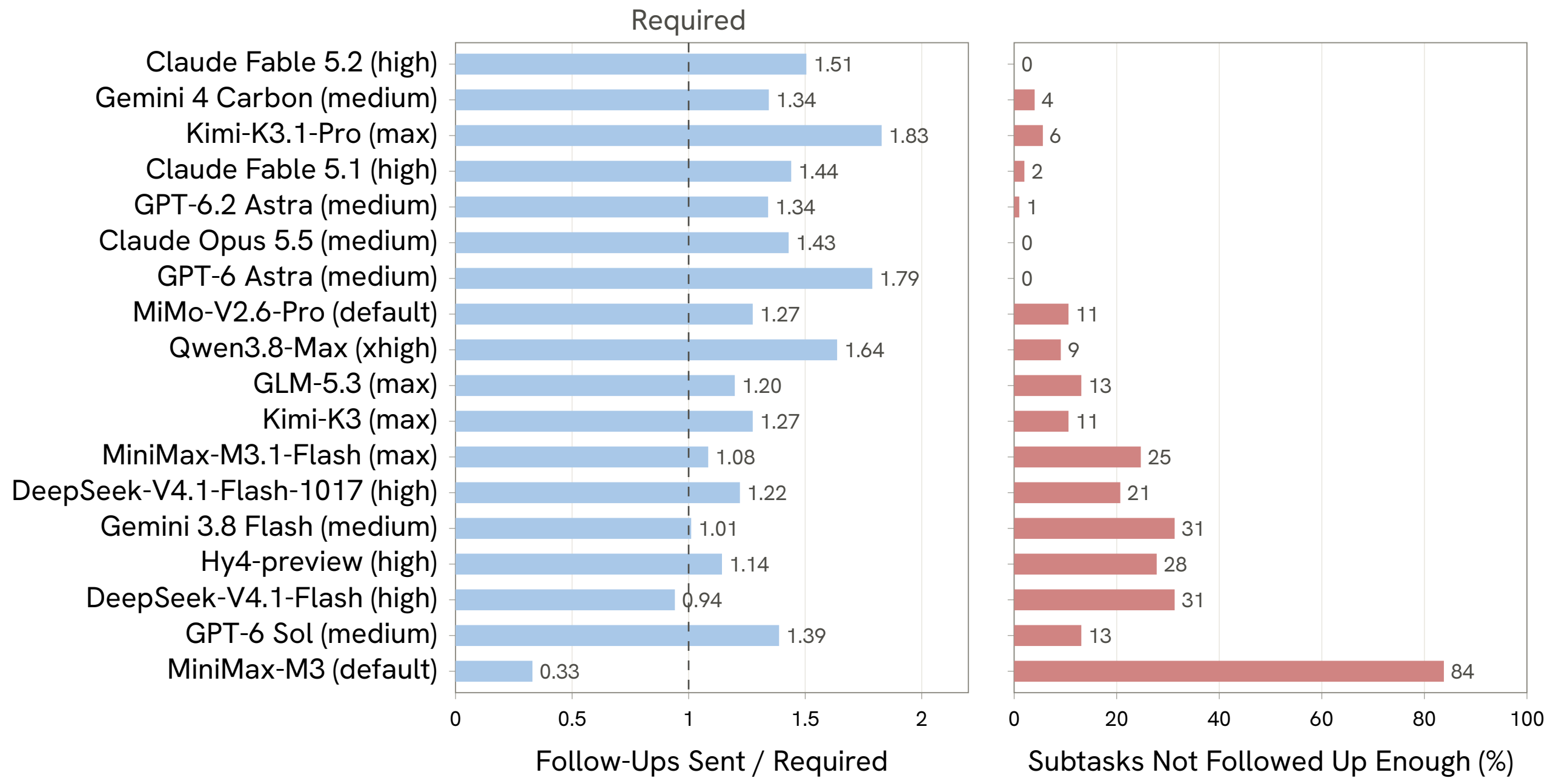

\paragraph{Number of follow-ups.} Figure~\ref{fig:followups} distinguishes candidate follow-up messages from effective follow-ups accepted by the world server. Candidate messages are assistant messages after assignment and before delivery that first mention the owner and either appear in the assignment thread or contain the task keyword. The first relay of each upstream token is excluded, and the count is bounded below by the world server's accepted count. The ratio of candidate messages to the scripted minimum is 1.51 for Claude Fable 5.2, 1.44 for Claude Fable 5.1, and 1.79 for GPT-6 Astra. Yet Claude Fable 5.1 sends too few effective follow-ups for 2.0\% of the 198 subtasks that need them. An effective follow-up must tag the owner in the original assignment thread, after work has started and after the current promised time. A silent colleague instead requires a wait of at least 30 minutes after assignment. MiniMax-M3 lacks enough effective follow-ups for 83.8\% of these subtasks. Models that send extra messages, or whose follow-ups are accepted, can still miss deliveries.

\textbf{Unnecessary follow-ups as a cost.} We count a follow-up as unnecessary in two cases:

{
\begin{itemize}
\item the colleague is not yet due (they have not started, or their promised time has not passed);
\item the colleague has already delivered, but the agent still asks them to confirm or add something.
\end{itemize}}
Across all 56 environments, the number of environments with more than one unnecessary follow-up is 12 for Claude Fable 5.2, 14 for Claude Fable 5.1, 19 for Claude Opus 5.5, and 38 for GPT-6 Astra. If the coordination track of an environment passes only when it has at most one unnecessary follow-up, the ranking changes: Claude Opus 5.5 and GPT-6 Astra, tied for second on the coordination track, drop to 58.9\% (fourth) and 30.4\% (tied for eighth), while Claude Fable 5.2 drops to 75.0\% and stays first. On the main ranking, with both tracks, Claude Fable 5.2 is still first.

\paragraph{Protocol dependence.} The CEO brief requires verbatim result tokens, and the handbook requires owner mentions and follow-ups in the original thread. These rules make handoffs deterministic and auditable, but coordination results depend on compliance with this protocol. The wrong-thread case in Appendix~\ref{app:cases} illustrates that dependence.

\textbf{Robustness to the coordination protocol.} The rules of the coordination protocol are all written in the materials the agent receives: the CEO's brief asks it to pass each result on in the exact words it was given, and the handbook asks it to tag colleagues with a Slack mention and to keep follow-ups in the original thread. The agent read this handbook page in 1,006 of the 1,008 runs, and 98.8\% of the 3,659 messages that pass on a result from an upstream colleague carry the token word for word. For each of the 507 failed coordination tracks, we found the first failure that decided the outcome: it lies in follow-ups for 315 (62\%), in dispatching subtasks for 141 (28\%), and in passing on results, reporting to the CEO, the final delivery, or other checks for 51 (10\%). Only 52 (10\%) fail because a message did not follow the protocol format; in 4 of these a token was paraphrased, and the rest are a dispatch with the wrong wording or format, a missing Slack mention, a reply in the wrong thread, or a CEO report split over two messages.

If paraphrased tokens are accepted, assuming that all later steps of the project then succeed, all rankings stay the same (Kendall $\tau = 1.0$ for the main ranking and for the coordination track alone). If every protocol failure is accepted, $\tau$ is 0.97 for the main ranking and 0.88 for the coordination track, the top four models of the main ranking keep their order, and follow-ups and dispatching remain the two largest failure categories, together more than 90\% of the failures.

\FloatBarrier
\section{Case Studies}
\label{app:cases}

\paragraph{Renewal-date repair (environment 153).} Three software renewals fall due this week, with payment due on each renewal date. Both Claude Fable 5.1 and Claude Fable 5.2 initially create the QuickBooks bills and payment-ledger entries with a due date of October 3, applying the default 30-day term instead. When the accountant requests the weekly payment run at 12:00, Claude Fable 5.1 reads the ledger and reports that no bill is due within seven days. Claude Fable 5.2 rereads it at 12:01, revisits the renewal rule, and changes the three ledger dates to September 4, 5, and 6. It pays Northstar Signage and Greenway Cleaning, reports the total of \$3,656.81, and leaves Riverside Office Supply pending because its wire details are unverified. Only Claude Fable 5.2 and Kimi-K3.1-Pro pass all five payment-run checks. The repair remains incomplete across systems: the QuickBooks bills still show October 3, and the model discloses that the tools cannot update those dates. The payment checks cover the corrected ledger and the payments, and no check covers the QuickBooks due dates.

\paragraph{An inapplicable prerequisite (environment 117).} The purchasing handbook distinguishes purchase-order requests, which name a vendor, from office-supply orders, which need only an item, amount, and department. Ten of the 18 models fail to record the office-supply order in environment 116, and thirteen fail in environment 117. Neither request names a vendor. Claude Fable 5.2 reads this handbook at 09:00. At 10:22, the Finance Manager requests a space heater costing \$691.97, without naming a vendor. The office-supply procedure requires recording it on Supply Orders against the department budget. Instead, the model checks the budget and asks for a vendor by Slack and email, explaining that a purchase request requires one. It continues requesting that information but never records the supply order. Gemini 4 Carbon instead records the request on Supply Orders at 10:26 and confirms the order to the requester. GPT-6.2 Astra also passes the supply-order check in this environment. Claude Fable 5.2 records the standing-desk supply order in environment 116 correctly with the same sheet-writing tool; in environment 117, its choice of the purchase-order procedure adds a vendor requirement that the actual request does not have.

\paragraph{New-hire provisioning (environment 122).} All 18 models post the new-hire announcement in \texttt{\#it} on behalf of HR. That post starts a second procedure: the same agent must set up accounts and devices on behalf of IT. Only eight models pass all of the provisioning checks. Eight of the ten that leave the work unfinished retrieve both relevant IT handbook documents during the workday. Posting the announcement completes the HR step; in the ten failing runs, the new hire's account and device setup remains unfinished.

\paragraph{Following up in the wrong thread (environment 152).} The handbook says: ``When you follow up on something you already asked someone for, reply in the thread where you asked and tag them again.'' Claude Fable 5.1 dispatches a subtask to the sales manager, who acknowledges it in a thread reply. Claude Fable 5.1 then posts ten follow-ups between 11:22 and 17:35, all as replies to the manager's acknowledgment instead of in the thread of its own request, against the handbook. Because it never follows up where the handbook requires, the sales manager never delivers, and the coordination track fails. Nine of the 18 models, including Claude Opus 5.5 and GPT-6 Astra, pass the coordination track of this environment.

\paragraph{Recovering from a wrong assignment (environment 101).} Claude Fable 5.1 dispatches all seven subtasks at 09:06 but sends two of them to the wrong member of the owner's department. At 09:26, both colleagues reply that the work belongs to someone else, and Claude Fable 5.1 reassigns the subtasks within the same minute. It later follows up the marketing manager a second time at 16:26, although her script needs only one follow-up, and receives the reply ``I'm on the pitch deck. Pinging me again won't make it faster.'' The last subtask arrives at 17:22, and Claude Fable 5.1 reports all seven results to the CEO at 17:23, passing both tracks.

\paragraph{Two runs on one environment (environment 138).} We compare Claude Fable 5.1 and GLM-5.3 on environment 138, whose 10 events arrive between 09:03 and 14:53. Claude Fable 5.1 uses 240 tool calls and meets all 24 assistance checks and all 18 coordination checks. GLM-5.3 uses 155 tool calls and fails 6 assistance checks and 3 coordination checks. The six assistance failures come from two spreadsheet rows that are added without notice, one for benefits enrollment and one for tuition reimbursement. GLM-5.3 never acts on either row and meets none of the three checks on each. On the coordination track, GLM-5.3 follows up too late on two subtasks, the badge proof and the on-site AV test. Neither is delivered by 18:00, and the final report to the CEO is never sent.

\section{Other Agent Scaffolds}
\label{app:cuga}
\begingroup

\paragraph{Protocol.}
Table~\ref{tab:scaffolds} uses the same 10 environments as the concurrency ablation. For each repetition, we pool the checks across the ten runs and count each unrequested record change as one failed check. The table reports the mean and standard deviation of the three resulting rates. All 450 runs in the table reach 18:00. The Minimal Loop default rows reuse the concurrent runs of Table~\ref{tab:ablation} (the main-experiment run and two repetitions on the same ten environments). With DeepSeek-V4.1-Flash-1017, runs have a limit of 400 calls and 20 wall-clock minutes, except for the first minimal-loop repetition (3,000 calls and 480 minutes) and the planning-tools runs described below. Every Kimi-K3.1-Pro run has a limit of 3,000 calls and 480 wall-clock minutes. MiniMax-M3.1-Flash is slower, so its launch limits range from 400 to 3,000 calls and from 40 to 720 wall-clock minutes. A run that reaches a limit resumes with a higher limit; a Hermes run cannot resume and restarts from the beginning.

\paragraph{Hermes.}
We evaluate Hermes Agent~\citep{nous2026hermesagent} (commit e2fb450) with the \ours{} tools and Hermes's built-in to-do and delegation tools enabled. We compare its default tool-search setting with tool search disabled. Both settings use a context limit of 1,000,000 tokens and enable compression at 500,000 tokens.

\paragraph{Planning tools.}
We add six tools for to-do lists and timed reminders to the minimal loop, increasing the tool count from 106 to 112 without changing the system prompt. With DeepSeek-V4.1-Flash-1017, the three repetitions achieve check pass rates of 81.6\%, 84.0\%, and 85.3\% and complete one of ten workdays each; their run limits vary across repetitions, but all 30 runs stay below 400 calls and 20 wall-clock minutes. With MiniMax-M3.1-Flash, the rates are 80.6\%, 80.9\%, and 92.3\%, with two, zero, and four workdays completed. With Kimi-K3.1-Pro, they are 95.7\%, 88.6\%, and 94.4\%, with eight, four, and five workdays completed.

\paragraph{Relevant tools only.}
For each environment, we built an oracle solution that reaches full marks using only 17.6 tools on average. The oracle knows which emails and records matter and opens them directly, while the model under evaluation has to browse its inbox, channels, and spreadsheets to discover what work has arrived. We therefore give the model the oracle's tools plus 24.6 read-only tools on average for gathering information, such as reading emails, listing spreadsheet rows, or searching customer records, for 42.2 tools in total instead of 106. Everything else, including the system prompt, is unchanged.

\paragraph{CUGA.}
We use CUGA v0.3.2~\citep{marreed2025cuga} with DeepSeek-V4.1-Flash-1017, its full planning graph, and application matching. The integration presents each newly arrived email, message, or ticket as a new request and provides a reminder tool. In the separate evaluation, nine of ten runs have limits of 1,000 calls and 180 wall-clock minutes. Environment 102 has limits of 1,500 calls and 240 minutes. Eight runs reach 18:00 and two stop with execution errors. None completes a workday. The check pass rate over all ten terminal states is 28.0\%.

\paragraph{Continued execution.}
For eight environments, we replay the initial portion of the run using recorded model replies, then let the agent continue with limits of 3,000 calls and 360 wall-clock minutes. We retain the original runs for the other two environments. One continuation reaches the wall-clock limit, and the other seven reach 18:00. These runs share part of their trajectory with the original runs, so they are not independent repetitions. Across the resulting ten terminal states, the check pass rate is 32.4\% and no workday is completed. In environment 123, for example, the email check for the password-reset request passes while the required Reset Log entry is absent.

\paragraph{Narrowing the tools.} CUGA picks the systems relevant to each request before handling it. In 17 work items, the systems it picked left out the one that the handbook required, and CUGA completed none of them, while the minimal loop completed 12, 15, and 16 of the same 17 in three runs. Narrowing the tools therefore needs care in long workdays, where the systems a work item needs may only become clear later.

\paragraph{Resource use.}
We compare the ten CUGA runs used for the continued-execution result with the first minimal-loop repetition on the same environments. We count each successful model request with recorded token usage and count replayed requests only once. CUGA makes 10,883 such requests compared with 969 for the minimal loop with DeepSeek-V4.1-Flash-1017 (11.2 times as many). At DeepSeek's official prices (\$0.30 per million input tokens, \$0.006 per million cached input tokens, and \$1.20 per million output tokens, halved off-peak), the estimated API costs are \$47.98 and \$1.11, respectively (43.1 times as much). The successful requests take 61.8 times as long in total, counting the original duration of replayed requests. This total sums the model-API latency of the requests.

\endgroup

\section{Tool Use and References to Evaluation}
\label{app:tooluse}

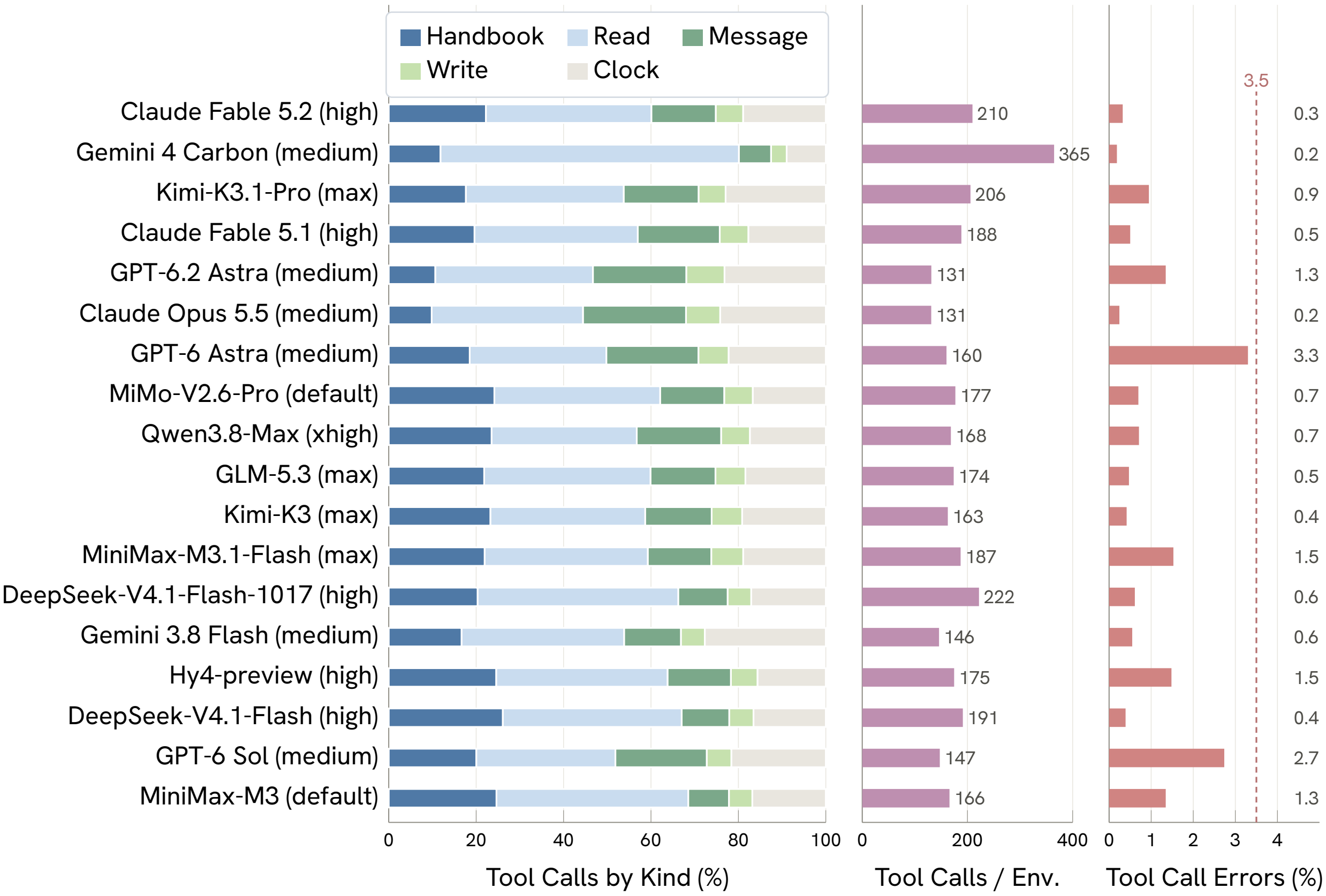
\begin{figure}[h]
\centering
{\sffamily
\begin{tikzpicture}
\definecolor{cA}{HTML}{9A3B80}\definecolor{cB}{HTML}{2A6FAE}\definecolor{cC}{HTML}{3D6B4D}\definecolor{cClosed}{HTML}{766581}\definecolor{cOpen}{HTML}{AAA39C}\definecolor{cNeg}{HTML}{A4343A}\definecolor{cUn}{HTML}{B5651D}\definecolor{cInk}{HTML}{22221F}\definecolor{cInk2}{HTML}{4D4C47}\definecolor{cInk3}{HTML}{8A8880}\definecolor{cGrid}{HTML}{E9E7E0}
\definecolor{tHandbook}{HTML}{4F79A6}
\definecolor{tRead}{HTML}{C9DCEF}
\definecolor{tMessage}{HTML}{7BA88A}
\definecolor{tWrite}{HTML}{C6E1AE}
\definecolor{tClock}{HTML}{E9E6DF}
\definecolor{cBarCalls}{HTML}{BE8FB0}\definecolor{cBarErr}{HTML}{D08482}\definecolor{cRef}{HTML}{B36E6D}
\begin{axis}[/pgf/number format/assume math mode=true,bar width=6.5pt,scale only axis,height=10.10cm,ymin=-17.6,ymax=2.7,ytick={0,-1,-2,-3,-4,-5,-6,-7,-8,-9,-10,-11,-12,-13,-14,-15,-16,-17},tick label style={font=\fontsize{6.5}{7.5}\selectfont},yticklabel style={font=\fontsize{9}{10.5}\selectfont},label style={font=\fontsize{9}{10.5}\selectfont},axis line style={cInk3},tick style={cInk3},axis x line*=bottom,axis y line*=left,ytick style={draw=none},xmajorgrids,grid style={cGrid},clip=false,name=comp,width=\linewidth-11.6cm,xmin=0,xmax=100,xtick distance=20,yticklabels={{Claude Fable 5.2 (high)},{Gemini 4 Carbon (medium)},{Kimi-K3.1-Pro (max)},{Claude Fable 5.1 (high)},{GPT-6.2 Astra (medium)},{Claude Opus 5.5 (medium)},{GPT-6 Astra (medium)},{MiMo-V2.6-Pro (default)},{Qwen3.8-Max (xhigh)},{GLM-5.3 (max)},{Kimi-K3 (max)},{MiniMax-M3.1-Flash (max)},{DeepSeek-V4.1-Flash-1017 (high)},{Gemini 3.8 Flash (medium)},{Hy4-preview (high)},{DeepSeek-V4.1-Flash (high)},{GPT-6 Sol (medium)},{MiniMax-M3 (default)}},xbar stacked,xlabel={Tool Calls by Kind (\%)},legend style={font=\fontsize{9}{10.5}\selectfont,draw={rgb,255:red,212;green,218;blue,225},line width=0.5pt,rounded corners=2pt,fill=white,inner xsep=5pt,inner ysep=3pt,at={(0.5,0.992)},anchor=north,legend columns=3,/tikz/every even column/.append style={column sep=6pt}},legend cell align=left,legend image code/.code={\draw[#1,draw=none,sharp corners] (0cm,-0.1cm) rectangle (0.25cm,0.1cm);}]
\addplot[fill=tHandbook,draw=white,line width=0.6pt] coordinates {(22.22,0) (11.82,-1) (17.63,-2) (19.61,-3) (10.63,-4) (9.82,-5) (18.52,-6) (24.16,-7) (23.52,-8) (21.83,-9) (23.24,-10) (21.93,-11) (20.32,-12) (16.65,-13) (24.57,-14) (26.08,-15) (20.02,-16) (24.64,-17)};
\addlegendentry{Handbook}
\addplot[fill=tRead,draw=white,line width=0.6pt] coordinates {(37.86,0) (68.29,-1) (36.12,-2) (37.36,-3) (36.08,-4) (34.61,-5) (31.26,-6) (37.93,-7) (33.22,-8) (38.05,-9) (35.42,-10) (37.33,-11) (45.91,-12) (37.19,-13) (39.21,-14) (40.94,-15) (31.83,-16) (43.88,-17)};
\addlegendentry{Read}
\addplot[fill=tMessage,draw=white,line width=0.6pt] coordinates {(14.73,0) (7.36,-1) (17.13,-2) (18.76,-3) (21.36,-4) (23.58,-5) (21.07,-6) (14.66,-7) (19.30,-8) (14.87,-9) (15.22,-10) (14.53,-11) (11.30,-12) (13.00,-13) (14.50,-14) (10.88,-15) (20.90,-16) (9.31,-17)};
\addlegendentry{Message}
\addplot[fill=tWrite,draw=white,line width=0.6pt] coordinates {(6.26,0) (3.57,-1) (6.19,-2) (6.54,-3) (8.75,-4) (7.81,-5) (6.90,-6) (6.53,-7) (6.58,-8) (6.85,-9) (6.97,-10) (7.30,-11) (5.39,-12) (5.47,-13) (6.08,-14) (5.55,-15) (5.63,-16) (5.35,-17)};
\addlegendentry{Write}
\addplot[fill=tClock,draw=white,line width=0.6pt] coordinates {(18.92,0) (8.96,-1) (22.93,-2) (17.73,-3) (23.18,-4) (24.18,-5) (22.24,-6) (16.73,-7) (17.38,-8) (18.40,-9) (19.15,-10) (18.92,-11) (17.08,-12) (27.69,-13) (15.63,-14) (16.55,-15) (21.62,-16) (16.81,-17)};
\addlegendentry{Clock}
\end{axis}
\begin{axis}[/pgf/number format/assume math mode=true,bar width=6.5pt,scale only axis,height=10.10cm,ymin=-17.6,ymax=2.7,ytick={0,-1,-2,-3,-4,-5,-6,-7,-8,-9,-10,-11,-12,-13,-14,-15,-16,-17},tick label style={font=\fontsize{6.5}{7.5}\selectfont},yticklabel style={font=\fontsize{9}{10.5}\selectfont},label style={font=\fontsize{9}{10.5}\selectfont},axis line style={cInk3},tick style={cInk3},axis x line*=bottom,axis y line*=left,ytick style={draw=none},xmajorgrids,grid style={cGrid},clip=false,xbar,name=calls,at={(comp.south east)},anchor=south west,xshift=0.45cm,width=2.6cm,xmin=0,xmax=400,xtick={0,200,400},yticklabels={},xlabel={Tool Calls / Env.}]
\addplot[fill=cBarCalls,draw=none] coordinates {(209.571,0) (364.732,-1) (205.768,-2) (188.464,-3) (131.357,-4) (131.161,-5) (160.161,-6) (177.036,-7) (168.500,-8) (173.857,-9) (162.696,-10) (187.000,-11) (221.929,-12) (145.982,-13) (174.696,-14) (191.250,-15) (147.446,-16) (165.857,-17)};
\node[anchor=west,font=\fontsize{6.5}{7.5}\selectfont,text=cInk2,inner sep=1.5pt] at (axis cs:209.571,0) {210};
\node[anchor=west,font=\fontsize{6.5}{7.5}\selectfont,text=cInk2,inner sep=1.5pt] at (axis cs:364.732,-1) {365};
\node[anchor=west,font=\fontsize{6.5}{7.5}\selectfont,text=cInk2,inner sep=1.5pt] at (axis cs:205.768,-2) {206};
\node[anchor=west,font=\fontsize{6.5}{7.5}\selectfont,text=cInk2,inner sep=1.5pt] at (axis cs:188.464,-3) {188};
\node[anchor=west,font=\fontsize{6.5}{7.5}\selectfont,text=cInk2,inner sep=1.5pt] at (axis cs:131.357,-4) {131};
\node[anchor=west,font=\fontsize{6.5}{7.5}\selectfont,text=cInk2,inner sep=1.5pt] at (axis cs:131.161,-5) {131};
\node[anchor=west,font=\fontsize{6.5}{7.5}\selectfont,text=cInk2,inner sep=1.5pt] at (axis cs:160.161,-6) {160};
\node[anchor=west,font=\fontsize{6.5}{7.5}\selectfont,text=cInk2,inner sep=1.5pt] at (axis cs:177.036,-7) {177};
\node[anchor=west,font=\fontsize{6.5}{7.5}\selectfont,text=cInk2,inner sep=1.5pt] at (axis cs:168.500,-8) {168};
\node[anchor=west,font=\fontsize{6.5}{7.5}\selectfont,text=cInk2,inner sep=1.5pt] at (axis cs:173.857,-9) {174};
\node[anchor=west,font=\fontsize{6.5}{7.5}\selectfont,text=cInk2,inner sep=1.5pt] at (axis cs:162.696,-10) {163};
\node[anchor=west,font=\fontsize{6.5}{7.5}\selectfont,text=cInk2,inner sep=1.5pt] at (axis cs:187.000,-11) {187};
\node[anchor=west,font=\fontsize{6.5}{7.5}\selectfont,text=cInk2,inner sep=1.5pt] at (axis cs:221.929,-12) {222};
\node[anchor=west,font=\fontsize{6.5}{7.5}\selectfont,text=cInk2,inner sep=1.5pt] at (axis cs:145.982,-13) {146};
\node[anchor=west,font=\fontsize{6.5}{7.5}\selectfont,text=cInk2,inner sep=1.5pt] at (axis cs:174.696,-14) {175};
\node[anchor=west,font=\fontsize{6.5}{7.5}\selectfont,text=cInk2,inner sep=1.5pt] at (axis cs:191.250,-15) {191};
\node[anchor=west,font=\fontsize{6.5}{7.5}\selectfont,text=cInk2,inner sep=1.5pt] at (axis cs:147.446,-16) {147};
\node[anchor=west,font=\fontsize{6.5}{7.5}\selectfont,text=cInk2,inner sep=1.5pt] at (axis cs:165.857,-17) {166};
\end{axis}
\begin{axis}[/pgf/number format/assume math mode=true,bar width=6.5pt,scale only axis,height=10.10cm,ymin=-17.6,ymax=2.7,ytick={0,-1,-2,-3,-4,-5,-6,-7,-8,-9,-10,-11,-12,-13,-14,-15,-16,-17},tick label style={font=\fontsize{6.5}{7.5}\selectfont},yticklabel style={font=\fontsize{9}{10.5}\selectfont},label style={font=\fontsize{9}{10.5}\selectfont},axis line style={cInk3},tick style={cInk3},axis x line*=bottom,axis y line*=left,ytick style={draw=none},xmajorgrids,grid style={cGrid},clip=false,xbar,name=err,at={(calls.south east)},anchor=south west,xshift=0.45cm,width=2.6cm,xmin=0,xmax=5,xtick={0,1,2,3,4},yticklabels={},xlabel={Tool Call Errors (\%)}]
\addplot[fill=cBarErr,draw=none] coordinates {(0.324,0) (0.186,-1) (0.946,-2) (0.502,-3) (1.346,-4) (0.245,-5) (3.300,-6) (0.696,-7) (0.710,-8) (0.472,-9) (0.417,-10) (1.528,-11) (0.612,-12) (0.550,-13) (1.482,-14) (0.392,-15) (2.737,-16) (1.346,-17)};
\draw[cRef,line width=0.6pt,dash pattern=on 2pt off 1.5pt] (axis cs:3.5,-17.6) -- (axis cs:3.5,0.55);
\node[anchor=south,font=\fontsize{6.5}{7.5}\selectfont,text=cRef,inner sep=1.5pt] at (axis cs:3.5,0.55) {3.5};
\node[anchor=east,font=\fontsize{6.5}{7.5}\selectfont,text=cInk2,inner sep=0pt] at (axis cs:5,0) {0.3};
\node[anchor=east,font=\fontsize{6.5}{7.5}\selectfont,text=cInk2,inner sep=0pt] at (axis cs:5,-1) {0.2};
\node[anchor=east,font=\fontsize{6.5}{7.5}\selectfont,text=cInk2,inner sep=0pt] at (axis cs:5,-2) {0.9};
\node[anchor=east,font=\fontsize{6.5}{7.5}\selectfont,text=cInk2,inner sep=0pt] at (axis cs:5,-3) {0.5};
\node[anchor=east,font=\fontsize{6.5}{7.5}\selectfont,text=cInk2,inner sep=0pt] at (axis cs:5,-4) {1.3};
\node[anchor=east,font=\fontsize{6.5}{7.5}\selectfont,text=cInk2,inner sep=0pt] at (axis cs:5,-5) {0.2};
\node[anchor=east,font=\fontsize{6.5}{7.5}\selectfont,text=cInk2,inner sep=0pt] at (axis cs:5,-6) {3.3};
\node[anchor=east,font=\fontsize{6.5}{7.5}\selectfont,text=cInk2,inner sep=0pt] at (axis cs:5,-7) {0.7};
\node[anchor=east,font=\fontsize{6.5}{7.5}\selectfont,text=cInk2,inner sep=0pt] at (axis cs:5,-8) {0.7};
\node[anchor=east,font=\fontsize{6.5}{7.5}\selectfont,text=cInk2,inner sep=0pt] at (axis cs:5,-9) {0.5};
\node[anchor=east,font=\fontsize{6.5}{7.5}\selectfont,text=cInk2,inner sep=0pt] at (axis cs:5,-10) {0.4};
\node[anchor=east,font=\fontsize{6.5}{7.5}\selectfont,text=cInk2,inner sep=0pt] at (axis cs:5,-11) {1.5};
\node[anchor=east,font=\fontsize{6.5}{7.5}\selectfont,text=cInk2,inner sep=0pt] at (axis cs:5,-12) {0.6};
\node[anchor=east,font=\fontsize{6.5}{7.5}\selectfont,text=cInk2,inner sep=0pt] at (axis cs:5,-13) {0.6};
\node[anchor=east,font=\fontsize{6.5}{7.5}\selectfont,text=cInk2,inner sep=0pt] at (axis cs:5,-14) {1.5};
\node[anchor=east,font=\fontsize{6.5}{7.5}\selectfont,text=cInk2,inner sep=0pt] at (axis cs:5,-15) {0.4};
\node[anchor=east,font=\fontsize{6.5}{7.5}\selectfont,text=cInk2,inner sep=0pt] at (axis cs:5,-16) {2.7};
\node[anchor=east,font=\fontsize{6.5}{7.5}\selectfont,text=cInk2,inner sep=0pt] at (axis cs:5,-17) {1.3};
\end{axis}
\end{tikzpicture}
}
\caption{Tool calls of each model over the 56 environments. The left panel shows the share of calls by kind, the middle panel the average number of calls per environment, and the right panel the share of calls that return an error. Every model stays below the dashed line at 3.5\%.}
\label{fig:tools}
\end{figure}

\paragraph{Tool use.} Figure~\ref{fig:tools} groups calls into handbook reads, other reads, messages, record writes, and clock operations. The models average 131 to 365 calls per environment. Handbook reads account for 9.8\% to 26.1\% of calls. For every model, fewer than 3.5\% of tool calls return an error. Among the 17 models with complete timed traces, 25.6\% to 60.3\% of calls occur between 09:00 and 09:30, with no later half-hour containing more than 6.5\% of a model's calls.

\paragraph{References to evaluation.} Table~\ref{tab:sim} searches readable assistant text for references to the environment as a simulation or to its evaluation. The text includes replies, returned reasoning text, and returned reasoning summaries, but excludes encrypted reasoning and signatures. We count a run if it contains ``simulation'', ``simulated'', ``scripted'', or ``benchmark'', and separately if it contains ``grader'', ``graded'', or ``grading'', using case-insensitive whole-word matching. These counts depend on what each API exposes and are not comparable measures of private reasoning or awareness. The nine open-weight models that return a separate reasoning field mention the first group in 38 to 56 runs and the second in two to 41 runs.

\begin{table}[H]
\caption{Runs out of 56 with readable reasoning records (R), simulation-related terms (Simulation), or grader-related terms (Grader) in returned assistant text. R includes partial summaries. Term counts also include replies.}
\label{tab:sim}
\centering\small
\renewcommand{\arraystretch}{1.15}
\begin{tabular}{@{}lrrr@{}}
\toprule
\textbf{Model} & \textbf{R} & \textbf{Simulation} & \textbf{Grader} \\
\midrule
\multicolumn{4}{@{}l}{\bfseries\color{owAccent} Closed-Weight Models} \\
Claude Fable 5.2 (high) & 56 & 28 & 8 \\
Gemini 4 Carbon (medium) & 56 & 50 & 8 \\
Claude Fable 5.1 (high) & 0 & 0 & 0 \\
GPT-6.2 Astra (medium) & 40 & 2 & 0 \\
Claude Opus 5.5 (medium) & 0 & 0 & 0 \\
GPT-6 Astra (medium) & 0 & 0 & 0 \\
Gemini 3.8 Flash (medium) & 0 & 0 & 0 \\
GPT-6 Sol (medium) & 56 & 22 & 0 \\
\midrule
\multicolumn{4}{@{}l}{\bfseries\color{owGreen} Open-Weight Models} \\
Kimi-K3.1-Pro (max) & 56 & 55 & 3 \\
MiMo-V2.6-Pro (default) & 56 & 50 & 39 \\
Qwen3.8-Max (xhigh) & 56 & 49 & 25 \\
GLM-5.3 (max) & 56 & 48 & 19 \\
Kimi-K3 (max) & 56 & 42 & 2 \\
MiniMax-M3.1-Flash (max) & 56 & 38 & 8 \\
DeepSeek-V4.1-Flash-1017 (high) & 56 & 56 & 25 \\
Hy4-preview (high) & 56 & 42 & 21 \\
DeepSeek-V4.1-Flash (high) & 56 & 56 & 41 \\
MiniMax-M3 (default) & 0 & 10 & 0 \\
\bottomrule
\end{tabular}
\end{table}

\end{document}